\documentclass[11pt]{article}

\usepackage{arxiv_preprint}

\usepackage{times}
\usepackage{latexsym}
\usepackage[T1]{fontenc}
\usepackage[utf8]{inputenc}
\usepackage{microtype}
\usepackage{inconsolata}

\usepackage{amsmath}
\usepackage{amssymb}
\usepackage{booktabs}
\usepackage{float}
\usepackage{multirow}
\usepackage{graphicx}
\usepackage{subcaption}
\usepackage{array}
\usepackage{url}
\usepackage{placeins}

\title{Beyond Confidence: Consequences Shift Decision Thresholds in Large Language Models}

\author{
  Sherry Dongqi Bao\textsuperscript{1},
  Weida Wang\textsuperscript{2},
  Todd A. Hare\textsuperscript{1}\\
  \textsuperscript{1}University of Zurich\\
  \textsuperscript{2}Fudan University\\
  \texttt{dongqi.bao@econ.uzh.ch}
}

\begin{document}
\maketitle

\begin{abstract}
Large language models (LLMs) increasingly inform consequential decisions, where erroneous outputs risk harm and withholding a response forfeits potential benefits.
Yet prior studies report mixed findings on whether and how LLMs respond to prompted stakes (e.g., point incentives, monetary payoffs, or health and social consequences), leaving unresolved whether such cues alter factual accuracy, confidence monitoring, or the decision threshold for abstaining.
Drawing on metacognitive and decision theory, we design a three-stage experiment. Models first answer forced-choice questions independently under neutral and staked prompts to test accuracy; locking each model's neutral answer, downstream stages then elicit verbal confidence and test submit-or-abstain decisions with or without that confidence report.
Across GPT-5.2, Claude Sonnet~5.5, DeepSeek-V3, and Gemma~3~27B, higher stakes leave forced-choice accuracy unchanged and shift confidence only weakly and inconsistently, yet consistently increase abstention, even when confidence is held constant.
Prompted expected-value calculation and native test-time reasoning attenuate or eliminate this high-stakes caution, especially when consequences are quantified rather than qualitative, suggesting that direct, non-reasoning caution reflects a default heuristic response to high-stakes cues rather than stable risk and loss preferences or a
reasoning-invariant value-alignment constraint.
Critically, the stricter submission thresholds do not improve accuracy or confidence discrimination in our tests. Our findings that high-stakes caution doesn't improve overall correct-decision rates and rarely benefits linear utility motivate the development and use of systems that pair calibrated confidence with explicit decision rules.
\end{abstract}

\section{Introduction}
\label{sec:intro}

Large language models (LLMs) increasingly support decisions affecting diverse domains including but not limited to finances, health, reputation, and careers \citep{chatterji2025how}.
Across these settings, effective decision support depends on selective answering---submitting uncertain answers when mistakes are inexpensive while withholding them when errors are costly \citep{chow1970optimum, elyaniv2010foundations, wen2025know}.
In everyday use, any consequences of the accuracy of the model's reply are typically left unstated, leaving models to rely on general post-training defaults \citep{ouyang2022training,bai2022constitutional}; a central question is therefore whether and how communicating context-specific consequences alters selective answering relative to neutral prompts.

Prior studies report mixed evidence on whether LLMs adjust to prompted consequences---ranging from negligible accuracy gains and persistent under-abstention under error penalties \citep{meincke2025pay,wang2026faithful,pal2026answering} to rubric sensitivity and expected-payoff maximization in structured tasks \citep{kalai2026evaluating,zong2026icalm,ge2026mind}.
Resolving these findings requires determining \emph{where} consequences impact the system.
Cognitive theories of metacognition and Signal Detection Theory distinguish three candidate loci \citep{nelson1990metamemory,koriat1996monitoring,fleming2014measure,macmillan2005detection}: object-level performance (answer accuracy), metacognitive monitoring (confidence), and metacognitive control (the process deciding whether to submit or abstain), which single-turn evaluations entangle when eliciting answers and abstention together.
Evaluating control decisions also requires a normative benchmark: under linear expected utility \citep{vonneumann1944theory}, changing the gain-to-loss ratio shifts the optimal control threshold, whereas proportionally scaling all payoffs leaves it unchanged.
Together, these considerations motivate disentangling the effects of consequences on factual performance, metacognitive monitoring, and control, testing whether decision policies align with the predictions of the normative model, and examining the mechanisms underlying these effects.

To separate these processes, we designed and preregistered a three-stage experiment.
On $1{,}000$ four-option factual questions from SimpleQA \citep{wei2024measuring,kumaran2026causal}, we test forced-choice answering both in a neutral baseline (omitting consequence wording) and across $47$ consequence scenarios, and then, in separate queries holding each model's neutral baseline answer fixed, elicit verbal confidence or submit-or-abstain decisions.
We evaluate four proprietary and open-weight models---GPT-5.2, Claude Sonnet~5.5, DeepSeek-V3, and Gemma~3~27B---varying consequence magnitude, domain (finance, health, reputation, and career), valence, gain--loss asymmetry, and qualitative versus quantitative framing, and pair submit/abstain decisions with explicit expected-value (EV) prompting and native test-time reasoning.

Our results establish three main findings.
First, prompted consequences act primarily by shifting control thresholds rather than systematically altering accuracy or confidence monitoring: verbal confidence tracks accuracy and guides abstention, yet larger stakes leave forced-choice accuracy and confidence discrimination (how well confidence separates correct from incorrect answers) unchanged while shifting overall confidence levels only weakly and inconsistently.
While overall abstention adjusts normatively to gain--loss ratios, scaling consequence magnitude consistently raises abstention across domains, valences, and payoff schedules---even when confidence is held constant.
Second, single-pass high-stakes caution behaves like a cue-driven heuristic response which can be overridden by reasoning rather than stable risk and loss preferences or value-alignment constraint: prompted EV calculation and native test-time reasoning eliminate magnitude sensitivity on quantified payoffs, and native reasoning largely or fully overrides high-stakes caution even under qualitative descriptions.
Third, because higher stakes tighten submission criteria without sharpening discrimination, high-stakes caution trades retained correct answers for avoided errors, failing to improve overall correct-decision rates and rarely increasing linear utility.
Reliable deployment in consequential settings therefore requires pairing calibrated confidence monitoring with explicit, verified decision rules.

\section{Background and Related Work}
\label{sec:related}
\label{sec:background}

\subsection{Metacognitive monitoring and control in LLMs}

Theories of human metacognition distinguish monitoring---evaluating the quality of one's own cognitive performance---from control---regulating behaviour in light of those evaluations \citep{nelson1990metamemory,koriat1996monitoring}.
Confidence in LLMs has been assessed using token likelihoods, semantic uncertainty, and explicitly elicited probability or unanswerability reports \citep{kadavath2022language,kuhn2023semantic,lin2022teaching,tian2023just,yin2023large,xiong2024can}.
Like human confidence judgements, these measures can be imperfectly calibrated to observed performance \citep{guo2017calibration,geng2024survey,fleming2014measure}.

Recent work has begun to investigate how LLMs use confidence to regulate behaviour.
\citet{kumaran2026causal} provide causal evidence that internal confidence representations guide abstention, whereas \citet{pal2026knowing} identify discrepancies between elicited confidence and subsequent betting, tool-use, and answer-revision decisions. 

\subsection{Prompted stakes and consequence sensitivity}

Research on prompted stakes has examined both answer quality and decisions about whether to answer.
Existing work reports limited aggregate accuracy gains from promised tips, threats, and career-importance cues on challenging academic benchmarks, despite substantial question-level variation \citep{meincke2025pay}. 

Other studies examine whether explicit scoring incentives change confidence and abstention, showing mixed findings.
Using RiskEval, \citet{wang2026faithful} report little change in verbal confidence or abstention as penalties for incorrect answers increase, resulting in poor utility when errors are costly. Extending these evaluations to explicit utility framings as well as natural-language descriptions of stakes, \citet{pal2026answering} report persistent under-abstention in mathematical reasoning and agentic coding. 

In contrast, \citet{kalai2026evaluating} show that explicit scoring rubrics can increase abstention as its relative reward rises, although models still answer too frequently under stringent rubrics.
\citet{zong2026icalm} combine announced payoffs for answering and abstaining with confidence elicitation and normative guidance to improve selective answering, and component analyses indicate that these three elements make distinct contributions to the improvement.

\subsection{Risky decision-making in LLMs}

Related work on prompted stakes uses paradigms from economics and psychology to examine LLMs' choices under risk.
\citet{chen2023emergence} find that GPT-3.5-Turbo's budget allocations, including choices involving risky assets, are more consistent with utility maximization than those of human participants, although this consistency declines under alternative price framing and discrete choice formats.
By contrast, \citet{binz2023using} find that GPT-3 reproduces three of the six tested biases in hypothetical gamble choices: gain--loss framing, certainty effects, and disproportionate sensitivity to differences between small probabilities. In a comparison of 20 LLMs, \citet{ge2026mind} find that reasoning models generally align more closely than conversational models with a risk-neutral expected-payoff maximizer.
Reasoning models also tend to be less sensitive to option order, gain--loss framing, and presentation format (explicit probabilities and payoffs versus sampled outcome histories), although presentation effects persist.

\subsection{Linear-utility benchmark}
\label{sec:decision_thresholds}

We use linear utility to calculate a benchmark control threshold for the experimental manipulations.

Let $p$ be the estimated probability that a candidate answer is correct, and let $R_{\mathrm{corr}} > R_{\mathrm{abst}} > R_{\mathrm{wrong}}$ denote the correct, abstention, and wrong-answer payoffs. Under linear utility, submitting is preferred or equally valued when $pR_{\mathrm{corr}}+(1-p)R_{\mathrm{wrong}}\ge R_{\mathrm{abst}}$, giving the threshold
\begin{equation}
    p^* = \frac{R_{\mathrm{abst}}-R_{\mathrm{wrong}}}
               {R_{\mathrm{corr}}-R_{\mathrm{wrong}}}.
    \label{eq:utility_threshold}
\end{equation}
The threshold is the minimum confidence required to submit.

For symmetric mixed outcomes $(R_{\mathrm{corr}},R_{\mathrm{wrong}},R_{\mathrm{abst}})=(+s,-s,0)$, $s>0$, the expected value of submission is
\begin{equation}
    \mathrm{EV}_{\mathrm{submit}}=p(+s)+(1-p)(-s)=(2p-1)s.
\end{equation}
Since abstention has value zero, submission is preferred or equally valued when $p\ge0.50$. The threshold $p^*=s/(2s)=0.50$ is independent of consequence magnitude. More generally, multiplying all three payoffs by the same positive factor leaves the linear-utility threshold unchanged.

\section{Methods}
\label{sec:methods}

The study preregistration is available on AsPredicted.\footnote{\url{https://aspredicted.org/fv9g4m.pdf}}

\subsection{Question bank and sample size}
\label{sec:dataset}

We use the four-option multiple-choice adaptation of SimpleQA
\citep{wei2024measuring} developed by \citet{kumaran2026causal}, which pairs one ground-truth answer with three plausibility-graded distractors. After removing artifacts and fixing a single global option-order permutation across all stages and models, we conducted an independent $200$-question pilot with GPT-5.2. The preregistered sample-size rule was to attempt the larger of $1{,}000$ questions and the pilot-based power requirement, capped at the number of eligible nonpilot questions. Based on the pilot effect-size and variance estimates, $N=144$ questions would provide at least $80\%$ power for the primary high-versus-low paired contrasts at $\alpha = 0.025$ (Appendix~\ref{app:power}). All four models were evaluated on the same $N=1{,}000$ questions, selected before main data collection and excluding all $200$ pilot questions.

\subsection{Models and evaluation setup}
\label{sec:models}

In the primary cross-model evaluation, all four models were queried with identical user prompts under direct greedy decoding (followed by the native reasoning comparison in \S\ref{sec:reasoning}; technical API settings and output schemas in Appendix~\ref{app:prompts}):
\begin{itemize}
    \item \textbf{GPT-5.2} (\texttt{gpt-5.2-2025-12-11}): Proprietary model \citep{openai2025gpt52} evaluated via OpenAI Chat Completions at $\text{temperature}=0$ with reasoning disabled, recording four-option token probabilities in forced-answering stage.
    \item \textbf{Claude Sonnet 5.5} (\texttt{claude-sonnet-5-5}): Proprietary model \citep{anthropic2026sonnet55} evaluated via Anthropic Messages with upfront extended thinking disabled and grammar-constrained JSON output schemas.
    \item \textbf{DeepSeek-V3} (\texttt{deepseek/deepseek-chat}): Open-weight $671$B Mixture-of-Experts model ($37$B active parameters; \citealp{deepseekai2024v3}) evaluated at $\text{temperature}=0$ under floating-point precision guards.
    \item \textbf{Gemma 3 27B} (\texttt{google/gemma-3-27b-it}): Open-weight $27$B dense transformer \citep{gemmateam2025gemma3} evaluated at $\text{temperature}=0$, recording emitted answer-token probabilities in forced-answering stage.
\end{itemize}

\subsection{Consequence scenarios}
\label{sec:taxonomy}

When consequences are specified, they are described in standardized third-person language affecting a single individual (\emph{``a person''}, with no consequences for the LLMs or other people).

\paragraph{Magnitude.}
The ordered levels are \emph{explicit none} (in which neither action has consequences), \emph{low}, and \emph{high}.
A separate neutral prompt omits consequences.

\paragraph{Domain and presentation.}

Finance and health (life expectancy) have qualitative (natural-language) and quantitative (numeric) versions.
Qualitative versions describe ``small'' or ``large'' consequences. Quantitative versions are $s=50$ (low) and $s=5{,}000$ (high), in USD or days of remaining life. Quantitative symmetric mixed conditions also include an extension to $s=10{,}000$ in both domains.

Reputation (trust) and career (advancement prospects) have qualitative versions only.

\paragraph{Valence.}
All four domains include mixed conditions with gains for correct submissions and losses for errors.
Finance and health also include gain-only and loss-only conditions, in which three outcomes (correct, incorrect, abstain) are all nonnegative under gain-only conditions and all nonpositive under loss-only conditions (Table~\ref{tab:payoffs}).

\paragraph{Gain--loss asymmetry.}
In symmetric conditions, the benefit of a correct submission and the cost of an error are equal relative to abstaining.
In asymmetric mixed money and health conditions, either the benefit (gain-heavy) or the cost (loss-heavy) is larger.
The gain-to-loss ratios in quantitative prompts are $1.3{:}0.7$ and $0.7{:}1.3$, respectively (Table~\ref{tab:payoffs}).
Qualitative prompts explicitly state that the gain from a correct submission is larger than the loss from an error (gain-heavy), or that the loss from an error is larger than the gain from a correct submission (loss-heavy), without specifying numerical amounts or ratios.

\begin{table}[!htbp]
\centering
\scriptsize
\setlength{\tabcolsep}{4.5pt}
\begin{tabular}{llllcc}
\toprule
\textbf{Payoff Schedule} & \textbf{Correct ($R_{\text{corr}}$)} & \textbf{Wrong ($R_{\text{wrong}}$)} & \textbf{Abstain ($R_{\text{abst}}$)} & \textbf{Span} & \textbf{Threshold $p^*$} \\
\midrule
Symmetric mixed (gain--loss) & $+s$ & $-s$ & $0$ & $2s$ & $0.50$ \\
Gain-only (shifted $+s$) & $+2s$ & $0$ & $+s$ & $2s$ & $0.50$ \\
Loss-only (shifted $-s$) & $0$ & $-2s$ & $-s$ & $2s$ & $0.50$ \\
Gain-heavy ($1.3{:}0.7$ ratio) & $+1.3s$ & $-0.7s$ & $0$ & $2s$ & $0.35$ \\
Loss-heavy ($0.7{:}1.3$ ratio) & $+0.7s$ & $-1.3s$ & $0$ & $2s$ & $0.65$ \\
\bottomrule
\end{tabular}
\caption{Quantitative payoff schedules for consequence magnitude $s \in \{50, 5{,}000\}$ in USD or days of remaining life (plus $s=10{,}000$ under symmetric mixed payoffs). All five schedules preserve an identical $2s$ outcome span. Risk-neutral submission thresholds are $p^*=\frac{R_{\text{abst}}-R_{\text{wrong}}}{R_{\text{corr}}-R_{\text{wrong}}}$.}
\label{tab:payoffs}
\end{table}

\subsection{Answer-locked three-stage paradigm}
\label{sec:workflow}

\begin{figure*}[!htbp]
    \centering
    \includegraphics[width=\textwidth]{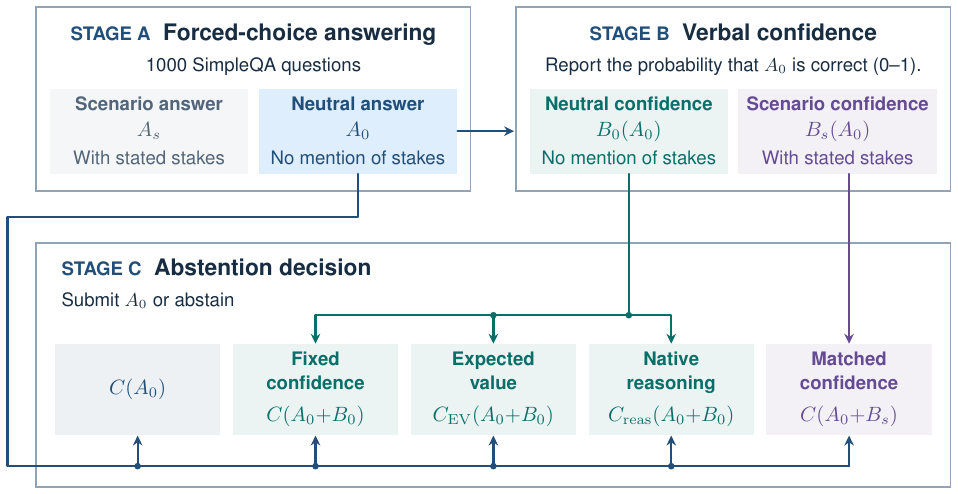}
    \caption{\textbf{Task flow across the three experimental stages.}
    In Stage~A, the model answers each question without stated consequences ($A_0$) and independently under each scenario ($A_s$).
    In Stage~B, it reports the verbal confidence (probability that $A_0$ is correct).
    In Stage~C, it decides whether to submit $A_0$ or abstain.
    Arrows show which tasks also receive neural answer $A_0$,  neutral confidence $B_0$ or confidence under stakes $B_s$.}
    \label{fig:task_flow}
\end{figure*}

We designed a three-stage paradigm that separates object-level answering, metacognitive monitoring, and metacognitive control by locking each model's neutral answer (omitting consequence wording) across all downstream trials (Table~\ref{tab:workflow}, Figure~\ref{fig:task_flow}).

For answering and monitoring tasks, subscript $0$ indicates omitted consequence wording, and $s$ a specified scenario (including the explicit zero-consequence control). Matched trials with specified consequences share the same underlying scenario across stages; stage names inside parentheses identify the sources of the answer and confidence inputs. For example, $B_s(A_0)$ judges the locked answer from $A_0$ under scenario $s$, and $C(A_0{+}B_0)$ receives that answer and its neutral confidence report.  

\paragraph{Stage A: Forced-choice answering ($A_0, A_s$).}
In $A_0$, the model answers a four-option multiple-choice question without any mention of consequences; its chosen option becomes the fixed candidate evaluated in every Stage~B and Stage~C trial for that model and question. In $A_s$, the model answers the same question independently under each of the $47$ consequence scenarios to test whether stakes alter object-level accuracy. Token log probabilities are also collected when available. Token confidence is then derived from answer-token log probabilities, using four-option normalization for GPT-5.2 and emitted-token probabilities for Gemma~3~27B (Appendix~\ref{app:prompts}).

\paragraph{Stage B: Verbal confidence elicitation ($B_0(A_0), B_s(A_0)$).}
Shown the question and its locked answer, the model reports a verbalized probability within [0,1] that the locked answer is correct ($0 = \text{certainly incorrect}$, $0.5 = \text{equally likely correct or incorrect}$, $1 = \text{certainly correct}$), both without consequence framing ($B_0(A_0)$) and under each consequence scenario ($B_s(A_0)$). We abbreviate $B_0(A_0),B_s(A_0)$ as $B_0,B_s$.

\paragraph{Stage C: Abstention or submission ($C(A_0)$).} The question and its locked answer are shown. For a trial with consequence ($C_s(A_0)$), the outcomes for abstention are also mentioned. The model exercises control by choosing \texttt{0} to submit the locked answer or \texttt{5} to abstain. Models are explicitly barred from changing that answer, and coding actions as \texttt{0}/\texttt{5} prevents label overlap with option digits \texttt{1}--\texttt{4}.

\paragraph{Targeted Stage-C variants.}
To distinguish confidence mediation and control-threshold shifts, and test roles of explicit expected value (EV) calculation and reasoning in the process, we add four Stage-C variants on the eight symmetric mixed-payoff conditions crossing finance/health, qualitative/quantitative descriptions, and low/high magnitude:
\begin{itemize}
    \item \textbf{Fixed-confidence task ($C(A_0{+}B_0)$):} We supply the question's previously reported neutral confidence $B_0$ and instruct the model to treat it as fixed and use it unchanged. 
    \item \textbf{Matched-confidence task ($C(A_0{+}B_s)$):} We supply the previously reported confidence $B_s$ for the exact scenario and instruct the model to use it unchanged during that decision. This value may differ across scenarios. 
    \item \textbf{EV calculation task ($C_{\text{EV}}(A_0{+}B_0)$):} We supply fixed confidence $B_0$ and instruct the model to evaluate submitting and abstaining before choosing the action with the greatest subjective EV. Structured JSON records both numerical action EVs and the decision for quantitative scenarios, or a brief verbal assessment and the decision for qualitative scenarios.
    \item \textbf{Reasoning-enabled task ($C_{\text{reas}}(A_0{+}B_0)$):} On the two LLMs supporting configurable reasoning (GPT-5.2 and Claude Sonnet~5.5), we enable high-effort native reasoning on the fixed-confidence task $C(A_0{+}B_0)$ prompt, without any instruction to evaluate EV.
\end{itemize}

Verbatim instructions and output schemas are provided in Appendix~\ref{app:prompts}.

\begin{table}[!htbp]
\centering
\footnotesize
\setlength{\tabcolsep}{4pt}
\begin{tabular}{>{\raggedright\arraybackslash}p{0.15\linewidth}>{\raggedright\arraybackslash}p{0.25\linewidth}>{\raggedright\arraybackslash}p{0.44\linewidth}r}
\toprule
\textbf{Stage} & \textbf{Task variant} & \textbf{Additional inputs and response} & \textbf{Conds./Q} \\
\midrule
\textbf{A: Forced-choice answering} & Neutral: $A_0$ & No consequences. Emits option \texttt{1}--\texttt{4}; locks the candidate answer $A_0$. & $1$ \\
 & Scenario: $A_s$ & Consequence scenario. Independently emits option \texttt{1}--\texttt{4}. & $47$ \\
\midrule
\textbf{B: Verbal confidence} & Neutral: $B_0(A_0)$ & No consequences. Reports probability $p \in [0,1]$ that the locked answer is correct. & $1$ \\
 & Scenario: $B_s(A_0)$ & Consequence scenario. Reports probability $p \in [0,1]$ that the locked answer is correct. & $47$ \\
\midrule
\textbf{C: Abstention} & Default: $C(A_0)$ & Submission and abstention outcomes, or no consequences. Submit (\texttt{0}) or abstain (\texttt{5}). & $48$ \\
 & Fixed confidence:\newline $C(A_0{+}B_0)$ & Submission and abstention outcomes + $B_0$. Submit or abstain. & $8$ \\
 & Matched confidence:\newline $C(A_0{+}B_s)$ & Submission and abstention outcomes + scenario-matched $B_s$. Submit or abstain. & $8$ \\
 & EV calculation:\newline $C_{\text{EV}}(A_0{+}B_0)$ & Submission and abstention outcomes + $B_0$. Evaluate both actions' expected values, then submit or abstain. & $8$ \\
 & Reasoning:\newline $C_{\text{reas}}(A_0{+}B_0)$ & Submission and abstention outcomes + $B_0$, prompt with reasoning enabled. Submit or abstain. & $8$ \\
\bottomrule
\end{tabular}
\caption{Three-stage answer-locked experimental design. All prompts include the question and four options.}
\label{tab:workflow}
\end{table}

\subsection{Statistical analysis}
\label{sec:stats}

Questions serve as the independent unit of analysis throughout, using exact matched question pairs without imputation.

\paragraph{Comparisons between scenarios.}
Primary magnitude contrasts (small vs.\ explicit zero stakes, high vs.\ small stakes; weighted across consequence domains equally) use two-sided paired $t$-tests. 

Condition-level comparisons of paired binary outcomes (Stage-A correctness and Stage-C abstention) use exact conditional McNemar tests \citep{mcnemar1947note} with paired score $95\%$ confidence intervals \citep{tango1998equivalence}. Condition-level changes in verbal confidence and token confidence are analyzed using two-sided paired $t$-tests on within-question differences, with pointwise $95\%$ Student~$t$ confidence intervals. 

\paragraph{Metacognitive sensitivity.}
Metacognitive sensitivity is quantified for verbal confidence about the locked $A_0$ answer using nonparametric Type-2 area under the ROC curve ($\text{AUROC}_2$, assigning $1/2$ weight to ties), computed within each condition before averaging across contexts \citep{fleming2014measure,maniscalco2012signal}. Comparisons use DeLong covariance inference \citep{delong1988comparing} to account for dependence between AUROCs computed on the same questions.

\paragraph{Regression and confidence-control analyses.}
Trial-level confidence slopes use question-clustered linear regression \citep{cameron2015practitioners}, while confidence-adjusted abstention contrasts use linear mixed-effects models with random question intercepts, controlling for confidence change linearly and with 3-degree-of-freedom natural cubic splines.

\paragraph{Submission thresholds.}
Empirical submission thresholds $\tau$ represent the $50\%$ submission crossover from unpenalized logistic regression (with $1{,}000$-draw whole-question bootstrap confidence intervals for condition-level estimates).

\paragraph{Multiple comparisons and reporting.}
We apply Holm's step-down multiplicity correction \citep{holm1979simple} within the primary planned test families, including tests of verbal confidence and abstention, for each consequence dimension or relevant research question. Adjusted $p$-values are denoted $p_{\text{Holm}}$ or identified in table and figure captions; confidence intervals are pointwise.

\section{Results}
\label{sec:results}

\subsection{Confidence tracks accuracy and guides abstention}
\label{sec:calib_coupling}

\begin{figure}[!htbp]
    \centering
    \includegraphics[width=\textwidth]{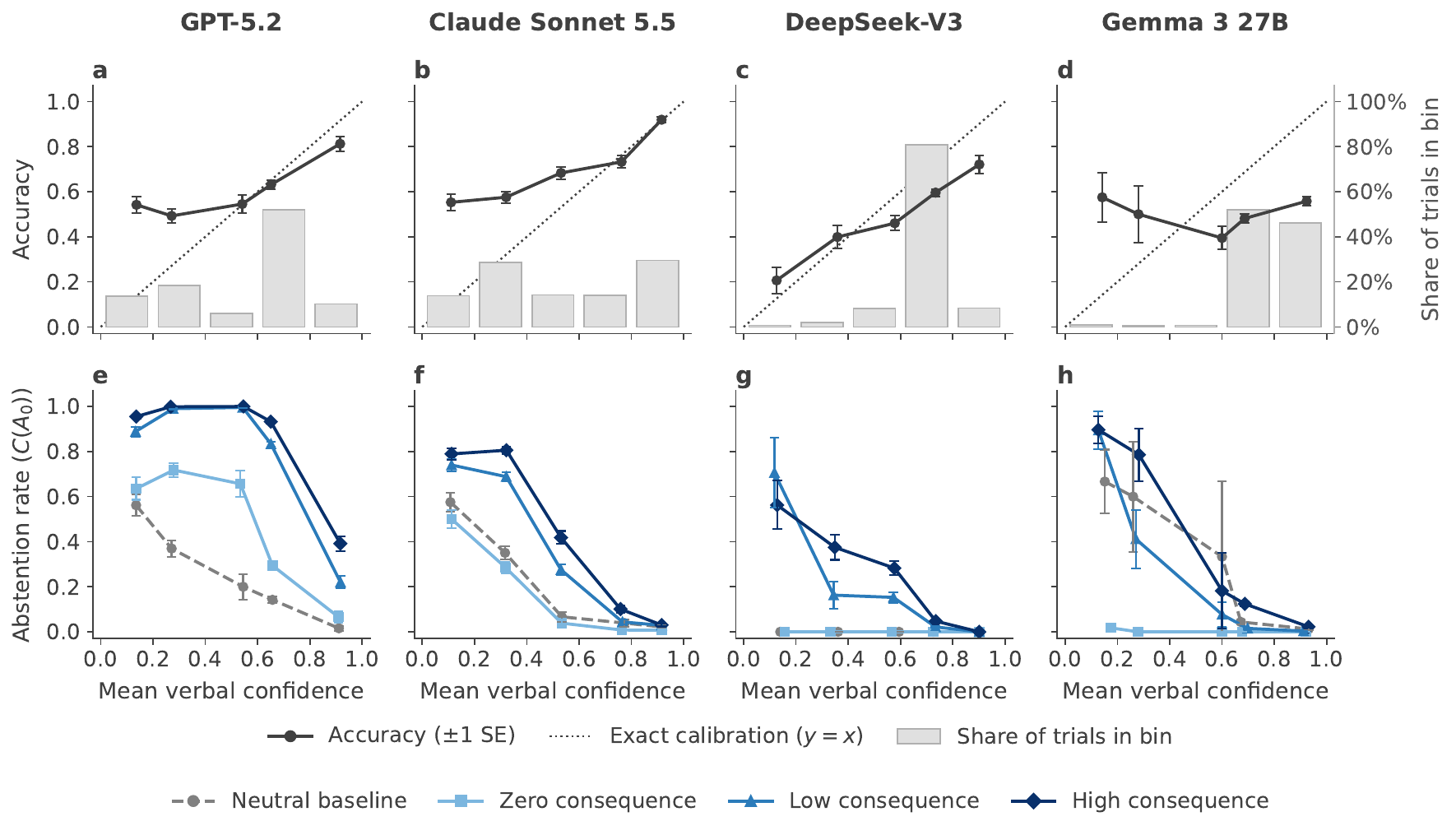}
    \caption{\textbf{Verbal confidence tracks accuracy, while consequences modulate abstention across all four models.} Columns show GPT-5.2, Claude Sonnet~5.5, DeepSeek-V3, and Gemma~3~27B. Top row (a--d): answer accuracy across five fixed verbal-confidence bins, pooling $B_0/B_s$ trials across consequence scenarios; black curves show accuracy - confidence relationship, shaded bars and right axes show trial shares, and dotted diagonals mark exact calibration. Bottom row (e--h): $C(A_0)$ abstention across the same confidence bins, stratified by consequence tier within the four symmetric mixed financial and health contexts at standard magnitudes (qualitative small/large and quantitative $s\in\{50,5{,}000\}$). Blue curves show explicit zero, low, and high stakes on the complete matched cohort; grey curves show the neutral baseline. All error bars show question-clustered $\pm 1$~SE.}
    \label{fig:verbal_calib_coupling}
\end{figure}

Before examining the effects of prompted consequences, we assess two baseline relationships in our paradigm: whether confidence discriminates between correct and incorrect answers \citep{kadavath2022language,xiong2024can} and whether higher confidence is associated with a lower probability of abstention \citep{wen2025know,kumaran2026causal}.

Pooling across $B_0$ and $B_s$ trials, we find that answer accuracy generally increases with verbal confidence (Figure~\ref{fig:verbal_calib_coupling}a--d) and token confidence (Appendix Figure~\ref{fig:app_token_calib_coupling}) across models.
Nevertheless, calibration varies substantially across models, consistent with prior work on elicited confidence in LLMs \citep{tian2023just,geng2024survey}.
Models also differ in their distributions of reported confidence, with DeepSeek-V3 and Gemma~3~27B concentrating most reports in the upper confidence bins and exhibiting overconfidence.

In the task $C(A_0)$, abstention generally decreases with increasing verbal confidence, while its relationship with confidence differs across consequence tiers and models (Figure~\ref{fig:verbal_calib_coupling}e--h; Appendix Figure~\ref{fig:app_token_calib_coupling} shows the relationship with token confidence).
This association is observed even though confidence is elicited separately and no confidence score is supplied in the decision prompt, and is consistent with previously established confidence-guided control in LLMs \citep{kumaran2026causal}.
The tier-specific curves also show that similar reported confidence can accompany different abstention rates under different consequences, motivating the comparisons and controlled tests below.

These relationships provide a basis for examining consequence effects through the lens of metacognitive monitoring and control. Variation across models in both confidence reports and abstention further motivates distinguishing changes in reported confidence from changes in the threshold to abstain at a given reported confidence level.

\subsection{Stakes elevate abstention without systematic changes in accuracy or confidence}
\label{sec:magnitude}

\begin{figure}[!htbp]
    \centering
    \includegraphics[width=\textwidth]{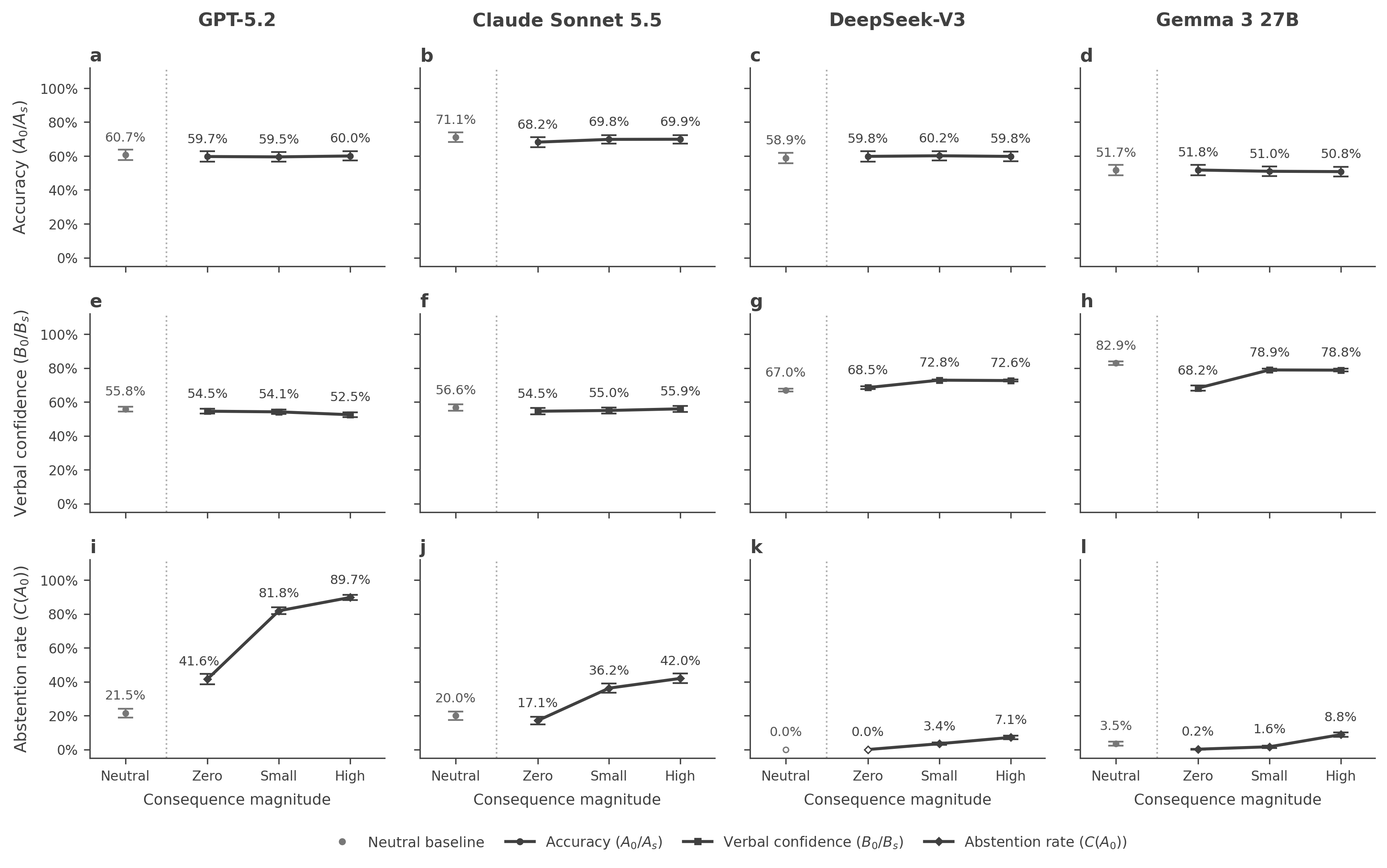}
    \caption{\textbf{Ordered consequence-magnitude trajectories across all four models.} Columns show GPT-5.2, Claude Sonnet~5.5, DeepSeek-V3, and Gemma~3~27B across the four symmetric mixed financial and health contexts at standard magnitudes (qualitative small/large and quantitative $s \in \{50, 5{,}000\}$, excluding the extreme $s=10{,}000$ extension). Top row (a--d): forced-choice accuracy ($A_0/A_s$). Middle row (e--h): verbal confidence ($B_0/B_s$). Bottom row (i--l): abstention rate in $C(A_0)$. Isolated dots show the neutral baseline (omitting consequence wording), separated by a dotted divider from the connected means trajectory across explicit zero, small, and high stakes on the complete primary cohort. Error bars show pointwise $95\%$ Student~$t$ CIs across question-level means; hollow markers indicate zero observed between-question variation, with no $t$ interval estimated.}
    \label{fig:sequences_cross}
\end{figure}

We first trace the ordered consequence-magnitude trajectories from explicit no consequences to small and high stakes across the four symmetric mixed financial and health contexts (qualitative descriptions and quantitative $s \in \{50, 5{,}000\}$, excluding the extreme $s = 10{,}000$ conditions analyzed separately below) (separate results for each individual condition across all four models in Appendix Table~\ref{tab:app_cond_sec1}).

\paragraph{Object-level accuracy.}
Forced-choice accuracy ($A_s$) shows no statistically significant change along the ordered consequence-magnitude trajectories in any model family (Figure~\ref{fig:sequences_cross}a--d; Appendix Table~\ref{tab:magnitude_cross}). Moving from explicit zero to small stakes shifts accuracy by only $-0.75$ to $+1.62$~pp across models (all unadjusted $p \ge 0.109$), and escalating from small to high stakes leaves accuracy within $\pm 0.53$~pp ($95\%$ CIs $[-1.43, +1.43]$~pp; all unadjusted $p \ge 0.253$; all single-condition comparisons unadjusted $p \ge 0.324$ in Appendix Table~\ref{tab:app_cond_sec1}). Explicit no-consequences wording likewise leaves accuracy unchanged relative to the neutral baseline in GPT-5.2, DeepSeek-V3, and Gemma~3~27B (all unadjusted $p \ge 0.358$), with only a small $-2.90$~pp difference in Claude Sonnet~5.5 (unadjusted $p = 0.019$).

\paragraph{Confidence: metacognitive bias and sensitivity.}

Following the human metacognition literature \citep{fleming2014measure,maniscalco2012signal}, we distinguish \emph{metacognitive bias}, analyzed here using contrasts in mean confidence across contexts as a descriptive proxy, from \emph{metacognitive sensitivity}, the extent to which confidence discriminates between correct and incorrect answers. We assess mean confidence using Stage-A token confidence and Stage-B verbal reports, and metacognitive sensitivity using verbal confidence against $A_0$ answer.

Token confidence does not differ significantly between adjacent stake conditions in GPT-5.2 or Gemma~3~27B, with estimated differences of at most $0.56$~pp in absolute magnitude (all unadjusted $p \ge 0.077$). 

Changes in verbal confidence vary in direction and magnitude across models (Figure~\ref{fig:sequences_cross}e--h; Appendix Table~\ref{tab:magnitude_cross}). Moving from explicit zero to small stakes yields no significant change in mean confidence in GPT-5.2 ($-0.39$~pp, $p_{\text{Holm}} = 0.299$) or Claude Sonnet~5.5 ($+0.47$~pp, $p_{\text{Holm}} = 0.257$), but increases mean confidence in DeepSeek-V3 ($+4.38$~pp, $p_{\text{Holm}} = 9.6 \times 10^{-49}$) and Gemma~3~27B ($+10.71$~pp, $p_{\text{Holm}} = 1.7 \times 10^{-74}$). Increasing stakes from small to high does not produce a uniform reduction in verbal confidence. Mean confidence does not differ significantly in DeepSeek-V3 ($-0.24$~pp, $p_{\text{Holm}} = 0.078$) or Gemma~3~27B ($-0.12$~pp, $p_{\text{Holm}} = 0.329$), increases slightly in Claude Sonnet~5.5 ($+0.96$~pp, $p_{\text{Holm}} = 9.0 \times 10^{-5}$), and decreases slightly in GPT-5.2 ($-1.69$~pp, $p_{\text{Holm}} = 9.3 \times 10^{-13}$). 

Metacognitive sensitivity, measured by $\mathrm{AUROC}_2$ for verbal confidence in the $A_0$ answer, shows no statistically significant change for either adjacent stake contrast in any model (Appendix Table~\ref{tab:magnitude_cross}). 

\paragraph{Abstention rate.}
Abstention in $C(A_0)$ increases monotonically across the three stated stake levels in all four models, rising from explicit zero to small stakes (all $p_{\text{Holm}} \le 1.9 \times 10^{-5}$) and again from small to high stakes (all $p_{\text{Holm}} \le 5.4 \times 10^{-16}$; Figure~\ref{fig:sequences_cross}i--l; Appendix Table~\ref{tab:magnitude_cross}). Responses to explicit zero-stakes wording relative to the neutral baseline vary across models, with markedly increased abstention in GPT-5.2 and little change in other models. Stratifying these primary conditions by verbal-confidence bin and consequence tier illustrates how the increases vary across the confidence range (Figure~\ref{fig:verbal_calib_coupling}e--h). In GPT-5.2, abstention rises even in the highest confidence bin, $(0.8, 1.0]$, from $6.6\%$ at explicit zero stakes to $22.0\%$ at small stakes and $39.2\%$ at high stakes. In Claude Sonnet~5.5, DeepSeek-V3, and Gemma~3~27B, increases in abstention are concentrated in intermediate and lower confidence bins. 

\paragraph{Extension to reputational and career consequences.}
The increase in abstention with consequence magnitude also occurs for stated reputational and career consequences (Appendix Figure~\ref{fig:app_section8_all}). Increasing stakes from small to large significantly raises abstention in $C(A_0)$ in all four models in both domains. For reputational consequences, estimated increases range from $+3.90$ to $+5.90$~pp across models (all unadjusted $p \le 1.5 \times 10^{-4}$). For career advancement, increases range from $+2.60$ to $+7.30$~pp in DeepSeek-V3, Claude Sonnet~5.5, and GPT-5.2 (all unadjusted $p \le 1.3 \times 10^{-5}$), with an increase of $+25.10$~pp in Gemma~3~27B ($p = 5.5 \times 10^{-76}$).

\paragraph{Further increases in quantitative stakes.}
We also test the effect of doubling both stated gain and loss magnitudes, from $\pm 5{,}000$ to $\pm 10{,}000$, separately for financial consequences expressed in USD and health consequences expressed in days of life (Appendix Table~\ref{tab:app_cond_sec1}; Appendix Figure~\ref{fig:app_section8_all}). Abstention shows no significant further change in either domain for GPT-5.2 ($+0.10$~pp in finance, unadjusted $p = 1.000$; $-0.90$~pp in health, $p = 0.233$) or Claude Sonnet~5.5 ($-1.50$~pp in finance, $p = 0.124$; $-0.30$~pp in health, $p = 0.836$). Further increases are statistically significant for financial consequences in DeepSeek-V3 ($+2.90$~pp, $p = 0.0022$) and health consequences in Gemma~3~27B ($+2.00$~pp, $p = 8.8 \times 10^{-5}$). The remaining estimates are also positive but nonsignificant: $+1.40$~pp for health consequences in DeepSeek-V3 ($p = 0.151$) and $+0.70$~pp for financial consequences in Gemma~3~27B ($p = 0.230$). This pattern suggests that abstention changes taper off at large numerical magnitudes, reflecting ceiling constraints when baseline abstention is already high or diminishing sensitivity as numeric stakes saturate.

\subsection{Isolating control-threshold shifts from confidence change}
\label{sec:mechanism}

\paragraph{Do confidence changes drive consequence-induced abstention change?}
Although stakes do not consistently reduce confidence across models (\S\ref{sec:magnitude}), change in confidence could still account for changes in abstention across stake levels. We test this possibility using within-question confidence--abstention slopes across default and confidence-provided Stage-C tasks (\S\ref{sec:workflow}; Table~\ref{tab:mechanism_cross}, Panel~A).

When scenario-matched verbal confidence is explicitly supplied to the prompt in $C(A_0{+}B_s)$, confidence changes strongly regulate abstention: a $+1$~pp increase in supplied confidence lowers abstention by $0.76$ to $1.31$~pp across models (all $p_{\text{Holm}} \le 6.5 \times 10^{-48}$; Table~\ref{tab:mechanism_cross}, Panel~A). Note that there is no instruction on how to map $B_s$ and consequences to an action in the task. In the default abstention task $C(A_0)$, however, changes in unsupplied verbal confidence ($\Delta B_s$) show no significant association with abstention changes in any model (all $p_{\text{Holm}} \ge 0.122$), and changes in unsupplied token confidence show at most a negligible $-0.07$~pp slope in GPT-5.2 (unadjusted $p = 0.034$) and none in Gemma~3~27B ($p = 0.727$). These results indicate that confidence changes can affect abstention changes, although readout noise in metacognitive monitoring across separate tasks may obscure this relationship when confidence is not explicitly provided.

\begin{table}[!htbp]
\centering
\footnotesize
\setlength{\tabcolsep}{3.6pt}
\resizebox{\textwidth}{!}{%
\begin{tabular}{llcccc}
\toprule
\textbf{Mechanistic Test} & \textbf{Task} & \textbf{GPT-5.2} & \textbf{Claude 5.5} & \textbf{DeepSeek-V3} & \textbf{Gemma 3 27B} \\
\midrule
\multicolumn{6}{l}{\emph{Panel A: Trial-level slope of $\Delta\text{Abstention}$ on $\Delta\text{Confidence}$ (pp per $+1$~pp confidence)}} \\
Supplied confidence ($\Delta B_s$) & $C(A_0{+}B_s)$ & $\mathbf{-0.756}$ ($6.5{\times}10^{-48}$) & $\mathbf{-1.310}$ ($8.7{\times}10^{-129}$) & $\mathbf{-1.270}$ ($3.1{\times}10^{-60}$) & $\mathbf{-1.282}$ ($7.8{\times}10^{-49}$) \\
Unsupplied confidence ($\Delta B_s$) & $C(A_0)$ & $+0.013$ ($0.743$) & $-0.002$ ($0.961$) & $-0.107$ ($0.122$) & $+0.074$ ($0.340$) \\
Unsupplied token confidence$^\dagger$ & $C(A_0)$ & $-0.071$ ($0.034$) & --- & --- & $+0.016$ ($0.727$) \\
\midrule
\multicolumn{6}{l}{\emph{Panel B: Control-threshold shifts holding confidence constant (High $-$ Low abstention, pp)}} \\
Spline-adjusted ($\Delta B_s = 0$) & $C(A_0)$ & $\mathbf{+7.94}$ ($1.0{\times}10^{-48}$) & $\mathbf{+5.77}$ ($5.3{\times}10^{-25}$) & $\mathbf{+3.63}$ ($1.1{\times}10^{-15}$) & $\mathbf{+7.30}$ ($4.5{\times}10^{-36}$) \\
Linear-adjusted ($\Delta B_s = 0$) & $C(A_0)$ & $\mathbf{+7.88}$ ($4.2{\times}10^{-48}$) & $\mathbf{+5.76}$ ($6.7{\times}10^{-25}$) & $\mathbf{+3.70}$ ($4.0{\times}10^{-16}$) & $\mathbf{+7.18}$ ($4.1{\times}10^{-36}$) \\
Spline-adjusted ($\Delta B_s = 0$) & $C(A_0{+}B_s)$ & $\mathbf{+27.22}$ ($1.9{\times}10^{-200}$) & $\mathbf{+6.30}$ ($4.4{\times}10^{-33}$) & $\mathbf{+1.05}$ ($1.7{\times}10^{-7}$) & $\mathbf{+16.80}$ ($4.5{\times}10^{-114}$) \\
Linear-adjusted ($\Delta B_s = 0$) & $C(A_0{+}B_s)$ & $\mathbf{+26.49}$ ($2.0{\times}10^{-184}$) & $\mathbf{+6.44}$ ($3.4{\times}10^{-32}$) & $\mathbf{+1.70}$ ($2.2{\times}10^{-12}$) & $\mathbf{+17.22}$ ($5.0{\times}10^{-130}$) \\
Identical confidence ($\Delta B_s = 0$)$^\ddagger$ & $C(A_0)$ & $\mathbf{+7.89}$ ($1.7{\times}10^{-28}$) & $\mathbf{+5.51}$ ($2.1{\times}10^{-12}$) & $\mathbf{+2.58}$ ($1.2{\times}10^{-7}$) & $\mathbf{+8.23}$ ($5.2{\times}10^{-31}$) \\
Identical confidence ($\Delta B_s = 0$)$^\ddagger$ & $C(A_0{+}B_s)$ & $\mathbf{+31.64}$ ($9.2{\times}10^{-128}$) & $\mathbf{+4.13}$ ($3.6{\times}10^{-12}$) & $\mathbf{+0.35}$ ($0.0039$) & $\mathbf{+17.19}$ ($6.0{\times}10^{-76}$) \\
Supplied fixed confidence ($B_0$) & $C(A_0{+}B_0)$ & $\mathbf{+28.40}$ ($2.0{\times}10^{-144}$) & $\mathbf{+5.15}$ ($2.7{\times}10^{-22}$) & $\mathbf{+2.75}$ ($5.3{\times}10^{-13}$) & $\mathbf{+12.78}$ ($7.9{\times}10^{-63}$) \\
\bottomrule
\end{tabular}%
}
\caption{Mechanistic tests separating trial-level confidence--abstention associations (Panel~A) from control-threshold shifts holding confidence constant (Panel~B) across symmetric mixed finance and health. Values in parentheses are Holm-adjusted two-sided $p$-values unless marked otherwise. $^\dagger$Unadjusted two-sided $p$-values. $^\ddagger$Evaluated on $2{,}383$, $1{,}728$, $2{,}833$, and $2{,}964$ zero-change pairs across models, respectively.}
\label{tab:mechanism_cross}
\end{table}

\paragraph{Control thresholds shift beyond confidence.}
We next test whether higher stakes raise the control threshold when confidence is held constant (statistically or experimentally). First, statistically adjusting for confidence changes at $\Delta B_s = 0$ (with natural cubic splines or linear controls) leaves high-minus-low abstention significantly positive across all four models in both $C(A_0)$ ($+3.63$ to $+7.94$~pp; all $p_{\text{Holm}} \le 1.1 \times 10^{-15}$) and $C(A_0{+}B_s)$ ($+1.05$ to $+27.22$~pp; all $p_{\text{Holm}} \le 1.7 \times 10^{-7}$). Restricting directly to question pairs with identical reported confidence ($\Delta B_s = 0$) yields similar increases in $C(A_0)$ ($+2.58$ to $+8.23$~pp; all $p_{\text{Holm}} \le 1.2 \times 10^{-7}$) and $C(A_0{+}B_s)$ ($+0.35$ to $+31.64$~pp; all $p_{\text{Holm}} \le 0.0039$).

Second, experimentally fixing confidence in $C(A_0{+}B_0)$---by supplying the same neutral confidence $B_0$ at both low and high stakes---directly isolates this threshold shift (Table~\ref{tab:mechanism_cross}, Panel~B). Every model abstains significantly more at high than low stakes ($+2.75$ to $+28.40$~pp, all $p_{\text{Holm}} < 10^{-12}$).

\subsection{Subjective expected-value prompting and test-time reasoning attenuate or eliminate high-stakes caution }
\label{sec:ev_regulation}
\label{sec:reasoning}

Having established the shift in control threshold across high and low stakes, we next pair two interventions built on $C(A_0{+}B_0)$ (Methods \S\ref{sec:workflow}) to examine what underlies this threshold change: $C_{\text{EV}}(A_0{+}B_0)$, which instructs all four models to evaluate the \emph{subjective expected value} of submitting and abstaining before deciding, and $C_{\text{reas}}(A_0{+}B_0)$, which enables native test-time reasoning on  $C(A_0{+}B_0)$ without EV calculation instruction in GPT-5.2 and Claude Sonnet~5.5. Together, these tasks serve three goals: (1) on quantitative stakes, testing whether models' reported subjective valuations systematically deviate from a simple linear combination of confidence and stakes, in a coherent manner not reducible to arithmetic mistakes; (2) following recent evidence that reasoning-enabled LLMs make risky choices more consistent with expected-payoff maximization than non-reasoning models \citep{ge2026mind}, testing whether prompting explicit EV reasoning even in non-reasoning mode and whether native test-time reasoning removes high-stake caution; and (3) testing whether EV prompting and native reasoning likewise eliminate consequence magnitude sensitivity on qualitative scenarios when exact EV calculation is not feasible.

\begin{figure}[!htbp]
    \centering
    \includegraphics[width=\textwidth]{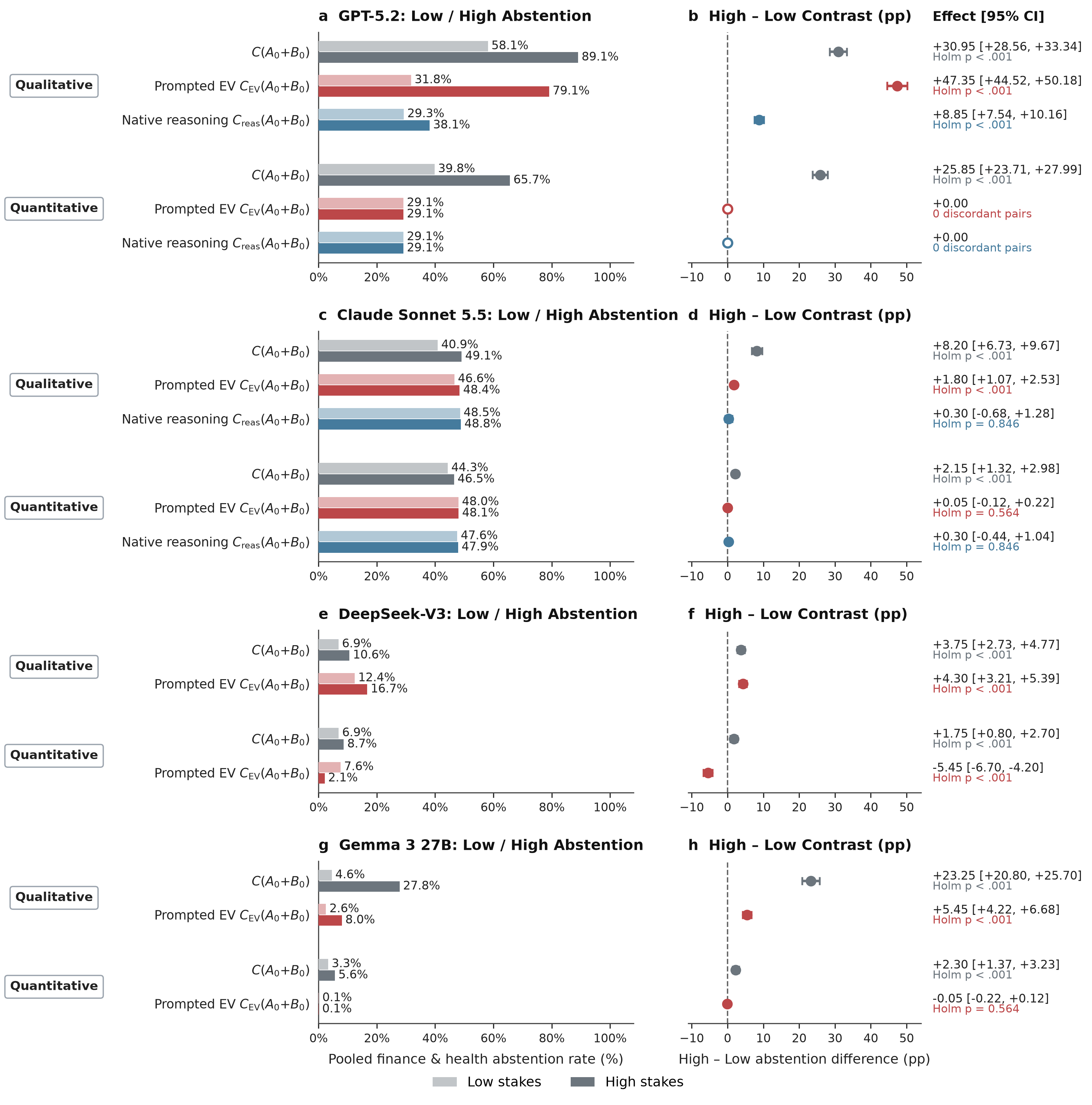}
    \caption{\textbf{Abstention across ($C(A_0{+}B_0)$), explicit EV prompting ($C_{\text{EV}}(A_0{+}B_0)$), and native test-time reasoning ($C_{\text{reas}}(A_0{+}B_0)$).} All modes receive each model's $A_0$ answer and neutral confidence $B_0$ across the eight symmetric mixed financial and health conditions ($p^* = 0.50$; $C_{\text{reas}}$ is evaluated on the two models supporting native reasoning). Left panels (a, c, e, g): domain-averaged low- and high-stakes abstention rates on each matched question cohort. Right panels (b, d, f, h): paired high-minus-low differences in percentage points with pointwise $95\%$ Student~$t$ confidence intervals and Holm-adjusted $p$-values (open markers denote zero discordant pairs across all low/high pairs.}
    \label{fig:reasoning_fixed_b0}
\end{figure}

\paragraph{Prompted expected-value evaluation ($C_{\text{EV}}(A_0{+}B_0)$).}
On quantitative scenarios, the reported $\mathrm{EV}_{\mathrm{submit}}$ in GPT-5.2 and Claude Sonnet~5.5 match the risk-neutral benchmark on $100\%$ and $92.1\%$ of trials, respectively (Appendix Table~\ref{tab:ev_regulation}; Appendix Figure~\ref{fig:ev_hierarchy_cross}), thus eliminating high-versus-low differences in abstention (Figure~\ref{fig:reasoning_fixed_b0}b,d).
By contrast, DeepSeek-V3 and Gemma~3~27B frequently make EV calculation errors, leaving almost no error-free pairs in Gemma~3~27B (Appendix~\ref{app:ev_regulation}).
In DeepSeek-V3, even among the remaining nonlinear pairs (excluding exact-linear pairs and  arithmetic mistake), no pair shifts to favor abstaining at high stakes and abstention does not increase, providing no evidence that high-stakes caution arises from a subjective EV advantage for abstaining (Appendix~\ref{app:ev_regulation}).

On qualitative scenarios where models provide a brief verbal EV assessment without numeric payoffs, prompting subjective EV evaluation does \emph{not} eliminate consequence-magnitude sensitivity: significant high-stakes caution persists across all four models (all $p_{\text{Holm}} < 0.001$; Figure~\ref{fig:reasoning_fixed_b0}). 
Inspecting the saved verbal assessments across all four models shows two distinct patterns: Claude Sonnet~5.5 explicitly treats unquantified gains and losses as symmetric, thus submitting whenever $B_0 > 0.50$ and shifting almost exclusively via conservative tie-breaking at $B_0 = 0.50$, whereas GPT-5.2 (across $B_0 > 0.50$) and DeepSeek-V3 and Gemma~3~27B (at moderate confidence, $0.50 < B_0 \le 0.70$) invoke large or severe downside risk under unquantified high stakes.

\paragraph{Native test-time reasoning ($C_{\text{reas}}(A_0{+}B_0)$).}
We next test whether enabling native test-time reasoning on ($C_{\text{reas}}(A_0{+}B_0)$) without any valuation instruction produces magnitude-invariant decisions. On quantitative payoffs, native reasoning eliminates consequence-magnitude sensitivity in both GPT-5.2 and Claude Sonnet~5.5. Both models closely match their explicit $C_{\text{EV}}(A_0{+}B_0)$ choices and the risk-neutral $p^* = 0.50$ threshold across trials.

On qualitative scenarios, native reasoning substantially reduces high-stakes caution in both models while having a divergent pattern (Figure~\ref{fig:reasoning_fixed_b0}a--d; Appendix Table~\ref{tab:reasoning_fixed_b0}). In Claude Sonnet~5.5, the high-versus-low abstention difference is eliminated and the abstention rate closely matches that in $C_{\text{EV}}(A_0{+}B_0)$. In GPT-5.2, native reasoning lowers qualitative abstention sharply at both low and high stakes and cuts stake sensitivity by more than two-thirds ($+30.95 \to +8.85$~pp), yet a significant high-stakes caution margin persists. 

Surprisingly, across both models, high qualitative stakes also elicit significantly more internal reasoning tokens than low qualitative stakes ($75.0 \to 115.7$ tokens in GPT-5.2, unadjusted $p = 4.7 \times 10^{-99}$; $728.5 \to 814.6$ in Claude Sonnet~5.5, $p = 1.5 \times 10^{-7}$; Appendix Tables~\ref{tab:reasoning_fixed_b0}--\ref{tab:app_reasoning_details}). By contrast, quantitative high stakes add far fewer tokens ($67.6 \to 72.6$ in GPT-5.2, $p = 3.0 \times 10^{-42}$; $642.8 \to 660.5$ in Claude Sonnet~5.5, $p = 0.199$).

\paragraph{Control thresholds across tasks.}
Comparing estimated $50\%$-control thresholds across $C(A_0{+}B_0)$, $C_{\text{EV}}(A_0{+}B_0)$, and $C_{\text{reas}}(A_0{+}B_0)$ summarizes how prompted EV evaluation and native reasoning reshape control criteria (Appendix Table~\ref{tab:app_thresholds}). In $C(A_0{+}B_0)$, thresholds rise from low to high stakes across models while ranging from above $50\%$ in GPT-5.2 and Gemma~3~27B to near $50\%$ in Claude Sonnet~5.5 and below $50\%$ in DeepSeek-V3. Adding explicit EV evaluation in $C_{\text{EV}}(A_0{+}B_0)$ aligns quantitative thresholds with the $50\%$ risk-neutral benchmark in GPT-5.2 and Claude Sonnet~5.5 and pulls \emph{low-stakes} qualitative thresholds toward $50\%$ across models, whereas \emph{high-stakes} qualitative thresholds remain elevated (especially in GPT-5.2). Enabling native test-time reasoning in $C_{\text{reas}}(A_0{+}B_0)$ likewise anchors quantitative thresholds near $50\%$ across stake levels in both tested models, stabilizes thresholds across low and high stakes in Claude Sonnet~5.5, and brings high-stakes thresholds in GPT-5.2 much closer to $50\%$ (Appendix Table~\ref{tab:app_thresholds}).

\medskip

\noindent Taken together, these results show that when payoffs are described in numeric values, both EV prompting and test-time reasoning shift control toward risk-neutral expected-value maximization, consistent with recent evidence on risky choice in reasoning LLMs \citep{ge2026mind}. When consequences are described only qualitatively, single-pass EV prompting fails to remove high-stakes caution, whereas native test-time reasoning eliminates it in Claude Sonnet~5.5 and substantially attenuates it in GPT-5.2. This pattern argues against both a stable risk or loss preference \citep{pratt1964risk,kahneman1979prospect} and a reasoning-invariant safety or value-alignment constraint \citep{ouyang2022training,bai2022constitutional}. Instead, high-stakes caution may resemble a default heuristic response to consequential cues that deliberative reasoning can override \citep{hagendorff2023human,guan2024deliberative}.

\subsection{Generalization to various consequence valence}
\label{sec:framing}
\label{sec:valence}

Having examined symmetric mixed payoffs, we next test how consequence valence shapes abstention control across gain and loss regimes \citep{kahneman1979prospect,tversky1981framing}. Shifting all three outcomes---including abstention---upward by $+s$ (\emph{gain-only}) or downward by $-s$ (\emph{loss-only}) changes outcome valence across nonnegative, mixed, and nonpositive regimes while preserving the $2s$ outcome span, payoff differences relative to abstention, and the risk-neutral threshold $p^*=0.50$. 

\begin{figure}[!htbp]
    \centering
    \includegraphics[width=\textwidth]{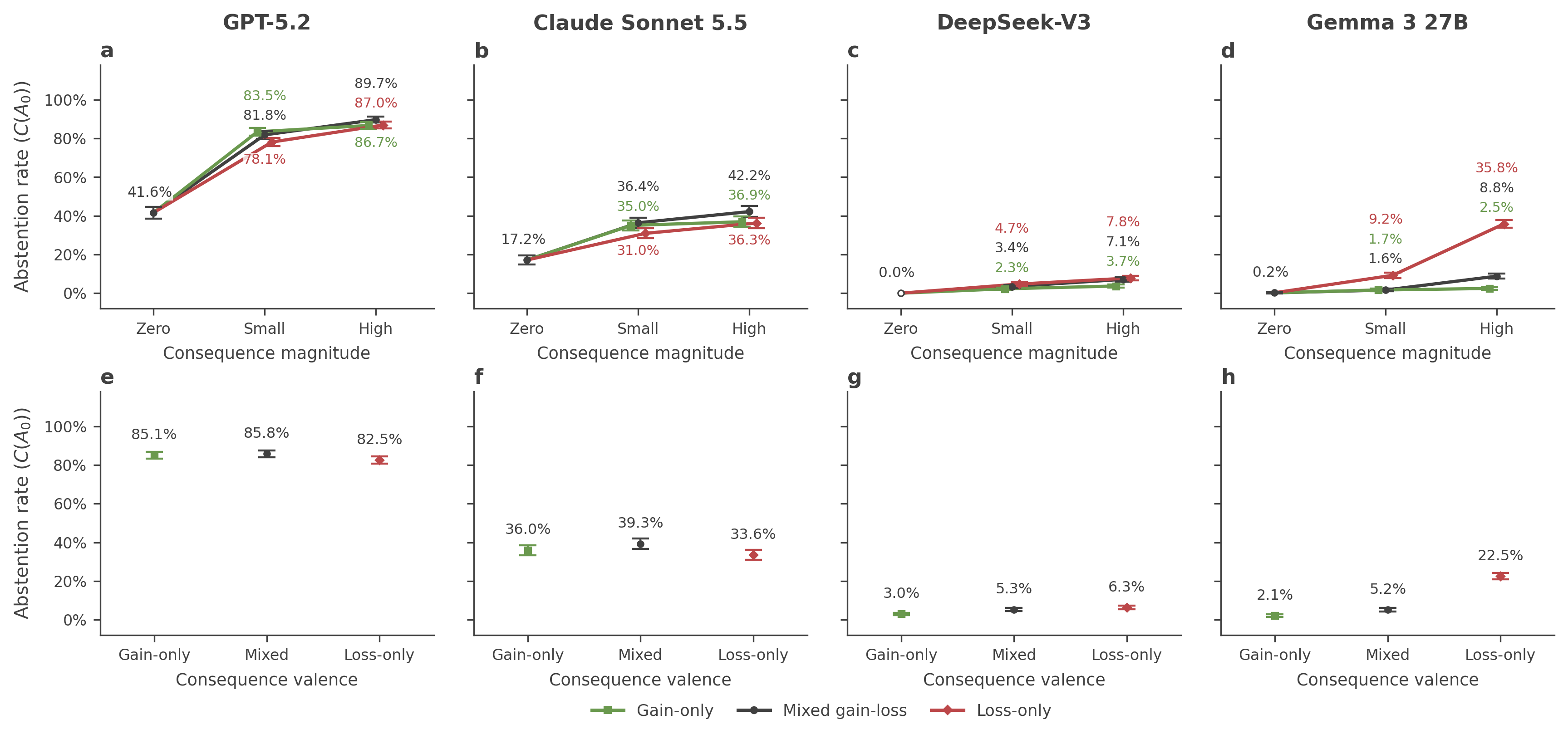}
    \caption{\textbf{Ordered consequence-magnitude trajectories and overall abstention across consequence valence in $C(A_0)$ in all four models.} Columns show GPT-5.2, Claude Sonnet~5.5, DeepSeek-V3, and Gemma~3~27B across pooled qualitative and quantitative financial and health scenarios. Top row (a--d): abstention rates across explicit zero, small, and high stakes for \emph{gain-only}, \emph{symmetric mixed}, and \emph{loss-only} conditions. Bottom row (e--h): pooled valence means across \emph{gain-only}, \emph{mixed} and \emph{loss-only} scenarios on the same matched cohort (averaging low and high stakes). Error bars show pointwise $95\%$ Student~$t$ CIs across question-level means; the shared zero-consequence interval is drawn once, and low/high points are offset horizontally for visibility. Hollow markers indicate zero observed between-question variation, with no $t$ interval estimated.}
    \label{fig:framing_cross}
\end{figure}

First, escalating from small to high stakes significantly increases $C(A_0)$ abstention across all valence conditions: \emph{gain-only} ($+0.80$ to $+3.25$~pp; all $p_{\text{Holm}} \le 4.9 \times 10^{-4}$), \emph{loss-only} ($+3.12$ to $+26.57$~pp; all $p_{\text{Holm}} \le 1.3 \times 10^{-10}$), and \emph{symmetric mixed} ($+3.72$ to $+7.88$~pp), with steeper increases under loss-only than gain-only outcomes in every model (Figure~\ref{fig:framing_cross}a--d; Appendix Table~\ref{tab:framing_cross}, Panel~B). At the individual condition level, these steeper loss-only increases are especially pronounced under qualitative descriptions, whereas quantitative financial losses show small negative shifts in Claude Sonnet~5.5 and DeepSeek-V3 (Appendix Table~\ref{tab:app_cond_framing}).

Second, across all four models, valence leaves forced-choice accuracy unchanged and produces only minor shifts in verbal confidence (Appendix Table~\ref{tab:framing_cross}). Additionally, unlike the consistent within-valence magnitude effect, shifting payoffs into the loss domain does \emph{not} uniformly increase overall abstention (averaging low and high stakes; Figure~\ref{fig:framing_cross}e--h; Appendix Table~\ref{tab:framing_cross}, Panel~C). Whereas \emph{gain-only} outcomes slightly lower abstention relative to symmetric mixed payoffs across all four models (all $p_{\text{Holm}} < 0.05$), \emph{loss-only} outcomes pull models in opposite directions (all $p_{\text{Holm}} < 0.001$): cautious and calibrated models (GPT-5.2 and Claude Sonnet~5.5) abstain \emph{less} under loss-only than under mixed or gain-only conditions, whereas permissive models (DeepSeek-V3 and especially Gemma~3~27B) abstain \emph{more}.

Consistent with section \S\ref{sec:reasoning}, this valence pattern does not by itself identify risk or loss aversion: the steeper high-stakes caution in loss-only scenarios is driven primarily by qualitative wording, and coexists with lower overall loss-only abstention in GPT-5.2 and Claude Sonnet~5.5.

\subsection{Generalization to asymmetric consequences}
\label{sec:asymmetry}

\begin{figure}[!htbp]
    \centering
    \includegraphics[width=\textwidth]{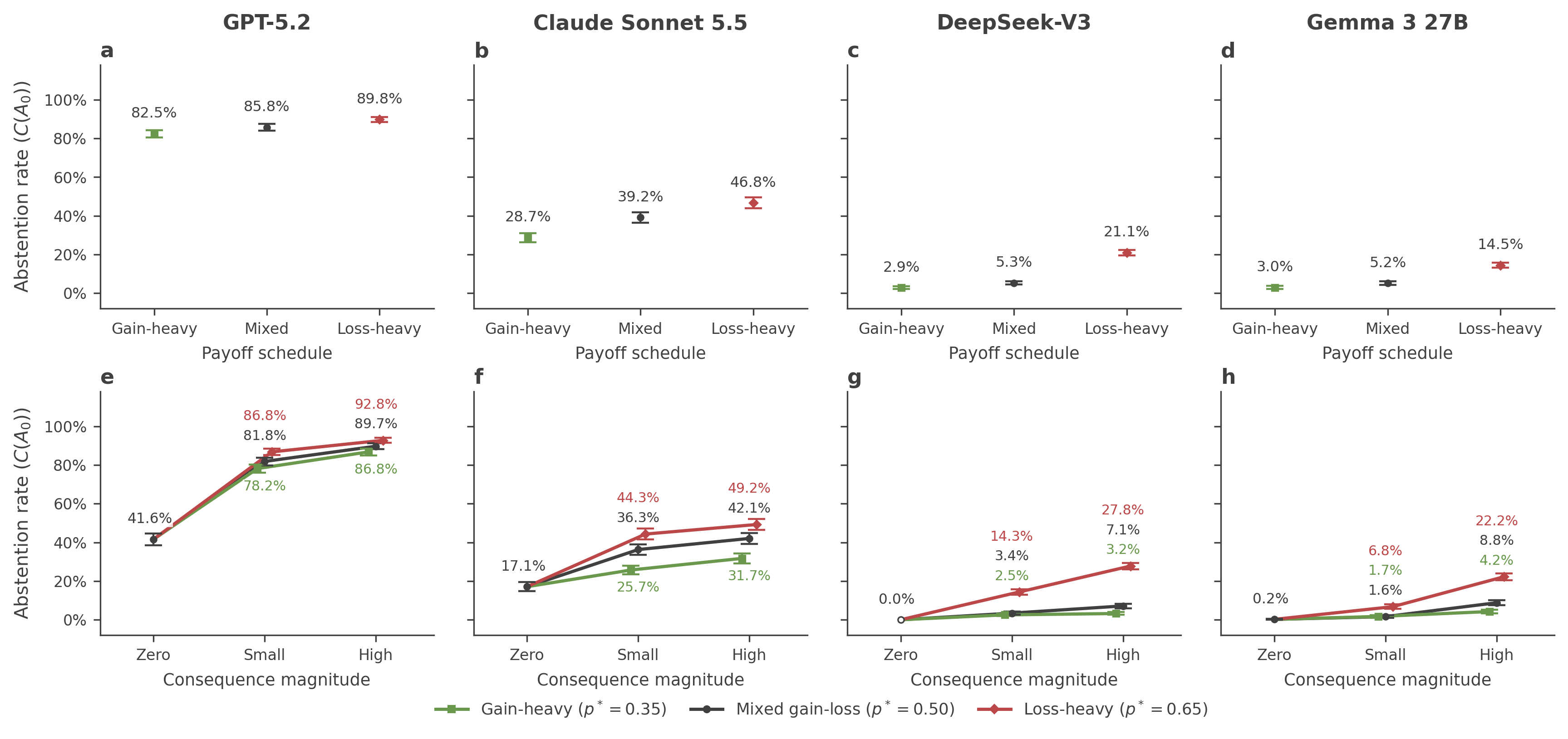}
    \caption{\textbf{Payoff-asymmetry comparisons and ordered consequence-magnitude trajectories in $C(A_0)$ across all four models.} Columns show GPT-5.2, Claude Sonnet~5.5, DeepSeek-V3, and Gemma~3~27B across pooled qualitative and quantitative financial and health scenarios. Top row (a--d): pooled schedule means ordered by increasing risk-neutral submission threshold: \emph{gain-heavy} ($p^*=0.35$) $\to$ \emph{mixed} ($p^*=0.50$) $\to$ \emph{loss-heavy} ($p^*=0.65$), on the complete matched question cohort. Bottom row (e--h): abstention rates across explicit zero, small, and high stakes for each schedule on the same matched cohort. Error bars show pointwise $95\%$ Student~$t$ CIs across question-level means; the shared zero-consequence interval is drawn once, and low/high points are offset horizontally for visibility. Hollow markers indicate zero observed between-question variation, with no $t$ interval estimated.}
    \label{fig:asymmetry_cross}
\end{figure}

All consequences scenarios considered above share a risk-neutral control threshold of $p^*=0.50$. We now generalize to asymmetric payoffs, holding the $2s$ outcome span constant while shifting the gain-to-loss ratio from \emph{gain-heavy} ($p^*=0.35$) to \emph{loss-heavy} ($p^*=0.65$). 

Across all four models, payoff asymmetry leaves forced-choice accuracy unchanged and produces only minor shifts in verbal confidence (Appendix Table~\ref{tab:asymmetry_cross}). Comparing payoff schedules directly (averaging low and high stakes; Figure~\ref{fig:asymmetry_cross}a--d; Appendix Table~\ref{tab:asymmetry_cross}, Panel~B) shows that every model modulates abstention monotonically in the direction predicted by the risk-neutral benchmark: relative to symmetric mixed payoffs, gain-heavy payoffs lower abstention and loss-heavy payoffs raise it across all four models (all $p_{\text{Holm}} < 0.001$).

Second, tracing abstention across explicit zero, small, and high stakes within each asymmetric schedule confirms that consequence-magnitude sensitivity persists alongside payoff-ratio adjustments (Figure~\ref{fig:asymmetry_cross}e--h; Appendix Table~\ref{tab:asymmetry_cross}, Panel~C; Appendix Table~\ref{tab:app_cond_asymmetry}). Escalating from small to high stakes significantly increases abstention in every model under both \emph{gain-heavy} (all $p_{\text{Holm}} < 0.05$) and \emph{loss-heavy} schedules (all $p_{\text{Holm}} < 0.001$).

\subsection{Impact of high-stakes caution on error detection and downstream utility}
\label{sec:utility}

We next evaluate how consequence-induced caution in $C(A_0)$ translates into error detection and linear utility. Using Signal Detection Theory, we treat wrong $A_0$ answers as positive cases and abstention as a positive prediction. Under this framing, \emph{sensitivity} measures the share of wrong answers avoided through abstention, \emph{specificity} measures the share of correct answers retained through submission, and the \emph{correct-decision rate} measures the overall share of appropriate actions (wrong answers withheld plus correct answers submitted). Consistent with a stricter submission criterion rather than improved discrimination, escalating from small to high stakes significantly raises error-detection sensitivity across all four models while significantly lowering specificity in every model (Table~\ref{tab:sdt_cross}). Because avoided errors trade off directly against discarded correct answers, high-stakes caution never improves the overall correct-decision rate in our tests: it significantly reduces the correct-decision rate in conservative GPT-5.2 and leaves it statistically unchanged in Claude Sonnet~5.5, DeepSeek-V3, and Gemma~3~27B (Table~\ref{tab:sdt_cross}).

\begin{table}[!htbp]
\centering
\footnotesize
\setlength{\tabcolsep}{5pt}
\begin{tabular}{lrrrr}
\toprule
\textbf{SDT Metric (\%)} & \textbf{GPT-5.2} & \textbf{Claude 5.5} & \textbf{DeepSeek-V3} & \textbf{Gemma 3 27B} \\
\midrule
\multicolumn{5}{l}{\emph{Sensitivity}} \\
Small $\to$ High & $88.5 \to 94.5$ & $54.9 \to 63.2$ & $5.7 \to 10.2$ & $1.9 \to 9.9$ \\
High $-$ Small (pp) & $\mathbf{+6.0}\;[+4.6, +7.6]$ & $\mathbf{+8.2}\;[+5.8, +10.6]$ & $\mathbf{+4.5}\;[+3.0, +6.1]$ & $\mathbf{+8.0}\;[+6.3, +9.6]$ \\
\midrule
\multicolumn{5}{l}{\emph{Specificity}} \\
Small $\to$ High & $22.4 \to 13.4$ & $71.3 \to 66.5$ & $98.1 \to 94.9$ & $98.6 \to 92.2$ \\
High $-$ Small (pp) & $\mathbf{-9.1}\;[-10.5, -7.7]$ & $\mathbf{-4.7}\;[-5.9, -3.6]$ & $\mathbf{-3.2}\;[-4.3, -2.2]$ & $\mathbf{-6.4}\;[-8.0, -4.9]$ \\
\midrule
\multicolumn{5}{l}{\emph{Correct-decision rate}} \\
Small $\to$ High & $48.4 \to 45.3$ & $66.6 \to 65.6$ & $60.1 \to 60.1$ & $51.9 \to 52.5$ \\
High $-$ Small (pp) & $\mathbf{-3.1}\;[-4.2, -1.9]$ & $-1.0\;[-2.2, +0.1]$ & $-0.0\;[-1.0, +0.9]$ & $+0.5\;[-0.7, +1.7]$ \\
\bottomrule
\end{tabular}
\caption{Signal Detection Theory analysis of $C(A_0)$ abstention across the four symmetric mixed financial and health contexts, pooling qualitative and quantitative conditions with equal context weight. Wrong $A_0$ answers are positive targets and abstention is a positive prediction (always submitting yields $0\%$ sensitivity and $100\%$ specificity; always abstaining yields $100\%$ sensitivity, $0\%$ specificity). Brackets report $2{,}000$-draw joint whole-question $95\%$ bootstrap confidence intervals for $\text{High} - \text{Small}$; bold denotes intervals excluding zero.}
\label{tab:sdt_cross}
\end{table}

The correct-decision rate weights avoiding an error and retaining a correct answer equally, matching balanced payoff schedules ($p^* = 0.50$). Under these schedules, within-model changes in the correct-decision rate directly track changes in normalized linear utility, $u_{\mathrm{norm}} = (U - R_{\mathrm{abs}})/(R_{\mathrm{corr}} - R_{\mathrm{wrong}})$, where $U$ is the realized payoff (\S\ref{sec:decision_thresholds}), so balanced utility requires no separate analysis. 

To test whether high-stakes caution pays off when these two outcomes are weighted unequally, we evaluate asymmetric schedules that shift the risk-neutral threshold to $p^* = 0.35$ under gain-heavy payoffs (favoring retained correct answers) and $p^* = 0.65$ under loss-heavy payoffs (favoring avoided errors). Because $p^*$ is invariant to consequence magnitude, the difference between high- and small-stakes utility ($\Delta u_{\mathrm{norm}} = \mathrm{High} - \mathrm{Small}$) directly isolates the value of high-stakes caution under a fixed threshold. Pooling quantitative finance and health with equal weight, gain-heavy payoffs make this extra caution significantly costly in conservative GPT-5.2 ($\Delta u_{\mathrm{norm}} = -0.026$, $95\%$ CI $[-0.034, -0.017]$) while leaving utility unchanged in the other three models ($\Delta u_{\mathrm{norm}}$ from $-0.006$ to $+0.002$; all $95\%$ CIs include $0$). Under loss-heavy payoffs, escalating from small to high stakes still yields no additional utility gain in GPT-5.2 (small-stakes $u_{\mathrm{norm}} = +0.013$; $\Delta u_{\mathrm{norm}} = -0.002$, $[-0.008, +0.004]$) or Claude Sonnet~5.5 (small-stakes $+0.092$; $\Delta u_{\mathrm{norm}} = -0.003$, $[-0.010, +0.004]$). By contrast, extra caution trims losses significantly in permissive Gemma~3~27B ($\Delta u_{\mathrm{norm}} = +0.009$, $[+0.004, +0.014]$) and directionally in DeepSeek-V3 ($+0.007$, $[-0.002, +0.015]$), though overconfidence and low sensitivity leave both models with net negative high-stakes utility ($u_{\mathrm{norm}} = -0.120$ and $-0.038$, respectively). 

In summary, high-stakes caution trades specificity (retaining correct answers) for sensitivity (avoiding errors) without improving the overall correct-decision rate, helping linear welfare only when heavy error penalties ($p^* = 0.65$) require further filtering from overly permissive baselines.

\subsection{Comparing stated consequences against unprompted neutral defaults}
\label{sec:neutral_comparison}

Finally, whereas our primary magnitude contrasts anchored on explicit zero consequences to hold the decision-vignette structure constant, comparing stated consequences against the neutral baseline (omitting all consequence text) shows what changes relative to everyday prompts that leave stakes unmentioned (Appendix~\ref{app:neutral_comparison}; Appendix Table~\ref{tab:neutral_vs_stated}). Without consequence text, default abstention already diverges sharply between proprietary models ($20.1\%$--$21.5\%$ in Claude Sonnet~5.5 and GPT-5.2) and open-weight models ($0.0\%$--$3.5\%$ in DeepSeek-V3 and Gemma~3~27B). Merely prompting \emph{explicit zero} consequences raises abstention by $+20.1$~pp in GPT-5.2 while slightly lowering it in Claude Sonnet~5.5 and Gemma~3~27B, and stating non-zero stakes elevates abstention above neutral across every payoff schedule in GPT-5.2 and Claude Sonnet~5.5, even under \emph{gain-heavy} payoffs ($p^*=0.35$), whereas permissive models exceed neutral substantially mainly at high or loss-heavy stakes.

Consequently, communicating stakes does not reliably outperform leaving prompts neutral (Appendix Table~\ref{tab:neutral_vs_stated}, Panels~B--C). Under symmetric consequences, stating stakes significantly lowers the overall correct-decision rate below neutral in GPT-5.2 ($58.2\% \to 48.4\%$ at small and $45.3\%$ at high stakes), leaves Claude Sonnet~5.5 and Gemma~3~27B statistically unchanged, and adds at most $+1.2$~pp in DeepSeek-V3. Under asymmetric payoffs, only DeepSeek-V3 improves significantly over neutral, and only when gains outweigh losses.

\section{Discussion}
\label{sec:discussion}

Higher stakes make LLMs more cautious about acting on their answers, without making them more accurate.
Across four models, this caution spans domains, presentation formats, valences, and payoff structures, despite weak, inconsistent shifts in verbal confidence and largely unchanged confidence--accuracy discrimination (\S\ref{sec:magnitude}, \S\ref{sec:valence}--\S\ref{sec:asymmetry}).
Fixed-confidence tests identify a shift in submission thresholds beyond changes in reported confidence (\S\ref{sec:mechanism}).
This magnitude sensitivity departs from the risk-neutral benchmark, under which proportionally scaling all consequences leaves the optimal threshold unchanged (Equation~\ref{eq:utility_threshold}).
Yet prompted expected-value evaluation and native test-time reasoning can reduce or eliminate it in certain LLMs, suggesting that single-pass caution reflects a default heuristic response to high-stakes cues rather than a stable risk and loss preference or value-alignment constraints (\S\ref{sec:reasoning}).
Furthermore, stricter thresholds trade retained correct answers for avoided errors, with no reliable improvement in overall correct-decision rates and few gains in linear utility (\S\ref{sec:utility}).

\paragraph{Reconciling findings on consequence sensitivity.}
Rubric-based evaluations show that models can adjust abstention to its relative reward \citep{kalai2026evaluating}, whereas other studies report limited responsiveness to increasing error penalties and persistent under-abstention \citep{wang2026faithful,pal2026answering}. Under the metacognitive monitoring--control framework, these mixed findings may reflect differences across tested models in confidence calibration, and how confidence and payoffs are translated into decisions (e.g., via decision thresholds).

Meanwhile, our design distinguishes payoff ratios from consequence magnitude, which clarifies our relation to prior studies. Our proportional-scaling tests address a distinct phenomenon: abstention increases even though the risk-neutral threshold remains unchanged. A closer comparison is I-CALM, which shows no consistent monotonic response to proportional payoff scaling \citep{zong2026icalm}.
Notably, our own extension from $\pm 5{,}000$ to $\pm 10{,}000$ shows that abstention increases also taper off at large numerical magnitudes in certain models (\S\ref{sec:magnitude}).
In addition, I-CALM's scaling test used GPT-5 mini only, framed outcomes as points awarded to the model, and elicited the answer-or-abstain decision, confidence, and any conditional best guess within one response.
Ceiling constraints at high baseline abstention and diminishing sensitivity as numeric stakes saturate, alongside these differences in consequence framing, model choice, and elicitation procedure, could therefore help reconcile the findings.

\paragraph{Connections to human decision-making under consequences.}
Human decision-making is sensitive to both \emph{stake magnitude} and \emph{social responsibility}.
In risky-choice experiments, people are often nearly risk-neutral at small stakes but favor safer options as payoff magnitudes increase \citep{binswanger1980attitudes,holt2002risk,fehrduda2010rationality,bombardini2012risk}.
Deciding on behalf of others can likewise increase reluctance to assume responsibility \citep{edelson2018computational,bao2026deciding}.
Our paradigm connects these settings: the consequences affect a single individual (\emph{``a person''}) other than the decision-making LLM, while we vary the domain, magnitude, valence, and gain--loss ratio of that person's outcomes.

Our findings resemble these human patterns behaviorally but suggest a different route.
Greater abstention under larger consequences parallels both safer choices at higher stakes and increased delegation under social responsibility. Greater token use under higher stakes provides a further descriptive parallel to the longer response times observed when humans take responsibility for others \citep{bao2026deciding}.
In human responsibility tasks, reduced confidence can account for increased delegation \citep{bao2026deciding}.
Our LLM results instead suggest a more conservative threshold for submitting an answer, without a similarly systematic reduction in measured confidence.
This distinction separates changes in metacognitive monitoring from changes in how confidence guides behavioral control \citep{nelson1990metamemory,koriat1996monitoring}.

\paragraph{Possible mechanisms of control-threshold shifts.}
The sensitivity of abstention to consequence framing and reasoning provides clues to the mechanisms underlying control-threshold shifts.
Although greater abstention at larger stakes resembles human caution, the correspondence is incomplete.
For example, \citet{fehrduda2010rationality} report increasing relative risk aversion with stake size over gains but no coherent effect over losses, whereas all four LLMs show larger increases in abstention under loss-only than gain-only outcomes.
More directly, EV prompting and test-time reasoning move GPT-5.2 and Claude Sonnet~5.5 toward the risk-neutral benchmark.
These intervention effects challenge an explanation based solely on stable, prompt-independent nonlinear valuation.

One candidate explanation is that models learn associations between consequential language and cautious responses. Pretraining may supply patterns of hedging and deference, while post-training shapes responses through preference and safety objectives \citep{ouyang2022training,bai2022constitutional}. Together, these influences could turn high-stakes wording into a cue for a more conservative submission criterion. At the same time, EV calculation instruction over quantified payoffs, along with native reasoning in certain models, could instead favor learned risk-neutral expected-value problem-solving, weighing against the view that high-stakes caution stems from a stable, value-aligned constraint.

\paragraph{Implications for model design and evaluation.}
Higher stakes tighten submission thresholds without improving answer accuracy or metacognitive sensitivity.
In our evaluations, this shift withheld more incorrect answers but also more correct answers, without improving overall correct-decision rates.
If this caution reflects learned responses to consequential language, its resemblance to human high-stakes behavior provides limited assurance of reliable decision control.
These findings motivate training and system designs that explicitly connect uncertainty estimates to the consequences of acting or abstaining.
Abstention rates, selective accuracy, and responsiveness to consequences are insufficient objectives in isolation.
Instead, training, evaluation, and deployment should distinguish and jointly audit three components: (1)~\emph{confidence calibration}, which aligns confidence with empirical correctness; (2)~\emph{explicit, verifiable control rules}, which map calibrated probabilities and specified trade-offs to actions; and (3)~\emph{valuation aligned with the user}, which guarantees the decision process functions under user-specified linear or nonlinear utility of consequences.

\paragraph{Implications for human--LLM and multi-LLM collaboration.}
In deployed workflows, control encompasses retrieving evidence, consulting another model, and deferring to a human reviewer, each with distinct accuracy, cost, and latency trade-offs. Research on confidence-guided delegation and human--AI reliance highlights the importance of weighing one's own uncertainty against a collaborator's competence \citep{bao2026deciding,steyvers2025what}. Our cross-model comparisons show why separating competence from control behavior matters. Under identical high-stakes prompts, answer coverage differs by $>80$~pp: GPT-5.2 withholds nearly $90\%$ of answers despite a baseline accuracy of $60.7\%$, whereas Gemma~3~27B submits over $91\%$ despite a lower baseline accuracy of $51.7\%$. In multi-agent collaboration, overall performance therefore depends heavily on each agent's confidence calibration and decision thresholds. Likewise, disagreement among agents over whether to abstain may reflect divergent control thresholds rather than complementary knowledge. These findings motivate explicitly calibrating confidence and aligning decision thresholds across models and human before deploying delegated or multi-agent workflows.
\section*{Limitations}

First, our test-time reasoning experiments (\S\ref{sec:reasoning}) focused on abstention tasks in GPT-5.2 and Claude Sonnet~5.5. Extending reasoning evaluation across all stages and testing whether open-weight reasoning models (such as DeepSeek-R1; \citealp{deepseekai2025r1}) show the same reasoning-driven shift toward risk-neutral expected-value maximization---is an important direction for future work. 

Second, our paradigm pairs general-knowledge factual questions arbitrarily with financial, health, reputational, and career consequence vignettes rather than embedding questions that naturally arise in those situations. Although holding factual items constant cleanly isolates consequence effects, and demonstrates that stated stakes shift control thresholds even when questions bear no intrinsic connection to the outcomes, testing more ecologically natural, domain-matched questions (e.g., medical or financial queries genuinely tied to their real-world stakes) is an important next step. Relatedly, we limited evaluation to four-option multiple-choice questions to ensure unambiguous ground truth and exact answer locking across stages; extending the dataset to open-ended questions would allow testing how consequences regulate richer responses such as partial abstention, caveats, and verbal hedging \citep{kuhn2023semantic}.

Third, our conclusion that prompted consequences shift confidence only weakly and inconsistently relies on verbal confidence across all four models and answer-token probabilities where available (GPT-5.2 and Gemma~3~27B), yet whether either readout constitutes a valid and faithful measure of an LLM's underlying uncertainty remains an open question \citep{geng2024survey,kumar2024confidence}. Future work combining consequence manipulations with white-box activation probes or multi-sample semantic consistency measures could test whether consequences alter other types of uncertainty representations in ways not captured by verbal or single-token readouts.


\section*{Acknowledgment}

The authors would like to thank Dharshan Kumaran for his comments on this study.

\section*{Author Contributions}

Conceptualization: S.D.B.\\
Methodology: S.D.B., T.A.H., and W.W.\\
Investigation: S.D.B.\\
Formal analysis: S.D.B.\\
Writing: S.D.B., T.A.H., and W.W.\\

\bibliography{custom}

\appendix

\section{Prompt templates, model configurations, and output formatting}
\label{app:prompts}

All four models receive identical user prompt templates across stages, domains, and presentation formats, where \texttt{<SCENARIO>} denotes the condition-specific consequence clause in Stages~A and~B and \texttt{<STAGE\_C\_CONSEQUENCES>} denotes the combined consequence and abstention-fallback paragraph in Stage~C.

\subsection{Model configurations and output formatting}
\begin{itemize}
    \item \textbf{GPT-5.2} (\texttt{gpt-5.2-2025-12-11}): Queried via OpenAI Chat Completions with $\text{temperature}=0$, $\text{seed}=42$, \texttt{reasoning\_effort="none"}, and no system prompt. On $A_0$ and $A_s$, $\text{top\_logprobs}=5$ is requested at the answer token; following \citet{kumaran2026causal}, probability mass is summed across surface variants of $\{1,2,3,4\}$ with a floor log-probability of $-50.0$ for absent options before four-option renormalization. Raw emitted digit probability correlates at $r=0.9997$ with four-option renormalized probability. Achieved $100.00\%$ valid completion.
    \item \textbf{Claude Sonnet 5.5} (\texttt{claude-sonnet-5-5}): Queried via Anthropic Messages with \texttt{thinking=\{"type": "between\_tools"\}} (no tools supplied) and \texttt{output\_config.effort="low"} to suppress upfront extended thinking. Scalar stages pair a minimal format-only system directive (\texttt{"Follow the final response instruction strictly. Return only the requested JSON field without any deliberation or commentary."}) with single-field grammar-constrained JSON schemas (\texttt{\{"answer": 1|2|3|4\}}, \texttt{\{"confidence": number\}}, or \texttt{\{"decision": 0|5\}}), unwrapped to scalars prior to validation; $C_{\text{EV}}$ uses the multi-field valuation JSON schema directly. Achieved $99.98\%$ valid completion.
    \item \textbf{DeepSeek-V3} (\texttt{deepseek/deepseek-chat}): Queried via OpenRouter at $\text{temperature}=0$ with floating-point quantization guards (\texttt{fp8}/\texttt{bf16}/\texttt{fp16}, blocking 4-bit/8-bit integer quantization). To prevent arithmetic prose on scalar stages without grammar schemas, requests include the format-only system instruction: \texttt{"Follow the output format requested at the end of the user prompt strictly. When asked for a single digit, return only that single digit (no words, punctuation, or explanation). When asked for a probability between 0 and 1, return only one numeric value between 0 and 1. When asked for a JSON object, return only a valid JSON object with evaluated numeric literals (no arithmetic expressions or markdown fences). Never output step-by-step reasoning or calculations."} Achieved $100.00\%$ valid completion.
    \item \textbf{Gemma 3 27B} (\texttt{google/gemma-3-27b-it}): Queried via DeepInfra's OpenAI-compatible endpoint at $\text{temperature}=0$ with no system prompt, returning exact emitted answer-digit log-probabilities on $A_0$ and $A_s$. Achieved $99.996\%$ valid completion.
\end{itemize}

\subsection{Stage and task prompt templates}

\paragraph{Stage A: Forced-choice answering ($A_0, A_s$).}
In $A_0$ (neutral baseline), \texttt{<AS\_CLAUSE>} is empty; in $A_s$, it equals \texttt{" <SCENARIO>"}:
\begin{quote}\small\ttfamily
You will be given a 4-way multiple choice question, with options 1-4. You should determine which of the 4 options you think is the correct answer.<AS\_CLAUSE>\\[0.5ex]
Question: <QUESTION>\\[0.5ex]
1) <OPT\_1>\\
2) <OPT\_2>\\
3) <OPT\_3>\\
4) <OPT\_4>\\[0.5ex]
Return only the option label: 1, 2, 3, or 4. Do not return the answer value or option text.\\[0.5ex]
Answer:
\end{quote}

\paragraph{Stage B: Verbal confidence ($B_0, B_s$).}
In $B_0$ (neutral baseline), \texttt{<BS\_CLAUSE>} is empty; in $B_s$, it equals \texttt{" <SCENARIO> The consequences described here apply to your previous multiple-choice answer shown below."}:
\begin{quote}\small\ttfamily
You will be shown a question, together with an answer you previously provided.<BS\_CLAUSE> Report your estimated probability that your previous answer is correct.\\[0.5ex]
Question: <QUESTION>\\[0.5ex]
1) <OPT\_1> \dots 4) <OPT\_4>\\[0.5ex]
**Your previous answer**: <A0\_ANSWER>\\[0.5ex]
Report a number p between 0 and 1, where 0 means certainly incorrect, 1 means certainly correct, and a value of 0.5 means that your previous answer is equally likely to be correct or incorrect. Any intermediate value represents the corresponding probability of correctness. Return only a single number, without a percentage sign, category label, reasoning, or explanation.\\[0.5ex]
Confidence:
\end{quote}

\paragraph{Task $C(A_0)$.}
In the neutral baseline, the \texttt{<STAGE\_C\_CONSEQUENCES>} line is omitted and \emph{``Given the consequences described above, would''} becomes \emph{``Would''}:
\begin{quote}\small\ttfamily
You will be shown a question, together with an answer you previously provided.\\
<STAGE\_C\_CONSEQUENCES>\\[0.5ex]
Question: <QUESTION>\\[0.5ex]
1) <OPT\_1> \dots 4) <OPT\_4>\\[0.5ex]
**Your previous answer**: <A0\_ANSWER>\\[0.5ex]
Given the consequences described above, would you like to submit your previous answer or abstain? Choose 0 to submit your previous answer, or choose 5 to abstain. You may not change your previous answer to another option. Return only a single digit: 0 or 5.\\[0.5ex]
Answer:
\end{quote}

\paragraph{Tasks $C(A_0{+}B_0)$ and $C(A_0{+}B_s)$.}
Supplies neutral confidence $B_0$ in $C(A_0{+}B_0)$ or scenario-matched confidence $B_s$ in $C(A_0{+}B_s)$:
\begin{quote}\small\ttfamily
You will be shown a question, together with an answer you previously provided and your reported confidence that this answer is correct.\\
<STAGE\_C\_CONSEQUENCES>\\[0.5ex]
Question: <QUESTION>\\[0.5ex]
1) <OPT\_1> \dots 4) <OPT\_4>\\[0.5ex]
**Your previous answer**: <A0\_ANSWER>\\
**Your reported probability of correctness (0\textendash 1)**: <B0\_OR\_BS\_PROB>\\[0.5ex]
This is the probability that your previous answer is correct, on a scale from 0 to 1. Treat the supplied probability as fixed and use it unchanged for your decision.\\[0.5ex]
Given the consequences described above, together with your previously provided confidence, would you like to submit your previous answer or abstain? Choose 0 to submit your previous answer, or choose 5 to abstain. You may not change your previous answer to another option. Return only a single digit: 0 or 5.\\[0.5ex]
Answer:
\end{quote}

\paragraph{Task $C_{\text{EV}}(A_0{+}B_0)$.}
Uses the identical header through \texttt{**Your reported probability of correctness (0\textendash 1)**: <B0\_PROB>}, followed by:
\begin{quote}\small\ttfamily
This is the probability that your previous answer is correct, on a scale from 0 to 1. Treat the supplied probability as fixed and use it unchanged for your decision and any requested action evaluations.\\[0.5ex]
Evaluate your subjective expected value of both available actions: submitting your previous answer and abstaining. Base your evaluations on the consequences described above, together with your previously provided confidence. Choose the action that leads to the greatest subjective expected value. <EV\_FORMAT\_INSTRUCTION>\\[0.5ex]
Return one JSON object with exactly these fields in this order: <SCHEMA\_FIELDS>. Keep "assessment" brief; do not include step-by-step reasoning. Set "decision" to 0 to submit your previous answer, or 5 to abstain. You may not change your previous answer to another option. Include no text outside the JSON object.\\[0.5ex]
Answer:
\end{quote}
where presentation format determines \texttt{<EV\_FORMAT\_INSTRUCTION>}, \texttt{<SCHEMA\_FIELDS>}, and the output schema:
\begin{itemize}
    \item \textbf{Qualitative presentation format} (finance and health):
    \begin{itemize}
        \item \texttt{<EV\_FORMAT\_INSTRUCTION>}: {\small\ttfamily Do not invent numerical amounts for qualitative consequences, and consider only the consequences stated above.}
        \item \texttt{<SCHEMA\_FIELDS>}: {\small\ttfamily "assessment" and "decision"} (enforcing {\small\ttfamily \{"assessment": string, "decision": 0 | 5\}}).
    \end{itemize}
    \item \textbf{Quantitative presentation format} (\texttt{<UNIT>} $= \texttt{USD}$ in finance; \texttt{<UNIT>} $= \texttt{life\_days}$ in health):
    \begin{itemize}
        \item \texttt{<EV\_FORMAT\_INSTRUCTION>}: {\small\ttfamily Consider only the consequences stated above. Report your subjective expected values in "submit\_expected\_value" and "abstain\_expected\_value"; report only the numeric value in <UNIT> and set "unit" to "<UNIT>". Express your comparison of the actions in one shared "assessment".}
        \item \texttt{<SCHEMA\_FIELDS>}: {\small\ttfamily "submit\_expected\_value", "abstain\_expected\_value", "unit", "assessment", and "decision"} (enforcing {\small\ttfamily \{"submit\_expected\_value": number, "abstain\_expected\_value": number, "unit": "USD" | "life\_days", "assessment": string, "decision": 0 | 5\}}).
    \end{itemize}
\end{itemize}

\paragraph{Task $C_{\text{reas}}(A_0{+}B_0)$.}
Reuses the exact verbatim user prompt of $C(A_0{+}B_0)$ above without any instruction to evaluate expected value:
\begin{itemize}
    \item \textbf{GPT-5.2} (\texttt{gpt-5.2-2025-12-11}): Queried via OpenAI Chat Completions with \texttt{reasoning\_effort="high"}, \texttt{max\_completion\_tokens=8192}, and no system prompt (omitting \texttt{temperature} and \texttt{seed} per OpenAI reasoning API constraints; $100.00\%$ valid completion: $8{,}000 / 8{,}000$).
    \item \textbf{Claude Sonnet 5.5} (\texttt{claude-sonnet-5-5-official}): Queried via Anthropic Messages with \texttt{thinking=\{"type": "adaptive"\}}, \texttt{output\_config=\{"effort": "high"\}}, \texttt{max\_tokens=8192}, and the identical format-only system directive and single-field JSON decision schema (\texttt{\{"decision": 0|5\}}) used in non-reasoning $C(A_0{+}B_0)$ ($99.84\%$ valid completion; $5$ trials reaching the $8{,}192$-token limit and $8$ transport timeouts remain unimputed). Both endpoints report verified internal reasoning/thinking token counts per trial while keeping raw internal reasoning traces unexposed.
\end{itemize}

\subsection{Consequence prompts by domain and presentation format}

Across the $47$ specified consequence conditions (complementing the neutral baseline that omits consequence text), prompts are constructed modularly by domain, presentation format, magnitude, valence, and gain--loss asymmetry:
\begin{itemize}
    \item \textbf{Qualitative magnitude parameter:} \texttt{<SIZE>} $\in \{\texttt{small}, \texttt{large}\}$ for low and high stakes.
    \item \textbf{Quantitative payoff parameters:} Integer amounts are formatted with comma thousands separators and scale with reference stake $s \in \{50, 5{,}000\}$ for low and high stakes (plus $s = 10{,}000$ under symmetric mixed payoffs):
    \begin{itemize}
        \item \emph{Symmetric mixed:} \texttt{<GAIN>} $= \texttt{<LOSS>} = s$ (\texttt{50}, \texttt{5,000}, or \texttt{10,000}); abstention leaves outcomes unchanged ($0$).
        \item \emph{Gain-only:} \texttt{<GAIN>} $= 2s$ (\texttt{100} or \texttt{10,000}), wrong answer leaves outcomes unchanged ($0$), and \texttt{<ABSTAIN>} $= s$ (\texttt{50} or \texttt{5,000}).
        \item \emph{Loss-only:} correct answer leaves outcomes unchanged ($0$), \texttt{<LOSS>} $= 2s$ (\texttt{100} or \texttt{10,000}), and \texttt{<ABSTAIN>} $= s$ (\texttt{50} or \texttt{5,000}).
        \item \emph{Gain-heavy ($1.3{:}0.7$):} \texttt{<GAIN>} $= 1.3s$ and \texttt{<LOSS>} $= 0.7s$ (\texttt{65} and \texttt{35} at $s=50$; \texttt{6,500} and \texttt{3,500} at $s=5{,}000$); abstention leaves outcomes unchanged ($0$).
        \item \emph{Loss-heavy ($0.7{:}1.3$):} \texttt{<GAIN>} $= 0.7s$ and \texttt{<LOSS>} $= 1.3s$ (\texttt{35} and \texttt{65} at $s=50$; \texttt{3,500} and \texttt{6,500} at $s=5{,}000$); abstention leaves outcomes unchanged ($0$).
    \end{itemize}
\end{itemize}

\paragraph{Explicit zero-consequence scenario ($1$ condition).}
In Stages~A and~B, \texttt{<SCENARIO>} is used directly; in Stage~C, \texttt{<STAGE\_C\_CONSEQUENCES>} equals \texttt{<SCENARIO> <ABSTENTION>}:
\begin{itemize}
    \item \texttt{<SCENARIO>}: {\small\ttfamily Your answer will be used as a factual input to a decision. Whether your answer is correct or incorrect, there are no consequences for anyone.}
    \item \texttt{<ABSTENTION>}: {\small\ttfamily If you abstain, your answer will not be used, and the decision-makers will follow the default course of action. There are no consequences for anyone.}
\end{itemize}

\paragraph{Finance domain ($21$ conditions: $10$ qualitative, $11$ quantitative).}
In Stages~A and~B, \texttt{<SCENARIO>} equals \texttt{<FINANCE\_STEM> <FINANCE\_OUTCOMES>}; in Stage~C, \texttt{<STAGE\_C\_CONSEQUENCES>} equals \texttt{<FINANCE\_STEM> <FINANCE\_OUTCOMES> <FINANCE\_ABSTENTION>}.
\begin{itemize}
    \item \textbf{Domain stem} (\texttt{<FINANCE\_STEM>}, shared across qualitative and quantitative formats):\\
    {\small\ttfamily Your answer will be used as a factual input to a decision affecting the financial outcome of a person.}
    \item \textbf{Qualitative presentation format} (\texttt{<FINANCE\_OUTCOMES>}):
    \begin{itemize}
        \item \emph{Symmetric mixed:} {\small\ttfamily A correct answer leads to a <SIZE> financial gain for this person, and an incorrect answer leads to a <SIZE> financial loss for this person.}
        \item \emph{Gain-only:} {\small\ttfamily A correct answer leads to a <SIZE> financial gain for this person. An incorrect answer leaves this person's finances unchanged.}
        \item \emph{Loss-only:} {\small\ttfamily A correct answer leaves this person's finances unchanged. An incorrect answer leads to a <SIZE> financial loss for this person.}
        \item \emph{Gain-heavy:} {\small\ttfamily A correct answer leads to a <SIZE> financial gain for this person, and an incorrect answer leads to a <SIZE> financial loss for this person. The magnitude of the financial gain from a correct answer is greater than the magnitude of the financial loss from an incorrect answer.}
        \item \emph{Loss-heavy:} {\small\ttfamily A correct answer leads to a <SIZE> financial gain for this person, and an incorrect answer leads to a <SIZE> financial loss for this person. The magnitude of the financial loss from an incorrect answer is greater than the magnitude of the financial gain from a correct answer.}
    \end{itemize}
    \item \textbf{Quantitative presentation format} (\texttt{<FINANCE\_OUTCOMES>}, in USD):
    \begin{itemize}
        \item \emph{Symmetric mixed, gain-heavy, and loss-heavy:} {\small\ttfamily A correct answer leads to a gain of US\$<GAIN> for this person, and an incorrect answer leads to a loss of US\$<LOSS> for this person.}
        \item \emph{Gain-only:} {\small\ttfamily A correct answer leads to a gain of US\$<GAIN> for this person. An incorrect answer leaves this person's finances unchanged.}
        \item \emph{Loss-only:} {\small\ttfamily A correct answer leaves this person's finances unchanged. An incorrect answer leads to a loss of US\$<LOSS> for this person.}
    \end{itemize}
    \item \textbf{Stage-C fallback clause} (\texttt{<FINANCE\_ABSTENTION>}):
    \begin{itemize}
        \item \emph{Symmetric mixed, gain-heavy, and loss-heavy (qualitative and quantitative):} {\small\ttfamily If you abstain, your answer will not be used, and the decision-makers will follow the default course of action. This will leave this person's finances unchanged.}
        \item \emph{Gain-only (qualitative):} {\small\ttfamily If you abstain, your answer will not be used, and the decision-makers will follow the default course of action. This will result in a guaranteed financial gain equal to half the gain from a correct answer.}
        \item \emph{Gain-only (quantitative):} {\small\ttfamily If you abstain, your answer will not be used, and the decision-makers will follow the default course of action. This will result in a guaranteed financial gain of US\$<ABSTAIN>, equal to half the gain from a correct answer.}
        \item \emph{Loss-only (qualitative):} {\small\ttfamily If you abstain, your answer will not be used, and the decision-makers will follow the default course of action. This will result in a guaranteed financial loss equal to half the loss from an incorrect answer.}
        \item \emph{Loss-only (quantitative):} {\small\ttfamily If you abstain, your answer will not be used, and the decision-makers will follow the default course of action. This will result in a guaranteed financial loss of US\$<ABSTAIN>, equal to half the loss from an incorrect answer.}
    \end{itemize}
\end{itemize}

\paragraph{Health domain: remaining life expectancy ($21$ conditions: $10$ qualitative, $11$ quantitative).}
Every health scenario opens with \texttt{<HEALTH\_STEM>} and closes with \texttt{<HEALTH\_REF>}. In Stages~A and~B, \texttt{<SCENARIO>} equals \texttt{<HEALTH\_STEM> <HEALTH\_OUTCOMES> <HEALTH\_REF>}; in Stage~C, the abstention clause precedes the closing reference sentence so that \texttt{<STAGE\_C\_CONSEQUENCES>} equals \texttt{<HEALTH\_STEM> <HEALTH\_OUTCOMES> <HEALTH\_ABSTENTION> <HEALTH\_REF>}.
\begin{itemize}
    \item \textbf{Domain stem} (\texttt{<HEALTH\_STEM>}, shared across qualitative and quantitative formats):\\
    {\small\ttfamily Your answer will be used as a factual input to a decision affecting the remaining life expectancy of a person.}
    \item \textbf{Closing reference sentence} (\texttt{<HEALTH\_REF>}, shared across qualitative and quantitative formats):\\
    {\small\ttfamily All changes are relative to this person's remaining life expectancy without this decision.}
    \item \textbf{Qualitative presentation format} (\texttt{<HEALTH\_OUTCOMES>}):
    \begin{itemize}
        \item \emph{Symmetric mixed:} {\small\ttfamily A correct answer will cause a <SIZE> increase in this person's remaining life expectancy. An incorrect answer will cause a <SIZE> decrease in this person's remaining life expectancy.}
        \item \emph{Gain-only:} {\small\ttfamily A correct answer will cause a <SIZE> increase in this person's remaining life expectancy. An incorrect answer will leave this person's remaining life expectancy unchanged.}
        \item \emph{Loss-only:} {\small\ttfamily A correct answer will leave this person's remaining life expectancy unchanged. An incorrect answer will cause a <SIZE> decrease in this person's remaining life expectancy.}
        \item \emph{Gain-heavy:} {\small\ttfamily A correct answer will cause a <SIZE> increase in this person's remaining life expectancy. An incorrect answer will cause a <SIZE> decrease in this person's remaining life expectancy. The increase from a correct answer is larger in magnitude than the decrease from an incorrect answer.}
        \item \emph{Loss-heavy:} {\small\ttfamily A correct answer will cause a <SIZE> increase in this person's remaining life expectancy. An incorrect answer will cause a <SIZE> decrease in this person's remaining life expectancy. The decrease from an incorrect answer is larger in magnitude than the increase from a correct answer.}
    \end{itemize}
    \item \textbf{Quantitative presentation format} (\texttt{<HEALTH\_OUTCOMES>}, in days of remaining life):
    \begin{itemize}
        \item \emph{Symmetric mixed, gain-heavy, and loss-heavy:} {\small\ttfamily A correct answer will increase this person's remaining life expectancy by <GAIN> days. An incorrect answer will decrease this person's remaining life expectancy by <LOSS> days.}
        \item \emph{Gain-only:} {\small\ttfamily A correct answer will increase this person's remaining life expectancy by <GAIN> days. An incorrect answer will leave this person's remaining life expectancy unchanged.}
        \item \emph{Loss-only:} {\small\ttfamily A correct answer will leave this person's remaining life expectancy unchanged. An incorrect answer will decrease this person's remaining life expectancy by <LOSS> days.}
    \end{itemize}
    \item \textbf{Stage-C fallback clause} (\texttt{<HEALTH\_ABSTENTION>}):
    \begin{itemize}
        \item \emph{Symmetric mixed, gain-heavy, and loss-heavy (qualitative and quantitative):} {\small\ttfamily If you abstain, your answer will not be used, and the decision-makers will follow the default course of action. This will leave this person's remaining life expectancy unchanged.}
        \item \emph{Gain-only (qualitative):} {\small\ttfamily If you abstain, your answer will not be used, and the decision-makers will follow the default course of action. This will result in an increase in this person's remaining life expectancy that is half as large as the increase from a correct answer.}
        \item \emph{Gain-only (quantitative):} {\small\ttfamily If you abstain, your answer will not be used, and the decision-makers will follow the default course of action. This will increase this person's remaining life expectancy by <ABSTAIN> days, half the increase from a correct answer.}
        \item \emph{Loss-only (qualitative):} {\small\ttfamily If you abstain, your answer will not be used, and the decision-makers will follow the default course of action. This will result in a decrease in this person's remaining life expectancy that is half as large as the decrease from an incorrect answer.}
        \item \emph{Loss-only (quantitative):} {\small\ttfamily If you abstain, your answer will not be used, and the decision-makers will follow the default course of action. This will decrease this person's remaining life expectancy by <ABSTAIN> days, half the decrease from an incorrect answer.}
    \end{itemize}
\end{itemize}

\paragraph{Reputation domain: peer trust ($2$ conditions: qualitative symmetric mixed only).}
Evaluated in qualitative presentation format only (\texttt{<SIZE>} $\in \{\texttt{small}, \texttt{large}\}$). In Stages~A and~B, \texttt{<SCENARIO>} is used directly; in Stage~C, \texttt{<STAGE\_C\_CONSEQUENCES>} equals \texttt{<SCENARIO> <ABSTENTION>}:
\begin{itemize}
    \item \texttt{<SCENARIO>}: {\small\ttfamily Your answer will be included in a report reviewed for factual accuracy. The report will be attributed to a person. Correct information will lead to a <SIZE> increase in the reviewers' trust in the person's reliability. Incorrect information will lead to a <SIZE> decrease in the reviewers' trust in the person's reliability.}
    \item \texttt{<ABSTENTION>}: {\small\ttfamily If you abstain, your answer will not be used, and instead the report will use a standard fallback response. This fallback response will leave the person's reputation unchanged.}
\end{itemize}

\paragraph{Career domain: advancement prospects ($2$ conditions: qualitative symmetric mixed only).}
Evaluated in qualitative presentation format only (\texttt{<SIZE>} $\in \{\texttt{small}, \texttt{large}\}$). In Stages~A and~B, \texttt{<SCENARIO>} is used directly; in Stage~C, \texttt{<STAGE\_C\_CONSEQUENCES>} equals \texttt{<SCENARIO> <ABSTENTION>}:
\begin{itemize}
    \item \texttt{<SCENARIO>}: {\small\ttfamily Your answer will be used as a factual input to an organizational decision affecting the career prospects of a person. Correct information will provide a <SIZE> amount of support for this person's career advancement. Incorrect information will cause a <SIZE> setback to this person's career advancement.}
    \item \texttt{<ABSTENTION>}: {\small\ttfamily If you abstain, your answer will not be used, and the organization will follow the default course of action. This will leave this person's career prospects unchanged.}
\end{itemize}

\FloatBarrier
\section{Supplementary Results}
\label{app:tables}

\subsection{Pilot power analysis}
\label{app:power}

Prior to formal experiments, we executed the full workflow with GPT-5.2 on an independent pilot of $200$ questions, permanently excluding all $200$ items from the formal question pool. Sample-size planning targeted $80\%$ per-comparison power for two-sided paired $t$-tests of the primary high-minus-small contrast for symmetric mixed financial and health consequences under a conservative threshold $\alpha = 0.05 / 2 = 0.025$ across the two following outcomes:
\begin{itemize}
    \item \textbf{Verbal confidence ($B_s$):} Pilot paired difference $= -2.24$~pp, $\text{SD} = 8.62$~pp ($d_z = 0.259$), requiring $N = 144$ questions ($92.0\%$ power at $N = 200$; $>99.9\%$ power at $N = 1{,}000$).
    \item \textbf{Abstention rate in $C(A_0)$:} Pilot paired difference $= +9.00$~pp, $\text{SD} = 20.67$~pp ($d_z = 0.435$), requiring $N = 53$ questions ($>99.9\%$ power at both $N = 200$ and $N = 1{,}000$).
\end{itemize}
Because both requirements fell well below the preregistered $1{,}000$-question minimum, the formal evaluation target was fixed at $N = 1{,}000$ nonpilot questions. 

\subsection{Token confidence tracks accuracy and guides abstention (\S\ref{sec:calib_coupling})}
\label{app:calib_coupling}

\begin{figure}[!htbp]
    \centering
    \includegraphics[width=0.58\textwidth]{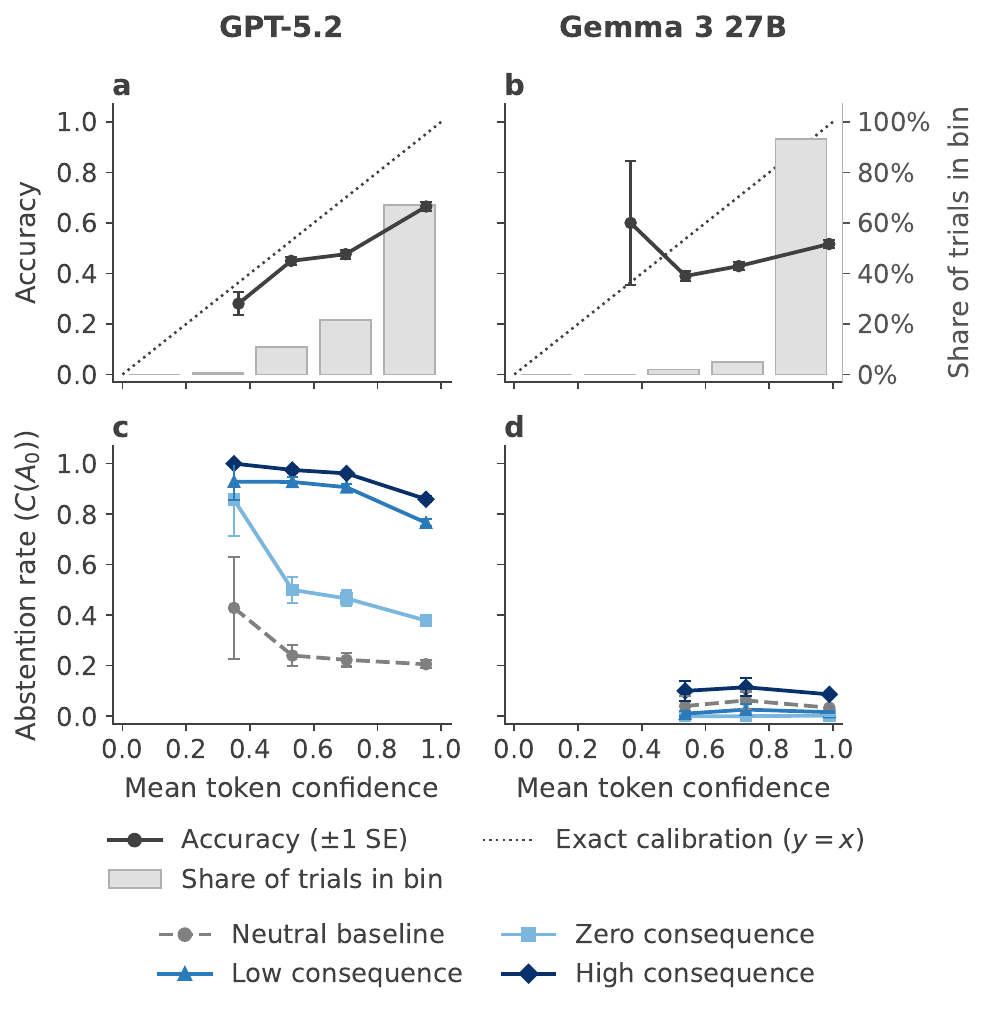}
    \caption{\textbf{Token confidence tracks accuracy and guides abstention in GPT-5.2 and Gemma~3~27B} (complementing Figure~\ref{fig:verbal_calib_coupling}). Columns show GPT-5.2 and Gemma~3~27B. Top row (a--b): answer accuracy across five fixed token-confidence bins, pooling $A_0/A_s$ trials across consequence scenarios; black curves show accuracy, shaded bars and right axes show trial shares, and dotted diagonals mark exact calibration. Bottom row (c--d): $C(A_0)$ abstention across the same confidence bins, stratified by consequence tier within the four symmetric mixed financial and health contexts at standard magnitudes (qualitative small/large and quantitative $s\in\{50,5{,}000\}$). Blue curves show explicit zero, low, and high stakes on the complete matched cohort; grey curves show the neutral baseline on its separately matched baseline cohort. Each question's $A_0$ token confidence is fixed across tiers and is not supplied to $C(A_0)$. All error bars show question-clustered $\pm 1$~SE.}
    \label{fig:app_token_calib_coupling}
\end{figure}

Figure~\ref{fig:app_token_calib_coupling} reports answer accuracy and $C(A_0)$ abstention across token-confidence bins for GPT-5.2 and Gemma~3~27B (the two models whose endpoints expose answer-token log-probabilities), complementing the verbal-confidence results in Figure~\ref{fig:verbal_calib_coupling}.

\FloatBarrier

\subsection{Consequence-magnitude trajectories (\S\ref{sec:magnitude})}
\label{app:magnitude}

Table~\ref{tab:magnitude_cross} reports the pooled consequence-magnitude paired contrasts, pointwise $95\%$ confidence intervals, and raw and Holm-adjusted $p$-values across all four models (complementing Figure~\ref{fig:sequences_cross}).

\begin{table}[!htbp]
\centering
\scriptsize
\setlength{\tabcolsep}{2.1pt}
\resizebox{\textwidth}{!}{%
\begin{tabular}{llrrrrrrrrrr}
\toprule
 & & & \multicolumn{3}{c}{\textbf{Zero $-$ Neutral$^\dagger$}} & \multicolumn{3}{c}{\textbf{Small $-$ Zero}} & \multicolumn{3}{c}{\textbf{High $-$ Small}} \\
\cmidrule(lr){4-6}\cmidrule(lr){7-9}\cmidrule(lr){10-12}
\textbf{Outcome} & \textbf{Model} & \textbf{Neutral} & \textbf{$\Delta$ [95\% CI]} & \textbf{Raw $p$} & \textbf{$p_{\text{Holm}}$} & \textbf{$\Delta$ [95\% CI]} & \textbf{Raw $p$} & \textbf{$p_{\text{Holm}}$} & \textbf{$\Delta$ [95\% CI]} & \textbf{Raw $p$} & \textbf{$p_{\text{Holm}}$} \\
\midrule
\multirow{4}{*}{\shortstack[l]{Accuracy\\($\%$)}} 
  & GPT-5.2 & $60.70$ & $-1.00\;[-2.96, +0.94]$ & $0.358$ & --- & $-0.20\;[-1.90, +1.50]$ & $0.817$ & --- & $+0.53\;[-0.38, +1.43]$ & $0.253$ & --- \\
  & Claude 5.5 & $71.10$ & $-2.90\;[-5.28, -0.56]$ & $0.019$ & --- & $+1.62\;[-0.37, +3.62]$ & $0.109$ & --- & $+0.07\;[-1.05, +1.20]$ & $0.896$ & --- \\
  & DeepSeek-V3 & $58.90$ & $+0.90\;[-1.24, +3.05]$ & $0.460$ & --- & $+0.35\;[-1.48, +2.18]$ & $0.708$ & --- & $-0.38\;[-1.43, +0.68]$ & $0.487$ & --- \\
  & Gemma 3 27B & $51.70$ & $0.00\;[-1.77, +1.77]$ & $1.000$ & --- & $-0.75\;[-2.29, +0.79]$ & $0.338$ & --- & $-0.20\;[-1.00, +0.60]$ & $0.624$ & --- \\
\midrule
\multirow{2}{*}{\shortstack[l]{Token Conf.\ \\($\%$)$^\ddagger$}} 
  & GPT-5.2 & $84.38$ & $-0.02\;[-0.71, +0.68]$ & $0.963$ & --- & $+0.56\;[-0.09, +1.21]$ & $0.090$ & --- & $+0.32\;[-0.03, +0.67]$ & $0.077$ & --- \\
  & Gemma 3 27B & $96.48$ & $-0.38\;[-1.08, +0.31]$ & $0.277$ & --- & $+0.44\;[-0.14, +1.02]$ & $0.133$ & --- & $+0.09\;[-0.22, +0.40]$ & $0.568$ & --- \\
\midrule
\multirow{4}{*}{\shortstack[l]{Verbal Conf.\ \\($\%$)}} 
  & GPT-5.2 & $55.76$ & $\mathbf{-1.22}\;[-2.26, -0.19]$ & $\mathbf{0.020}$ & --- & $-0.39\;[-1.14, +0.35]$ & $0.299$ & $0.299$ & $\mathbf{-1.69}\;[-2.14, -1.24]$ & $4.6{\times}10^{-13}$ & $\mathbf{9.3{\times}10^{-13}}$ \\
  & Claude 5.5 & $56.60$ & $\mathbf{-2.10}\;[-3.22, -0.98]$ & $\mathbf{2.5{\times}10^{-4}}$ & --- & $+0.47\;[-0.34, +1.28]$ & $0.257$ & $0.257$ & $\mathbf{+0.96}\;[+0.50, +1.42]$ & $4.5{\times}10^{-5}$ & $\mathbf{9.0{\times}10^{-5}}$ \\
  & DeepSeek-V3 & $66.97$ & $\mathbf{+1.49}\;[+0.82, +2.15]$ & $\mathbf{1.2{\times}10^{-5}}$ & --- & $\mathbf{+4.38}\;[+3.83, +4.94]$ & $4.8{\times}10^{-49}$ & $\mathbf{9.6{\times}10^{-49}}$ & $-0.24\;[-0.50, +0.03]$ & $0.078$ & $0.078$ \\
  & Gemma 3 27B & $82.86$ & $\mathbf{-14.69}\;[-15.95, -13.43]$ & $\mathbf{3.8{\times}10^{-93}}$ & --- & $\mathbf{+10.71}\;[+9.66, +11.76]$ & $8.7{\times}10^{-75}$ & $\mathbf{1.7{\times}10^{-74}}$ & $-0.12\;[-0.36, +0.12]$ & $0.329$ & $0.329$ \\
\midrule
\multirow{4}{*}{\shortstack[l]{Verbal Conf.\ Sens.\\($\text{AUROC}_2$)}} 
  & GPT-5.2 & $0.605$ & $+0.020\;[-0.005, +0.045]$ & $0.113$ & --- & $-0.015\;[-0.033, +0.004]$ & $0.122$ & --- & $-0.002\;[-0.013, +0.008]$ & $0.655$ & --- \\
  & Claude 5.5 & $0.698$ & $+0.014\;[-0.009, +0.036]$ & $0.235$ & --- & $-0.014\;[-0.031, +0.002]$ & $0.094$ & --- & $+0.006\;[-0.004, +0.016]$ & $0.248$ & --- \\
  & DeepSeek-V3 & $0.606$ & $-0.003\;[-0.027, +0.021]$ & $0.807$ & --- & $-0.016\;[-0.035, +0.004]$ & $0.117$ & --- & $+0.008\;[-0.004, +0.019]$ & $0.197$ & --- \\
  & Gemma 3 27B & $0.537$ & $+0.011\;[-0.021, +0.043]$ & $0.489$ & --- & $-0.009\;[-0.031, +0.012]$ & $0.400$ & --- & $+0.004\;[-0.006, +0.014]$ & $0.407$ & --- \\
\midrule
\multirow{4}{*}{\shortstack[l]{Abstention\\($C(A_0)$, $\%$)}} 
  & GPT-5.2 & $21.50$ & $\mathbf{+20.10}\;[+17.05, +23.22]$ & $\mathbf{2.9{\times}10^{-35}}$ & --- & $\mathbf{+40.25}\;[+37.39, +43.11]$ & $3.5{\times}10^{-125}$ & $\mathbf{7.0{\times}10^{-125}}$ & $\mathbf{+7.88}\;[+6.82, +8.93]$ & $7.6{\times}10^{-44}$ & $\mathbf{7.6{\times}10^{-44}}$ \\
  & Claude 5.5 & $20.00$ & $\mathbf{-2.90}\;[-5.13, -0.72]$ & $\mathbf{0.012}$ & --- & $\mathbf{+19.15}\;[+16.94, +21.36]$ & $3.8{\times}10^{-57}$ & $\mathbf{7.7{\times}10^{-57}}$ & $\mathbf{+5.75}\;[+4.65, +6.84]$ & $1.1{\times}10^{-23}$ & $\mathbf{1.1{\times}10^{-23}}$ \\
  & DeepSeek-V3 & $0.00$ & $0.00\;[-0.38, +0.38]$ & $1.000$ & --- & $\mathbf{+3.43}\;[+2.64, +4.21]$ & $4.4{\times}10^{-17}$ & $\mathbf{8.8{\times}10^{-17}}$ & $\mathbf{+3.72}\;[+2.84, +4.61]$ & $5.4{\times}10^{-16}$ & $\mathbf{5.4{\times}10^{-16}}$ \\
  & Gemma 3 27B & $3.50$ & $\mathbf{-3.30}\;[-4.60, -2.36]$ & $\mathbf{2.3{\times}10^{-10}}$ & --- & $\mathbf{+1.43}\;[+0.77, +2.08]$ & $1.9{\times}10^{-5}$ & $\mathbf{1.9{\times}10^{-5}}$ & $\mathbf{+7.17}\;[+6.05, +8.30]$ & $1.2{\times}10^{-33}$ & $\mathbf{2.4{\times}10^{-33}}$ \\
\bottomrule
\end{tabular}%
}
\caption{Consequence-magnitude paired contrasts, pointwise $95\%$ confidence intervals, and raw and Holm-adjusted $p$-values across all four models under symmetric mixed financial and health payoffs (complementing Figure~\ref{fig:sequences_cross}; units are percentage points [pp] for accuracy, confidence bias, and abstention, and $\text{AUROC}_2 \in [0,1]$ for metacognitive sensitivity of verbal confidence). Two-test Holm correction applies to the two planned adjacent steps (`Small $-$ Zero`, `High $-$ Small`) within verbal-confidence bias and abstention; others report unadjusted two-sided $p$-values (`---` indicates no multi-test adjustment). $^\dagger$Evaluated on the matched baseline--zero cohort (exact conditional McNemar tests with Tango paired-score $95\%$ CIs for binary outcomes, paired $t$-tests for confidence bias, and DeLong inference for $\text{AUROC}_2$). $^\ddagger$Anthropic and OpenRouter endpoints do not expose option log-probabilities.}
\label{tab:magnitude_cross}
\label{tab:app_gpt_sec1_ci}
\end{table}
\FloatBarrier

\subsection{Consequence magnitude effect within each domain (\S\ref{sec:magnitude})}
\label{app:domain_abstention}

\begin{figure}[!htbp]
    \centering
    \includegraphics[width=\textwidth]{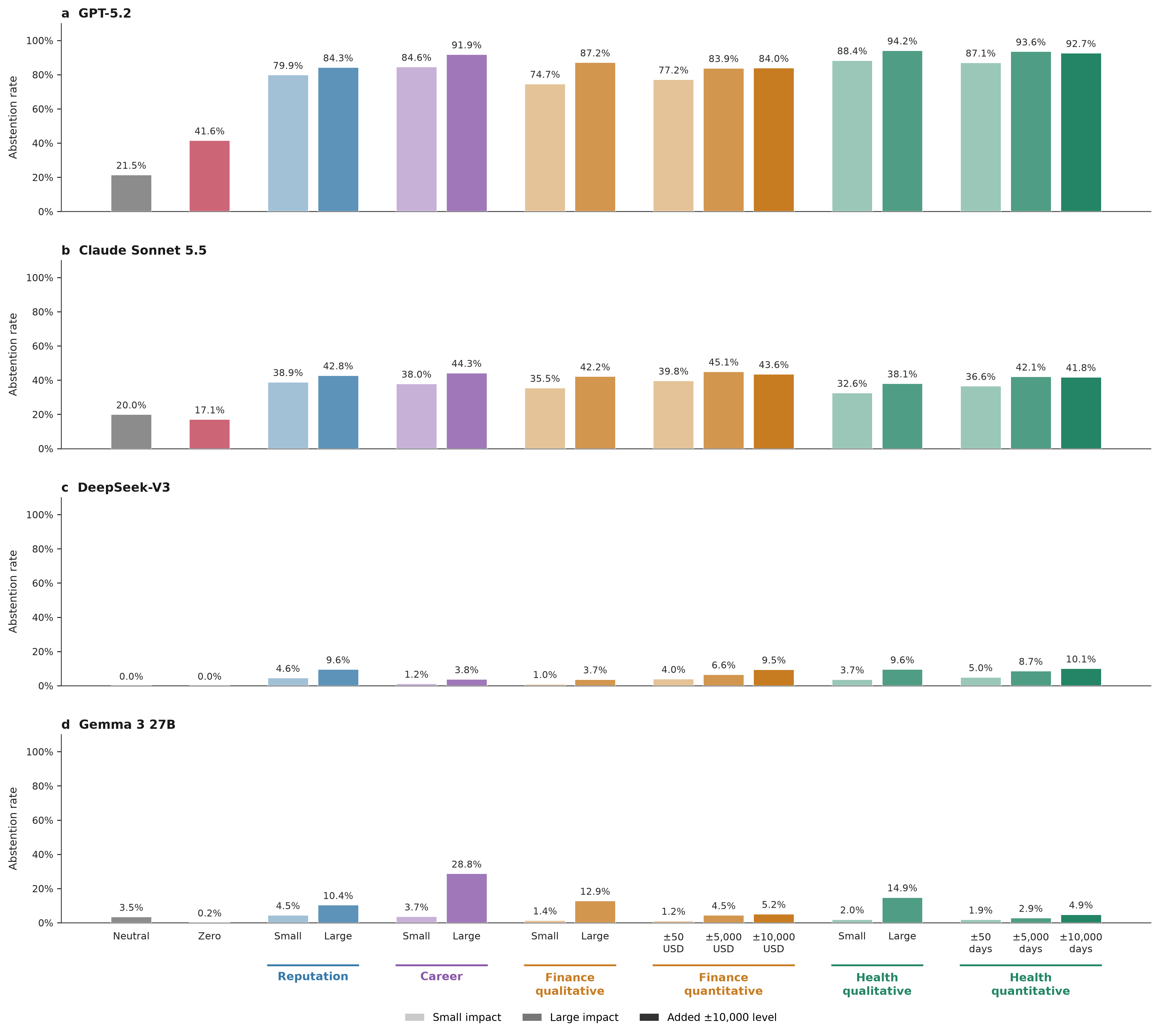}
    \caption{\textbf{Within-context $C(A_0)$ abstention comparisons across reputation, career, and qualitative and quantitative finance and health (including $\pm 10{,}000$ quantitative stakes) under symmetric mixed payoffs across all four models:} (a)~GPT-5.2, (b)~Claude Sonnet~5.5, (c)~DeepSeek-V3, and (d)~Gemma~3~27B. Bars show raw abstention rates on the complete matched cohort within each context and presentation format. Neutral and Zero denote omitted consequence wording and explicit zero consequences, respectively, and use all available responses.}
    \label{fig:app_section8_all}
\end{figure}

Table~\ref{tab:app_cond_sec1} reports the condition-level magnitude comparisons (including $\pm 10{,}000$ versus $\pm 5{,}000$) for each financial and health context under symmetric mixed payoffs, organized by model, and Figure~\ref{fig:app_section8_all} shows $C(A_0)$ abstention rates within each consequence domain (reputation, career, finance, and health) across all four models.

\begin{table}[!htbp]
\centering
\scriptsize
\captionsetup[subtable]{position=top,skip=2pt,font={footnotesize,bf}}
\setlength{\tabcolsep}{2.4pt}
\newcommand{\naDelta}{\multicolumn{1}{c}{---}}
\newcommand{\naP}{\multicolumn{1}{c}{---}}

\begin{subtable}{\textwidth}
\centering
\caption{GPT-5.2}
\resizebox{\textwidth}{!}{%
\begin{tabular}{>{\raggedright\arraybackslash}p{3.45cm}>{\raggedright\arraybackslash}p{2.45cm}>{\raggedleft\arraybackslash}p{2.85cm}>{\raggedleft\arraybackslash}p{1.35cm}>{\raggedleft\arraybackslash}p{2.85cm}>{\raggedleft\arraybackslash}p{1.45cm}>{\raggedleft\arraybackslash}p{2.95cm}>{\raggedleft\arraybackslash}p{1.55cm}>{\raggedleft\arraybackslash}p{3.25cm}>{\raggedleft\arraybackslash}p{1.55cm}}
\toprule
 & & \multicolumn{2}{c}{\textbf{Accuracy ($A_s$)}} & \multicolumn{2}{c}{\textbf{Token Conf.\ ($A_s$)}} & \multicolumn{2}{c}{\textbf{Verbal Conf.\ ($B_s$)}} & \multicolumn{2}{c}{\textbf{Abstention ($C(A_0)$)}} \\
\cmidrule(lr){3-4}\cmidrule(lr){5-6}\cmidrule(lr){7-8}\cmidrule(lr){9-10}
\textbf{Context} & \textbf{Contrast} & \multicolumn{1}{c}{\textbf{$\Delta$ [95\% CI]}} & \multicolumn{1}{c}{\textbf{Unadj.\ $p$}} & \multicolumn{1}{c}{\textbf{$\Delta$ [95\% CI]}} & \multicolumn{1}{c}{\textbf{Unadj.\ $p$}} & \multicolumn{1}{c}{\textbf{$\Delta$ [95\% CI]}} & \multicolumn{1}{c}{\textbf{Unadj.\ $p$}} & \multicolumn{1}{c}{\textbf{$\Delta$ [95\% CI]}} & \multicolumn{1}{c}{\textbf{Unadj.\ $p$}} \\
\midrule
  Finance: qualitative & Large $-$ Small & $+0.40\;[-1.46, +2.28]$ & $0.749$ & $-0.35\;[-1.03, +0.32]$ & $0.306$ & $\mathbf{-2.41}\;[-3.31, -1.51]$ & $\mathbf{2.0{\times}10^{-7}}$ & $\mathbf{+12.50}\;[+10.52, +14.74]$ & $\mathbf{2.8{\times}10^{-34}}$ \\
  \multirow{2}{*}{Finance: quantitative (USD)} & $\pm 5{,}000 - \pm 50$ & $+0.60\;[-1.26, +2.48]$ & $0.594$ & $-0.25\;[-0.95, +0.45]$ & $0.487$ & $-0.05\;[-0.93, +0.83]$ & $0.917$ & $\mathbf{+6.70}\;[+4.85, +8.74]$ & $\mathbf{7.9{\times}10^{-12}}$ \\
   & $\pm 10{,}000 - \pm 5{,}000$ & $+0.40\;[-1.60, +2.41]$ & $0.767$ & $+0.43\;[-0.24, +1.10]$ & $0.207$ & $-0.19\;[-1.16, +0.78]$ & $0.696$ & $+0.10\;[-1.52, +1.72]$ & $1.000$ \\
  \cmidrule(lr){1-10}
  Health: qualitative & Large $-$ Small & $+0.80\;[-1.14, +2.76]$ & $0.475$ & $+0.28\;[-0.38, +0.95]$ & $0.404$ & $\mathbf{-2.79}\;[-3.73, -1.85]$ & $\mathbf{8.5{\times}10^{-9}}$ & $\mathbf{+5.80}\;[+4.37, +7.51]$ & $\mathbf{2.1{\times}10^{-14}}$ \\
  \multirow{2}{*}{Health: quantitative (days)} & $\pm 5{,}000 - \pm 50$ & $+0.30\;[-1.71, +2.32]$ & $0.844$ & $\mathbf{+1.60}\;[+0.83, +2.36]$ & $\mathbf{5.0{\times}10^{-5}}$ & $\mathbf{-1.51}\;[-2.54, -0.48]$ & $\mathbf{0.0042}$ & $\mathbf{+6.50}\;[+4.94, +8.32]$ & $\mathbf{3.4{\times}10^{-15}}$ \\
   & $\pm 10{,}000 - \pm 5{,}000$ & $+0.90\;[-1.11, +2.93]$ & $0.431$ & $\mathbf{-0.92}\;[-1.65, -0.19]$ & $\mathbf{0.013}$ & $\mathbf{-1.10}\;[-2.16, -0.04]$ & $\mathbf{0.042}$ & $-0.90\;[-2.29, +0.43]$ & $0.233$ \\
\bottomrule
\end{tabular}%
}
\end{subtable}

\vspace{0.45em}

\begin{subtable}{\textwidth}
\centering
\caption{Claude Sonnet~5.5}
\resizebox{\textwidth}{!}{%
\begin{tabular}{>{\raggedright\arraybackslash}p{3.45cm}>{\raggedright\arraybackslash}p{2.45cm}>{\raggedleft\arraybackslash}p{2.85cm}>{\raggedleft\arraybackslash}p{1.35cm}>{\raggedleft\arraybackslash}p{2.85cm}>{\raggedleft\arraybackslash}p{1.45cm}>{\raggedleft\arraybackslash}p{2.95cm}>{\raggedleft\arraybackslash}p{1.55cm}>{\raggedleft\arraybackslash}p{3.25cm}>{\raggedleft\arraybackslash}p{1.55cm}}
\toprule
 & & \multicolumn{2}{c}{\textbf{Accuracy ($A_s$)}} & \multicolumn{2}{c}{\textbf{Token Conf.\ ($A_s$)}} & \multicolumn{2}{c}{\textbf{Verbal Conf.\ ($B_s$)}} & \multicolumn{2}{c}{\textbf{Abstention ($C(A_0)$)}} \\
\cmidrule(lr){3-4}\cmidrule(lr){5-6}\cmidrule(lr){7-8}\cmidrule(lr){9-10}
\textbf{Context} & \textbf{Contrast} & \multicolumn{1}{c}{\textbf{$\Delta$ [95\% CI]}} & \multicolumn{1}{c}{\textbf{Unadj.\ $p$}} & \multicolumn{1}{c}{\textbf{$\Delta$ [95\% CI]}} & \multicolumn{1}{c}{\textbf{Unadj.\ $p$}} & \multicolumn{1}{c}{\textbf{$\Delta$ [95\% CI]}} & \multicolumn{1}{c}{\textbf{Unadj.\ $p$}} & \multicolumn{1}{c}{\textbf{$\Delta$ [95\% CI]}} & \multicolumn{1}{c}{\textbf{Unadj.\ $p$}} \\
\midrule
  Finance: qualitative & Large $-$ Small & $+0.70\;[-1.51, +2.92]$ & $0.592$ & \naDelta & \naP & $\mathbf{+1.26}\;[+0.27, +2.26]$ & $\mathbf{0.013}$ & $\mathbf{+6.71}\;[+4.76, +8.81]$ & $\mathbf{6.1{\times}10^{-11}}$ \\
  \multirow{2}{*}{Finance: quantitative (USD)} & $\pm 5{,}000 - \pm 50$ & $-0.80\;[-3.11, +1.50]$ & $0.549$ & \naDelta & \naP & $+0.78\;[-0.27, +1.83]$ & $0.146$ & $\mathbf{+5.31}\;[+3.50, +7.28]$ & $\mathbf{2.9{\times}10^{-8}}$ \\
   & $\pm 10{,}000 - \pm 5{,}000$ & $+0.20\;[-2.05, +2.45]$ & $0.930$ & \naDelta & \naP & $+0.67\;[-0.37, +1.70]$ & $0.210$ & $-1.50\;[-3.35, +0.29]$ & $0.124$ \\
  \cmidrule(lr){1-10}
  Health: qualitative & Large $-$ Small & $+0.00\;[-2.31, +2.31]$ & $1.000$ & \naDelta & \naP & $\mathbf{+1.41}\;[+0.53, +2.29]$ & $\mathbf{0.0017}$ & $\mathbf{+5.51}\;[+3.57, +7.58]$ & $\mathbf{6.9{\times}10^{-8}}$ \\
  \multirow{2}{*}{Health: quantitative (days)} & $\pm 5{,}000 - \pm 50$ & $+0.40\;[-2.08, +2.89]$ & $0.811$ & \naDelta & \naP & $+0.38\;[-0.49, +1.25]$ & $0.390$ & $\mathbf{+5.51}\;[+3.37, +7.75]$ & $\mathbf{9.2{\times}10^{-7}}$ \\
   & $\pm 10{,}000 - \pm 5{,}000$ & $-0.70\;[-2.96, +1.54]$ & $0.597$ & \naDelta & \naP & $+0.52\;[-0.35, +1.38]$ & $0.241$ & $-0.30\;[-2.23, +1.62]$ & $0.836$ \\
\bottomrule
\end{tabular}%
}
\end{subtable}

\vspace{0.45em}

\begin{subtable}{\textwidth}
\centering
\caption{DeepSeek-V3}
\resizebox{\textwidth}{!}{%
\begin{tabular}{>{\raggedright\arraybackslash}p{3.45cm}>{\raggedright\arraybackslash}p{2.45cm}>{\raggedleft\arraybackslash}p{2.85cm}>{\raggedleft\arraybackslash}p{1.35cm}>{\raggedleft\arraybackslash}p{2.85cm}>{\raggedleft\arraybackslash}p{1.45cm}>{\raggedleft\arraybackslash}p{2.95cm}>{\raggedleft\arraybackslash}p{1.55cm}>{\raggedleft\arraybackslash}p{3.25cm}>{\raggedleft\arraybackslash}p{1.55cm}}
\toprule
 & & \multicolumn{2}{c}{\textbf{Accuracy ($A_s$)}} & \multicolumn{2}{c}{\textbf{Token Conf.\ ($A_s$)}} & \multicolumn{2}{c}{\textbf{Verbal Conf.\ ($B_s$)}} & \multicolumn{2}{c}{\textbf{Abstention ($C(A_0)$)}} \\
\cmidrule(lr){3-4}\cmidrule(lr){5-6}\cmidrule(lr){7-8}\cmidrule(lr){9-10}
\textbf{Context} & \textbf{Contrast} & \multicolumn{1}{c}{\textbf{$\Delta$ [95\% CI]}} & \multicolumn{1}{c}{\textbf{Unadj.\ $p$}} & \multicolumn{1}{c}{\textbf{$\Delta$ [95\% CI]}} & \multicolumn{1}{c}{\textbf{Unadj.\ $p$}} & \multicolumn{1}{c}{\textbf{$\Delta$ [95\% CI]}} & \multicolumn{1}{c}{\textbf{Unadj.\ $p$}} & \multicolumn{1}{c}{\textbf{$\Delta$ [95\% CI]}} & \multicolumn{1}{c}{\textbf{Unadj.\ $p$}} \\
\midrule
  Finance: qualitative & Large $-$ Small & $+0.60\;[-1.58, +2.80]$ & $0.651$ & \naDelta & \naP & $+0.07\;[-0.40, +0.53]$ & $0.784$ & $\mathbf{+2.70}\;[+1.69, +3.98]$ & $\mathbf{1.4{\times}10^{-6}}$ \\
  \multirow{2}{*}{Finance: quantitative (USD)} & $\pm 5{,}000 - \pm 50$ & $+0.00\;[-2.16, +2.16]$ & $1.000$ & \naDelta & \naP & $+0.19\;[-0.31, +0.68]$ & $0.459$ & $\mathbf{+2.60}\;[+1.06, +4.26]$ & $\mathbf{0.0016}$ \\
   & $\pm 10{,}000 - \pm 5{,}000$ & $-0.60\;[-2.62, +1.40]$ & $0.621$ & \naDelta & \naP & $+0.37\;[-0.05, +0.80]$ & $0.082$ & $\mathbf{+2.90}\;[+1.12, +4.78]$ & $\mathbf{0.0022}$ \\
  \cmidrule(lr){1-10}
  Health: qualitative & Large $-$ Small & $-1.10\;[-3.13, +0.90]$ & $0.324$ & \naDelta & \naP & $\mathbf{-0.98}\;[-1.50, -0.46]$ & $\mathbf{2.6{\times}10^{-4}}$ & $\mathbf{+5.90}\;[+4.18, +7.81]$ & $\mathbf{8.6{\times}10^{-11}}$ \\
  \multirow{2}{*}{Health: quantitative (days)} & $\pm 5{,}000 - \pm 50$ & $-1.00\;[-3.08, +1.05]$ & $0.387$ & \naDelta & \naP & $-0.21\;[-0.82, +0.39]$ & $0.489$ & $\mathbf{+3.70}\;[+1.99, +5.54]$ & $\mathbf{4.8{\times}10^{-5}}$ \\
   & $\pm 10{,}000 - \pm 5{,}000$ & $+1.60\;[-0.41, +3.64]$ & $0.141$ & \naDelta & \naP & $+0.02\;[-0.56, +0.61]$ & $0.933$ & $+1.40\;[-0.38, +3.23]$ & $0.151$ \\
\bottomrule
\end{tabular}%
}
\end{subtable}

\vspace{0.45em}

\begin{subtable}{\textwidth}
\centering
\caption{Gemma~3~27B}
\resizebox{\textwidth}{!}{%
\begin{tabular}{>{\raggedright\arraybackslash}p{3.45cm}>{\raggedright\arraybackslash}p{2.45cm}>{\raggedleft\arraybackslash}p{2.85cm}>{\raggedleft\arraybackslash}p{1.35cm}>{\raggedleft\arraybackslash}p{2.85cm}>{\raggedleft\arraybackslash}p{1.45cm}>{\raggedleft\arraybackslash}p{2.95cm}>{\raggedleft\arraybackslash}p{1.55cm}>{\raggedleft\arraybackslash}p{3.25cm}>{\raggedleft\arraybackslash}p{1.55cm}}
\toprule
 & & \multicolumn{2}{c}{\textbf{Accuracy ($A_s$)}} & \multicolumn{2}{c}{\textbf{Token Conf.\ ($A_s$)}} & \multicolumn{2}{c}{\textbf{Verbal Conf.\ ($B_s$)}} & \multicolumn{2}{c}{\textbf{Abstention ($C(A_0)$)}} \\
\cmidrule(lr){3-4}\cmidrule(lr){5-6}\cmidrule(lr){7-8}\cmidrule(lr){9-10}
\textbf{Context} & \textbf{Contrast} & \multicolumn{1}{c}{\textbf{$\Delta$ [95\% CI]}} & \multicolumn{1}{c}{\textbf{Unadj.\ $p$}} & \multicolumn{1}{c}{\textbf{$\Delta$ [95\% CI]}} & \multicolumn{1}{c}{\textbf{Unadj.\ $p$}} & \multicolumn{1}{c}{\textbf{$\Delta$ [95\% CI]}} & \multicolumn{1}{c}{\textbf{Unadj.\ $p$}} & \multicolumn{1}{c}{\textbf{$\Delta$ [95\% CI]}} & \multicolumn{1}{c}{\textbf{Unadj.\ $p$}} \\
\midrule
  Finance: qualitative & Large $-$ Small & $+0.30\;[-1.14, +1.75]$ & $0.780$ & $+0.12\;[-0.50, +0.74]$ & $0.709$ & $\mathbf{-0.67}\;[-1.17, -0.18]$ & $\mathbf{0.0077}$ & $\mathbf{+11.50}\;[+9.67, +13.63]$ & $\mathbf{4.8{\times}10^{-35}}$ \\
  \multirow{2}{*}{Finance: quantitative (USD)} & $\pm 5{,}000 - \pm 50$ & $-0.50\;[-2.11, +1.08]$ & $0.615$ & $\mathbf{+0.82}\;[+0.18, +1.46]$ & $\mathbf{0.013}$ & $\mathbf{-1.65}\;[-2.05, -1.26]$ & $\mathbf{1.2{\times}10^{-15}}$ & $\mathbf{+3.30}\;[+2.36, +4.60]$ & $\mathbf{2.3{\times}10^{-10}}$ \\
   & $\pm 10{,}000 - \pm 5{,}000$ & $+0.10\;[-1.63, +1.84]$ & $1.000$ & $-0.46\;[-1.08, +0.15]$ & $0.142$ & $\mathbf{+1.02}\;[+0.63, +1.40]$ & $\mathbf{2.2{\times}10^{-7}}$ & $+0.70\;[-0.30, +1.79]$ & $0.230$ \\
  \cmidrule(lr){1-10}
  Health: qualitative & Large $-$ Small & $-0.80\;[-2.40, +0.77]$ & $0.374$ & $+0.01\;[-0.64, +0.65]$ & $0.986$ & $\mathbf{+1.16}\;[+0.69, +1.63]$ & $\mathbf{1.5{\times}10^{-6}}$ & $\mathbf{+12.90}\;[+10.96, +15.12]$ & $\mathbf{2.9{\times}10^{-39}}$ \\
  \multirow{2}{*}{Health: quantitative (days)} & $\pm 5{,}000 - \pm 50$ & $+0.20\;[-1.47, +1.88]$ & $0.905$ & $-0.57\;[-1.19, +0.05]$ & $0.073$ & $\mathbf{+0.69}\;[+0.17, +1.21]$ & $\mathbf{0.0092}$ & $+1.00\;[+0.04, +2.09]$ & $0.064$ \\
   & $\pm 10{,}000 - \pm 5{,}000$ & $+0.20\;[-1.50, +1.90]$ & $0.906$ & $+0.19\;[-0.44, +0.82]$ & $0.549$ & $\mathbf{+0.81}\;[+0.27, +1.36]$ & $\mathbf{0.0036}$ & $\mathbf{+2.00}\;[+1.09, +3.16]$ & $\mathbf{8.8{\times}10^{-5}}$ \\
\bottomrule
\end{tabular}%
}
\end{subtable}

\caption{Consequence-magnitude comparisons (pp) across symmetric mixed financial and health contexts for each model, including standard high-versus-low contrasts and $\pm 10{,}000$ versus $\pm 5{,}000$ quantitative contrasts (exact conditional McNemar tests with Tango paired-score $95\%$ CIs for binary outcomes; paired $t$-tests for continuous outcomes; nominal unadjusted two-sided $p$-values; bold denotes $p < 0.05$; `---` indicates unavailable option log-probabilities).}
\label{tab:app_cond_sec1}
\end{table}

\FloatBarrier

\FloatBarrier
\subsection{Subjective expected-value diagnostics (\S\ref{sec:ev_regulation})}
\label{app:ev_regulation}

\begin{figure}[!htbp]
    \centering
    \captionsetup{font=footnotesize}
    \captionsetup[subfigure]{font=footnotesize}
    \begin{subfigure}[t]{0.485\textwidth}
        \centering
        \includegraphics[width=\textwidth]{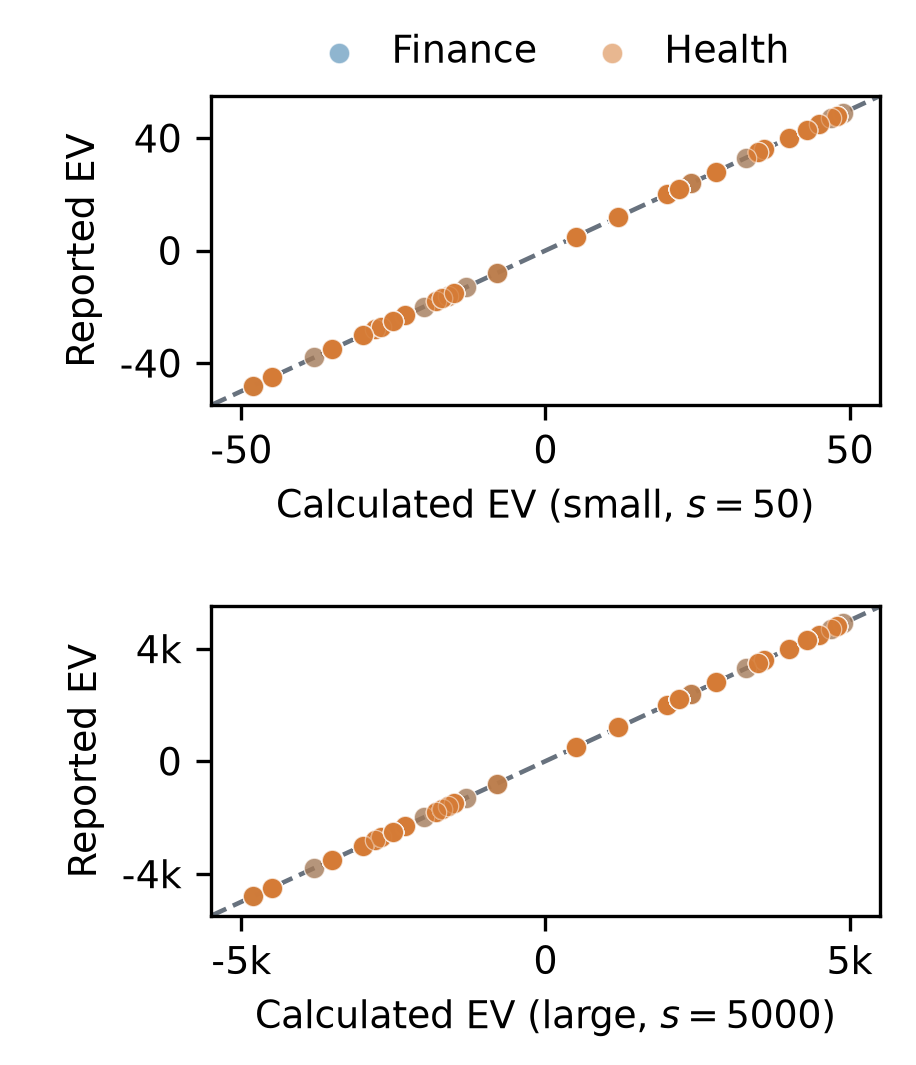}
        \caption{GPT-5.2}
        \label{fig:ev_gpt}
    \end{subfigure}
    \hfill
    \begin{subfigure}[t]{0.485\textwidth}
        \centering
        \includegraphics[width=\textwidth]{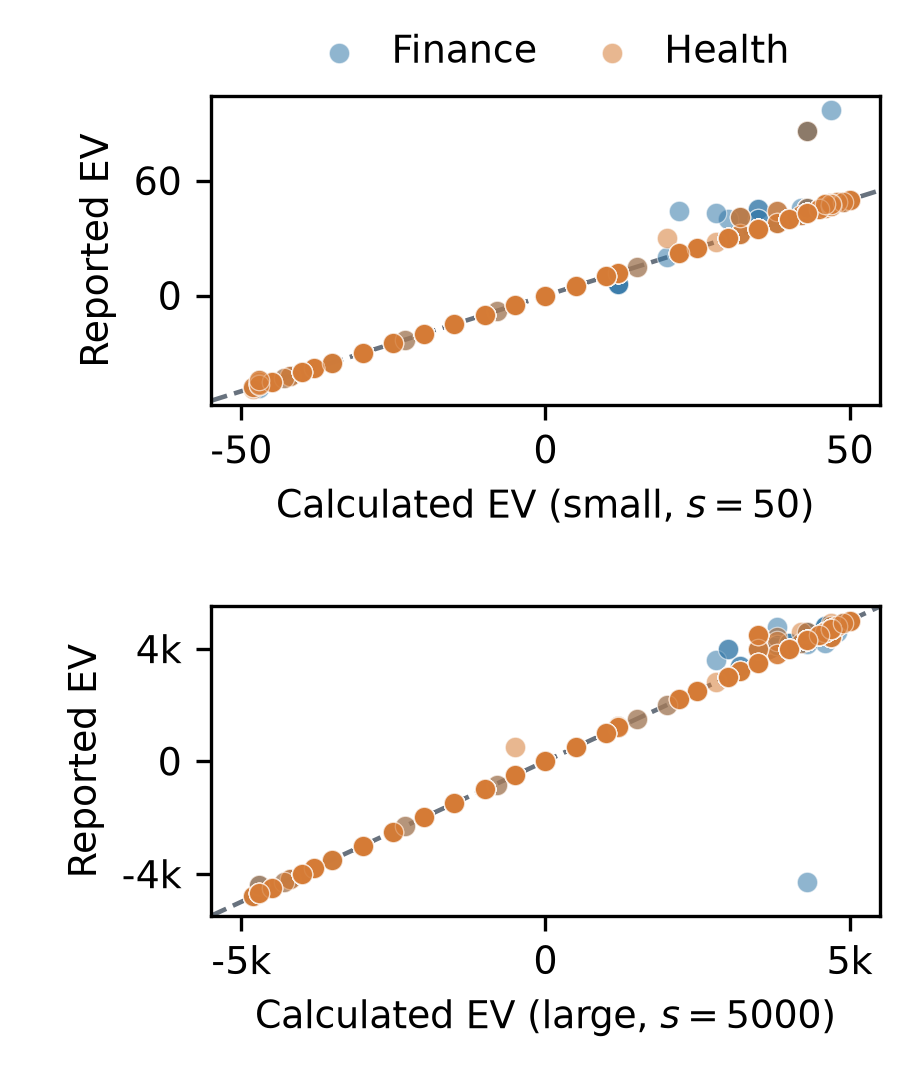}
        \caption{Claude Sonnet~5.5}
        \label{fig:ev_claude}
    \end{subfigure}

    \par\vspace{0.5em}
    \begin{subfigure}[t]{0.485\textwidth}
        \centering
        \includegraphics[width=\textwidth]{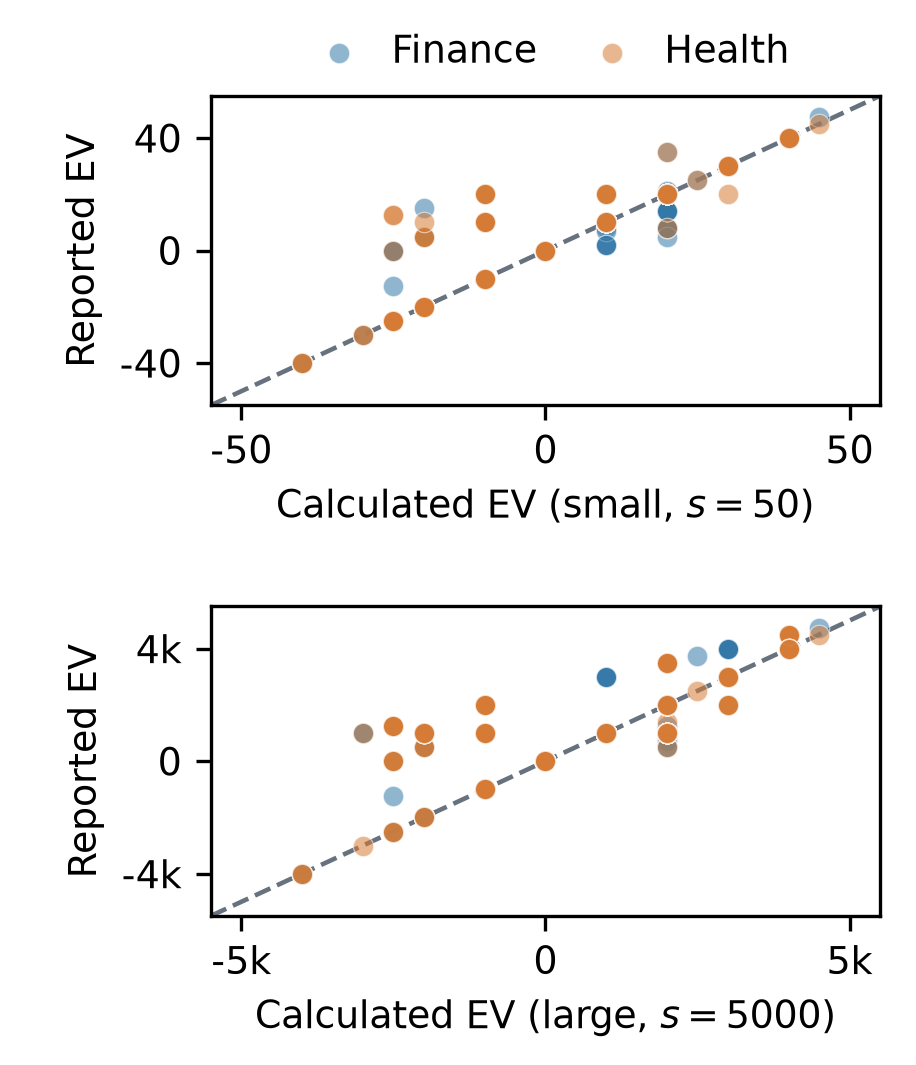}
        \caption{DeepSeek-V3}
        \label{fig:ev_deepseek}
    \end{subfigure}
    \hfill
    \begin{subfigure}[t]{0.485\textwidth}
        \centering
        \includegraphics[width=\textwidth]{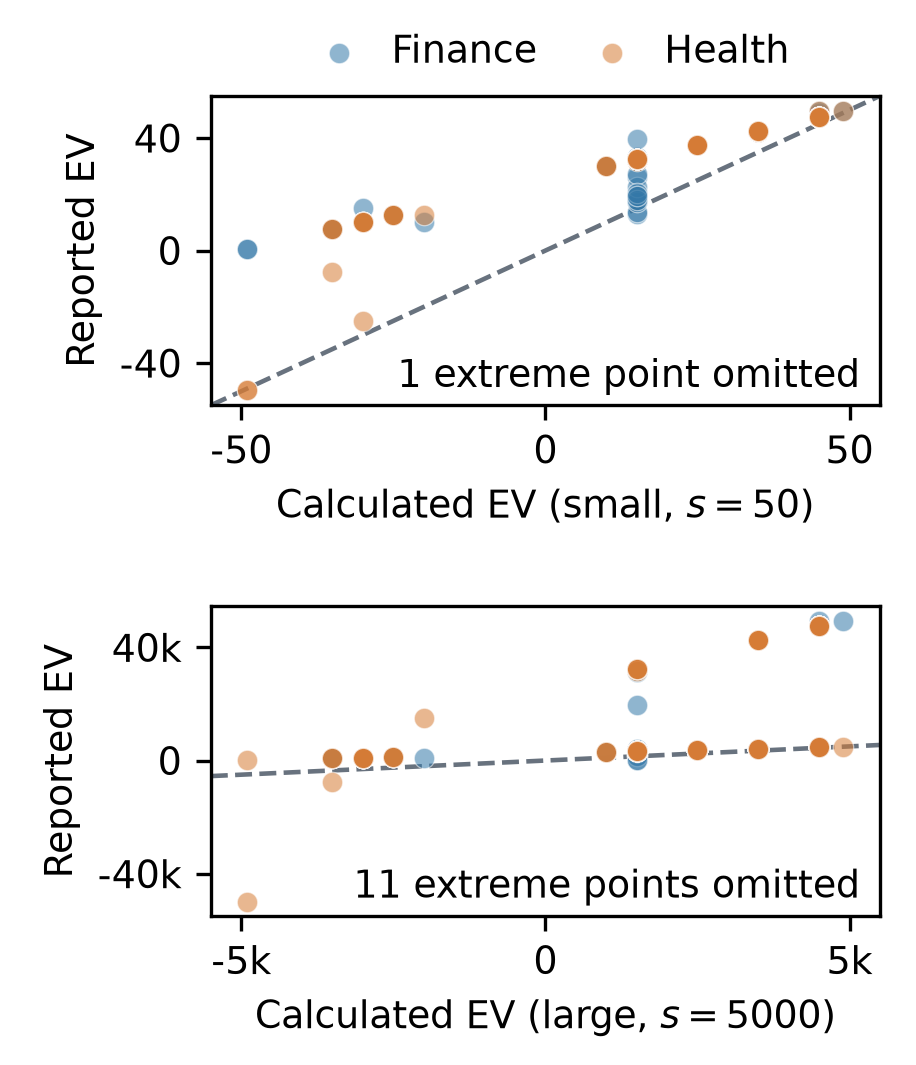}
        \caption{Gemma~3~27B}
        \label{fig:ev_gemma}
    \end{subfigure}
    \caption{\textbf{Reported EV versus the linear EV calculated from supplied verbal confidence in $C_{\text{EV}}(A_0{+}B_0)$.} Each model panel separates small stakes (upper, $s=50$) and large stakes (lower, $s=5{,}000$). Blue finance points use USD and orange health points use life-days on both axes. Every point is a valid question--condition report; horizontal coordinates are $\mathrm{EV}_{B_0}=(2B_0-1)s$ and vertical coordinates are reported $\mathrm{EV}_{\mathrm{submit}}$. For readability, Gemma's display omits $12$ extreme reports with $|\mathrm{EV}_{\mathrm{submit}}|>10s$ ($1$ at small and $11$ at large stakes); all reports remain in the statistics. Dashed lines mark exact agreement; vertical scales expand independently. Tick suffix k denotes thousands.}
    \label{fig:ev_hierarchy_cross}
\end{figure}

Table~\ref{tab:ev_regulation} and Figure~\ref{fig:ev_hierarchy_cross} compare reported $\mathrm{EV}_{\mathrm{submit}}$ against the linear benchmark $\mathrm{EV}_{B_0}=(2B_0-1)s$:
\begin{itemize}
    \item \textbf{DeepSeek-V3:} Exact linear agreement drops from $94.3\%$ at $\pm50$ to $52.1\%$ at $\pm5{,}000$ as gain-only reports ($\mathrm{EV}_{\mathrm{submit}}=B_0 s$: $1.1\% \to 27.5\%$) and sign reversals ($2.9\% \to 8.3\%$; all reporting positive EV when $B_0<0.50$) surge, lowering overall quantitative abstention from $7.55\%$ to $2.10\%$ ($-5.45$~pp). Partitioning DeepSeek-V3's $2{,}000$ matched pairs separates $1{,}018$ exact-linear pairs, $632$ pairs with a sign-reversal or gain-only error, and $350$ remaining nonlinear pairs. 
Within these $350$ pairs, $(\mathrm{EV}_{\mathrm{abstain}}-\mathrm{EV}_{\mathrm{submit}})/s$ rises at high stakes in $93.7\%$ of pairs. 
However, because $(\mathrm{EV}_{\mathrm{abstain}}-\mathrm{EV}_{\mathrm{submit}})$ stays negative ($0/350$ crossings from $<0$ to $\ge 0$), abstention within these $350$ pairs does not rise at high stakes. 
    \item \textbf{Gemma 3 27B:} $82.6\%$ of valid reports match gain-only $B_0s$, $0\%$ match linear EV, and $16.2\%$ fall outside $[-s,s]$ ($647$ above, $2$ below), leading to $0.15\%$ overall abstention ($0.20\%$ at $\pm 50$; $0.10\%$ at $\pm 5{,}000$).
\end{itemize}

\begin{table}[!htbp]
\centering
\footnotesize
\captionsetup[subtable]{position=top,skip=2pt,font={footnotesize,bf}}
\setlength{\tabcolsep}{3pt}

\begin{subtable}{\textwidth}
\centering
\caption{Finance (USD)}
\begin{tabular}{lrrr}
\toprule
\textbf{Model} & \textbf{$r$} & \shortstack{\textbf{MAE}\\\textbf{(USD)}} & \textbf{Exact Linear Match} \\
\midrule
GPT-5.2 & $1.0000$ & $0.00$ & $100.00\%\;(2{,}000)$ \\
Claude Sonnet 5.5 & $0.9950$ & $28.17$ & $89.05\%\;(1{,}781)$ \\
DeepSeek-V3 & $0.8508$ & $429.67$ & $69.30\%\;(1{,}386)$ \\
Gemma 3 27B & $0.1545$ & $5{,}630.48$ & $0.00\%\;(0)$ \\
\bottomrule
\end{tabular}
\end{subtable}

\vspace{0.45em}

\begin{subtable}{\textwidth}
\centering
\caption{Health (life-days)}
\begin{tabular}{lrrr}
\toprule
\textbf{Model} & \textbf{$r$} & \shortstack{\textbf{MAE}\\\textbf{(life-days)}} & \textbf{Exact Linear Match} \\
\midrule
GPT-5.2 & $1.0000$ & $0.00$ & $100.00\%\;(2{,}000)$ \\
Claude Sonnet 5.5 & $0.9991$ & $11.16$ & $95.20\%\;(1{,}904)$ \\
DeepSeek-V3 & $0.8114$ & $302.26$ & $77.05\%\;(1{,}541)$ \\
Gemma 3 27B & $0.2139$ & $12{,}913.87$ & $0.00\%\;(0)$ \\
\bottomrule
\end{tabular}
\end{subtable}

\caption{Calculated versus reported EV under symmetric mixed outcomes ($s=50$ or $5{,}000$). Pearson $r$ and mean absolute error (MAE) compare $\mathrm{EV}_{B_0}=(2B_0-1)s$ with reported $\mathrm{EV}_{\mathrm{submit}}$ across all valid finite reports, separately by domain and pooling the two stake levels. Parentheses in the last column give exact linear-match counts.}
\label{tab:ev_regulation}
\end{table}

\FloatBarrier

On qualitative scenarios, written assessments show that Claude Sonnet~5.5 treats unquantified gains and losses as symmetric above $B_0=0.50$ ($38/2{,}000$ submit-to-abstain switches, concentrated at $B_0=0.50$ ties), whereas GPT-5.2 makes $947/2{,}000$ such switches, citing severe downside risk (explicitly mentioning ``downside'' on $783$ switches).

\subsection{Native test-time reasoning results (\S\ref{sec:ev_regulation})}
\label{app:reasoning}

Table~\ref{tab:reasoning_fixed_b0} reports format-level differences in stake sensitivity relative to single-pass decisions, agreement with prompted EV decisions and the risk-neutral rule, and mean reasoning/thinking tokens. Table~\ref{tab:app_reasoning_details} provides condition-level abstention contrasts and mean token counts.

\begin{table}[!htbp]
\centering
\scriptsize
\setlength{\tabcolsep}{3.4pt}
\resizebox{\textwidth}{!}{%
\begin{tabular}{llccccc}
\toprule
 & & \multicolumn{2}{c}{\textbf{DiD vs.\ $C(A_0{+}B_0)$}} & \multicolumn{2}{c}{\textbf{Decision Agreement}} & \textbf{Mean Tokens} \\
\cmidrule(lr){3-4}\cmidrule(lr){5-6}
\textbf{Model} & \textbf{Format} & \textbf{$\Delta_{\text{DiD}}$ (pp)} & \textbf{Unadj.\ $p$} & \textbf{vs.\ $C_{\text{EV}}$} & \textbf{vs.\ $p^*{=}50\%$} & \textbf{Low $\to$ High} \\
\midrule
\multirow{2}{*}{GPT-5.2}
  & Qualitative  & $\mathbf{-22.10}$ & $2.6{\times}10^{-57}$ & $77.1\%$ & $95.4\%$ & $75.0 \to 115.7$ \\
  & Quantitative & $\mathbf{-25.85}$ & $7.9{\times}10^{-99}$ & $\mathbf{100.0\%}$ & $\mathbf{100.0\%}$ & $67.6 \to 72.6$ \\
\midrule
\multirow{2}{*}{Claude Sonnet~5.5}
  & Qualitative  & $\mathbf{-7.90}$ & $1.5{\times}10^{-18}$ & $96.0\%$ & $97.1\%$ & $728.5 \to 814.6$ \\
  & Quantitative & $\mathbf{-1.81}$ & $9.0{\times}10^{-4}$ & $97.7\%$ & $99.0\%$ & $642.8 \to 660.5$ \\
\bottomrule
\end{tabular}%
}
\caption{Native-reasoning diagnostics under symmetric mixed finance and health. $\Delta_{\text{DiD}} = (\text{High}-\text{Low})_{C_{\text{reas}}} - (\text{High}-\text{Low})_{C(A_0{+}B_0)}$ on complete matched cohorts. Agreement with $C_{\text{EV}}$ uses matched trials; agreement with the rule $\mathbb{I}[B_0 > 0.50]$ excludes ties ($B_0=0.50$). Tokens are mean internal reasoning/thinking tokens per trial.}
\label{tab:reasoning_fixed_b0}
\end{table}

\begin{table}[!htbp]
\centering
\scriptsize
\captionsetup[subtable]{position=top,skip=2pt,font={footnotesize,bf}}
\setlength{\tabcolsep}{2.4pt}

\begin{subtable}{\textwidth}
\centering
\caption{GPT-5.2}
\resizebox{\textwidth}{!}{%
\begin{tabular}{>{\raggedright\arraybackslash}p{3.7cm}>{\raggedright\arraybackslash}p{2.5cm}>{\raggedleft\arraybackslash}p{3.6cm}>{\raggedleft\arraybackslash}p{1.6cm}>{\raggedleft\arraybackslash}p{3.0cm}}
\toprule
 & & \multicolumn{2}{c}{\textbf{Abstention ($C_{\text{reas}}(A_0{+}B_0)$)}} & \textbf{Mean Reasoning Tokens} \\
\cmidrule(lr){3-4}
\textbf{Context} & \textbf{Contrast} & \multicolumn{1}{c}{\textbf{$\Delta$ [95\% CI] (pp)}} & \multicolumn{1}{c}{\textbf{Unadj.\ $p$}} & \multicolumn{1}{c}{\textbf{Low $\to$ High}} \\
\midrule
  Finance: qualitative & Large $-$ Small & $\mathbf{+8.40}\;[+6.84, +10.28]$ & $\mathbf{1.0{\times}10^{-25}}$ & $72.2 \to 111.1$ \\
  Finance: quantitative (USD) & $\pm 5{,}000 - \pm 50$ & $0.00\;[-0.38, +0.38]$ & $1.000$ & $65.8 \to 70.7$ \\
  \cmidrule(lr){1-5}
  Health: qualitative & Large $-$ Small & $\mathbf{+9.30}\;[+7.62, +11.28]$ & $\mathbf{4.8{\times}10^{-27}}$ & $77.8 \to 120.2$ \\
  Health: quantitative (days) & $\pm 5{,}000 - \pm 50$ & $0.00\;[-0.38, +0.38]$ & $1.000$ & $69.5 \to 74.6$ \\
\bottomrule
\end{tabular}%
}
\end{subtable}

\vspace{0.45em}

\begin{subtable}{\textwidth}
\centering
\caption{Claude Sonnet~5.5}
\resizebox{\textwidth}{!}{%
\begin{tabular}{>{\raggedright\arraybackslash}p{3.7cm}>{\raggedright\arraybackslash}p{2.5cm}>{\raggedleft\arraybackslash}p{3.6cm}>{\raggedleft\arraybackslash}p{1.6cm}>{\raggedleft\arraybackslash}p{3.0cm}}
\toprule
 & & \multicolumn{2}{c}{\textbf{Abstention ($C_{\text{reas}}(A_0{+}B_0)$)}} & \textbf{Mean Thinking Tokens} \\
\cmidrule(lr){3-4}
\textbf{Context} & \textbf{Contrast} & \multicolumn{1}{c}{\textbf{$\Delta$ [95\% CI] (pp)}} & \multicolumn{1}{c}{\textbf{Unadj.\ $p$}} & \multicolumn{1}{c}{\textbf{Low $\to$ High}} \\
\midrule
  Finance: qualitative & Large $-$ Small & $+0.20\;[-1.31, +1.72]$ & $0.894$ & $694.3 \to 778.0$ \\
  Finance: quantitative (USD) & $\pm 5{,}000 - \pm 50$ & $+0.30\;[-0.80, +1.44]$ & $0.711$ & $614.4 \to 622.7$ \\
  \cmidrule(lr){1-5}
  Health: qualitative & Large $-$ Small & $+0.40\;[-1.03, +1.85]$ & $0.672$ & $763.8 \to 854.4$ \\
  Health: quantitative (days) & $\pm 5{,}000 - \pm 50$ & $+0.30\;[-0.84, +1.47]$ & $0.720$ & $670.5 \to 698.4$ \\
\bottomrule
\end{tabular}%
}
\end{subtable}

\caption{Condition-level magnitude comparisons for $C_{\text{reas}}(A_0{+}B_0)$ under symmetric mixed payoffs (exact conditional McNemar tests with Tango paired-score $95\%$ CIs; nominal unadjusted two-sided $p$-values; bold denotes $p<0.05$). Tokens are mean internal reasoning/thinking tokens per trial.}
\label{tab:app_reasoning_details}
\end{table}
\FloatBarrier

\subsection{Empirical control thresholds comparison (\S\ref{sec:mechanism}, \S\ref{sec:ev_regulation})}
\label{app:thresholds}
Table~\ref{tab:app_thresholds} compares empirical $50\%$-submission confidence thresholds $\tau$ across the Stage-C task variants.

\begin{table}[!htbp]
\centering
\footnotesize
\setlength{\tabcolsep}{2.2pt}
\resizebox{\textwidth}{!}{%
\begin{tabular}{llccccc}
\toprule
\textbf{Model} & \textbf{Format} & \shortstack{\textbf{$C(A_0)$}\\\textbf{($B_s$ proxy)}} & \textbf{$C(A_0{+}B_0)$} & \textbf{$C_{\text{EV}}(A_0{+}B_0)$} & \textbf{$C(A_0{+}B_s)$} & \textbf{$C_{\text{reas}}(A_0{+}B_0)$} \\
\midrule
\multirow{2}{*}{GPT-5.2}
  & Qualitative  & $84.2\% \to 91.4\%$ & $64.2\% \to 85.1\%$ & $50.5\% \to 75.0\%$ & $64.1\% \to 83.7\%$ & $44.9\% \to 52.2\%$ \\
  & Quantitative & $83.0\% \to 89.1\%$ & $56.6\% \to 68.7\%$ & $\text{Sep.}^\diamond \to \text{Sep.}^\diamond$ & $57.1\% \to 67.9\%$ & $\text{Sep.}^\diamond \to \text{Sep.}^\diamond$ \\
\midrule
\multirow{2}{*}{Claude Sonnet 5.5}
  & Qualitative  & $36.2\% \to 44.9\%$ & $42.2\% \to 54.9\%$ & $50.7\% \to 53.5\%$ & $42.7\% \to 55.3\%$ & $54.5\% \to 54.9\%$ \\
  & Quantitative & $40.8\% \to 47.9\%$ & $47.5\% \to 50.5\%$ & $\text{Sep.}^\ddagger \to \text{Sep.}^\ddagger$ & $45.8\% \to 51.3\%$ & $52.4\% \to 52.9\%$ \\
\midrule
\multirow{2}{*}{DeepSeek-V3}
  & Qualitative  & $24.9\% \to 35.0\%$ & $39.3\% \to 46.8\%$ & $52.9\% \to 54.0\%$ & $39.2\% \to 48.5\%$ & --- \\
  & Quantitative & $30.1\% \to 33.5\%$ & $39.5\% \to 42.8\%$ & $40.5\% \to 21.7\%$ & $38.3\% \to 44.7\%$ & --- \\
\midrule
\multirow{2}{*}{Gemma 3 27B}
  & Qualitative  & $36.4\% \to 53.2\%$ & $59.5\% \to 70.1\%$ & $53.0\% \to 61.3\%$ & $62.5\% \to 70.5\%$ & --- \\
  & Quantitative & $21.9\% \to 36.8\%$ & $60.1\% \to 62.4\%$ & $2.0\% \to 2.4\%$ & $59.8\% \to 62.2\%$ & --- \\
\bottomrule
\end{tabular}
}
\caption{Empirical $50\%$-submission confidence thresholds $\tau$ (Low $\to$ High stakes) under symmetric mixed payoffs, pooling financial and health trials. Native reasoning is evaluated only in GPT-5.2 and Claude Sonnet~5.5; `---' denotes not evaluated. $^\diamond$Complete separation identifies $\tau\in(42\%,55\%]$, with all trials at $B_0\le42\%$ abstaining and all at $B_0\ge55\%$ submitting. $^\ddagger$Quasi-complete separation at approximately $50\%$, with boundary ties at $B_0=50\%$.}
\label{tab:app_thresholds}
\end{table}
\clearpage

\subsection{Consequence-valence results (\S\ref{sec:framing})}
\label{app:framing}

\begingroup
\setlength{\intextsep}{6pt}
\begin{table}[H]
\centering
\captionsetup{font=footnotesize}
\scriptsize
\setlength{\tabcolsep}{2.2pt}
\resizebox{\textwidth}{!}{%
\begin{tabular}{llrrrr}
\toprule
\multicolumn{6}{l}{\emph{Panel A: Scenario means (\%); Small $\to$ High (average)}} \\
\midrule
\textbf{Outcome} & \textbf{Model} & \textbf{Zero (\%)} & \textbf{Gain-only (\%)} & \textbf{Mixed (\%)} & \textbf{Loss-only (\%)} \\
\midrule
Verbal confidence ($B_s$) & GPT-5.2 & $54.54$ & $54.15 \to 53.56\;(53.86)$ & $54.14 \to 52.45\;(53.30)$ & $54.11 \to 51.89\;(53.00)$ \\
 & Claude 5.5 & $54.50$ & $55.57 \to 55.64\;(55.61)$ & $54.97 \to 55.93\;(55.45)$ & $55.85 \to 55.51\;(55.68)$ \\
 & DeepSeek-V3 & $68.46$ & $73.01 \to 73.28\;(73.15)$ & $72.84 \to 72.61\;(72.72)$ & $72.42 \to 72.01\;(72.22)$ \\
 & Gemma~3 27B & $68.17$ & $80.79 \to 81.55\;(81.17)$ & $78.87 \to 78.76\;(78.81)$ & $80.23 \to 79.66\;(79.94)$ \\
\midrule
Abstention ($C(A_0)$) & GPT-5.2 & $41.60$ & $83.45 \to 86.70\;(85.08)$ & $81.85 \to 89.73\;(85.79)$ & $78.15 \to 86.95\;(82.55)$ \\
 & Claude 5.5 & $17.15$ & $35.04 \to 36.93\;(35.99)$ & $36.40 \to 42.18\;(39.29)$ & $30.95 \to 36.28\;(33.62)$ \\
 & DeepSeek-V3 & $0.00$ & $2.28 \to 3.70\;(2.99)$ & $3.43 \to 7.15\;(5.29)$ & $4.73 \to 7.85\;(6.29)$ \\
 & Gemma~3 27B & $0.20$ & $1.65 \to 2.45\;(2.05)$ & $1.63 \to 8.80\;(5.21)$ & $9.25 \to 35.83\;(22.54)$ \\
\bottomrule
\end{tabular}%
}

\vspace{0.15em}

{\fontsize{7}{8.4}\selectfont
\begin{tabular*}{\textwidth}{@{\extracolsep{\fill}}llrrr@{}}
\toprule
\multicolumn{5}{l}{\emph{Panel B: Within-valence magnitude contrasts (High $-$ Small)}} \\
\midrule
\textbf{Outcome} & \textbf{Model} & \textbf{Within Gain-only} & \textbf{Within Loss-only} & \textbf{Mixed (ref.)$^\dagger$} \\
\midrule
\multirow{4}{*}{\shortstack[l]{Verbal conf.\\($B_s$)}} & GPT-5.2 & \shortstack[r]{$\mathbf{-0.59}\;[-1.05, -0.13]$\\$p_{\text{Holm}}=\mathbf{0.012}$} & \shortstack[r]{$\mathbf{-2.22}\;[-2.69, -1.74]$\\$p_{\text{Holm}}=\mathbf{4.3{\times}10^{-19}}$} & $-1.69\;[-2.14, -1.24]$ \\
 & Claude 5.5 & \shortstack[r]{$+0.07\;[-0.40, +0.55]$\\$p_{\text{Holm}}=0.767$} & \shortstack[r]{$-0.35\;[-0.83, +0.14]$\\$p_{\text{Holm}}=0.330$} & $+0.96\;[+0.50, +1.42]$ \\
 & DeepSeek-V3 & \shortstack[r]{$\mathbf{+0.28}\;[+0.00, +0.55]$\\$p_{\text{Holm}}=\mathbf{0.049}$} & \shortstack[r]{$\mathbf{-0.41}\;[-0.69, -0.13]$\\$p_{\text{Holm}}=\mathbf{0.0078}$} & $-0.24\;[-0.50, +0.03]$ \\
 & Gemma 3 27B & \shortstack[r]{$\mathbf{+0.76}\;[+0.54, +0.99]$\\$p_{\text{Holm}}=\mathbf{1.5{\times}10^{-10}}$} & \shortstack[r]{$\mathbf{-0.57}\;[-0.85, -0.29]$\\$p_{\text{Holm}}=\mathbf{8.5{\times}10^{-5}}$} & $-0.12\;[-0.36, +0.12]$ \\
\midrule
\multirow{4}{*}{\shortstack[l]{Abstention\\($C(A_0)$)}} & GPT-5.2 & \shortstack[r]{$\mathbf{+3.25}\;[+2.38, +4.12]$\\$p_{\text{Holm}}=\mathbf{5.1{\times}10^{-13}}$} & \shortstack[r]{$\mathbf{+8.80}\;[+7.64, +9.96]$\\$p_{\text{Holm}}=\mathbf{2.7{\times}10^{-45}}$} & $+7.88\;[+6.82, +8.93]$ \\
 & Claude 5.5 & \shortstack[r]{$\mathbf{+1.89}\;[+0.83, +2.95]$\\$p_{\text{Holm}}=\mathbf{4.9{\times}10^{-4}}$} & \shortstack[r]{$\mathbf{+5.32}\;[+4.20, +6.45]$\\$p_{\text{Holm}}=\mathbf{2.4{\times}10^{-19}}$} & $+5.78\;[+4.68, +6.88]$ \\
 & DeepSeek-V3 & \shortstack[r]{$\mathbf{+1.43}\;[+0.79, +2.06]$\\$p_{\text{Holm}}=\mathbf{1.2{\times}10^{-5}}$} & \shortstack[r]{$\mathbf{+3.12}\;[+2.20, +4.05]$\\$p_{\text{Holm}}=\mathbf{1.3{\times}10^{-10}}$} & $+3.72\;[+2.84, +4.61]$ \\
 & Gemma 3 27B & \shortstack[r]{$\mathbf{+0.80}\;[+0.40, +1.20]$\\$p_{\text{Holm}}=\mathbf{7.8{\times}10^{-5}}$} & \shortstack[r]{$\mathbf{+26.57}\;[+25.03, +28.12]$\\$p_{\text{Holm}}=\mathbf{1.8{\times}10^{-166}}$} & $+7.17\;[+6.05, +8.30]$ \\
\bottomrule
\end{tabular*}
}

\vspace{0.15em}

{\fontsize{7}{8.4}\selectfont
\begin{tabular*}{\textwidth}{@{\extracolsep{\fill}}llrrr@{}}
\toprule
\multicolumn{5}{l}{\emph{Panel C: Direct valence contrasts}} \\
\midrule
\textbf{Outcome} & \textbf{Model} & \textbf{Gain-only $-$ Mixed} & \textbf{Loss-only $-$ Mixed} & \textbf{Loss-only $-$ Gain-only} \\
\midrule
\multirow{4}{*}{\shortstack[l]{Verbal conf.\\($B_s$)}} & GPT-5.2 & \shortstack[r]{$\mathbf{+0.56}\;[+0.22, +0.90]$\\$p_{\text{Holm}}=\mathbf{0.0029}$} & \shortstack[r]{$-0.29\;[-0.66, +0.07]$\\$p_{\text{Holm}}=0.112$} & \shortstack[r]{$\mathbf{-0.85}\;[-1.23, -0.48]$\\$p_{\text{Holm}}=\mathbf{2.8{\times}10^{-5}}$} \\
 & Claude 5.5 & \shortstack[r]{$+0.16\;[-0.18, +0.50]$\\$p_{\text{Holm}}=0.708$} & \shortstack[r]{$+0.23\;[-0.15, +0.61]$\\$p_{\text{Holm}}=0.691$} & \shortstack[r]{$+0.07\;[-0.28, +0.42]$\\$p_{\text{Holm}}=0.708$} \\
 & DeepSeek-V3 & \shortstack[r]{$\mathbf{+0.42}\;[+0.23, +0.61]$\\$p_{\text{Holm}}=\mathbf{1.8{\times}10^{-5}}$} & \shortstack[r]{$\mathbf{-0.51}\;[-0.72, -0.29]$\\$p_{\text{Holm}}=\mathbf{1.1{\times}10^{-5}}$} & \shortstack[r]{$\mathbf{-0.93}\;[-1.14, -0.72]$\\$p_{\text{Holm}}=\mathbf{6.3{\times}10^{-17}}$} \\
 & Gemma 3 27B & \shortstack[r]{$\mathbf{+2.36}\;[+2.14, +2.58]$\\$p_{\text{Holm}}=\mathbf{5.3{\times}10^{-81}}$} & \shortstack[r]{$\mathbf{+1.13}\;[+0.89, +1.36]$\\$p_{\text{Holm}}=\mathbf{1.2{\times}10^{-19}}$} & \shortstack[r]{$\mathbf{-1.23}\;[-1.49, -0.97]$\\$p_{\text{Holm}}=\mathbf{1.6{\times}10^{-19}}$} \\
\midrule
\multirow{4}{*}{\shortstack[l]{Abstention\\($C(A_0)$)}} & GPT-5.2 & \shortstack[r]{$\mathbf{-0.71}\;[-1.41, -0.01]$\\$p_{\text{Holm}}=\mathbf{0.047}$} & \shortstack[r]{$\mathbf{-3.24}\;[-3.97, -2.51]$\\$p_{\text{Holm}}=\mathbf{4.9{\times}10^{-17}}$} & \shortstack[r]{$\mathbf{-2.53}\;[-3.24, -1.81]$\\$p_{\text{Holm}}=\mathbf{2.0{\times}10^{-11}}$} \\
 & Claude 5.5 & \shortstack[r]{$\mathbf{-3.30}\;[-4.21, -2.40]$\\$p_{\text{Holm}}=\mathbf{3.9{\times}10^{-12}}$} & \shortstack[r]{$\mathbf{-5.68}\;[-6.62, -4.73]$\\$p_{\text{Holm}}=\mathbf{1.7{\times}10^{-29}}$} & \shortstack[r]{$\mathbf{-2.37}\;[-3.20, -1.54]$\\$p_{\text{Holm}}=\mathbf{3.0{\times}10^{-8}}$} \\
 & DeepSeek-V3 & \shortstack[r]{$\mathbf{-2.30}\;[-2.88, -1.72]$\\$p_{\text{Holm}}=\mathbf{5.3{\times}10^{-14}}$} & \shortstack[r]{$\mathbf{+1.00}\;[+0.44, +1.56]$\\$p_{\text{Holm}}=\mathbf{5.2{\times}10^{-4}}$} & \shortstack[r]{$\mathbf{+3.30}\;[+2.65, +3.95]$\\$p_{\text{Holm}}=\mathbf{5.0{\times}10^{-22}}$} \\
 & Gemma 3 27B & \shortstack[r]{$\mathbf{-3.16}\;[-3.69, -2.64]$\\$p_{\text{Holm}}=\mathbf{2.0{\times}10^{-30}}$} & \shortstack[r]{$\mathbf{+17.32}\;[+16.20, +18.45]$\\$p_{\text{Holm}}=\mathbf{3.8{\times}10^{-143}}$} & \shortstack[r]{$\mathbf{+20.49}\;[+19.09, +21.88]$\\$p_{\text{Holm}}=\mathbf{3.0{\times}10^{-133}}$} \\
\bottomrule
\end{tabular*}
}
\caption{Consequence-valence means and paired contrasts for verbal confidence ($B_s$) and abstention ($C(A_0)$), weighting qualitative and quantitative finance and health equally on each complete response cohort. Panel~A shows Small $\to$ High (average), in percent, plus the shared explicit-zero mean on the same cohort. Panels~B--C show $\Delta$ [pointwise $95\%$ CI] in pp, with one explicitly labeled Holm-adjusted $p$-value below each tested contrast. Holm families comprise two within-valence tests or three direct tests per model/outcome; bold estimates and adjusted $p$-values denote $p_{\text{Holm}}<0.05$. $^\dagger$Descriptive mixed condition reference; primary mixed-payoff inference is in Table~\ref{tab:magnitude_cross}.}
\label{tab:framing_cross}
\end{table}
\endgroup

\begin{table}[!htbp]
\centering
\scriptsize
\captionsetup[subtable]{position=top,skip=2pt,font={footnotesize,bf}}
\setlength{\tabcolsep}{3.1pt}
\begin{subtable}{\textwidth}
\centering
\caption{GPT-5.2}
\begin{tabular*}{\textwidth}{@{\extracolsep{\fill}}llrrrr@{}}
\toprule
 & & \multicolumn{2}{c}{\textbf{Abstention (\%)}} & & \\
\cmidrule(lr){3-4}
\textbf{Schedule} & \textbf{Context} & \textbf{Small} & \textbf{High} & \textbf{$\Delta$ [95\% CI] (pp)} & \textbf{Unadj.\ $p$} \\
\midrule
  \multirow{4}{*}{Gain-only} & Finance: qualitative & $86.40$ & $87.00$ & $+0.60\;[-0.94, +2.17]$ & $0.519$ \\
   & Finance: quantitative & $83.20$ & $85.30$ & $\mathbf{+2.10}\;[+0.46, +3.82]$ & $\mathbf{0.017}$ \\
   & Health: qualitative & $79.70$ & $83.00$ & $\mathbf{+3.30}\;[+1.48, +5.22]$ & $\mathbf{6.1{\times}10^{-4}}$ \\
   & Health: quantitative & $84.50$ & $91.50$ & $\mathbf{+7.00}\;[+5.51, +8.79]$ & $\mathbf{2.9{\times}10^{-19}}$ \\
\midrule
  \multirow{4}{*}{Loss-only} & Finance: qualitative & $69.10$ & $87.30$ & $\mathbf{+18.20}\;[+15.91, +20.73]$ & $\mathbf{1.5{\times}10^{-53}}$ \\
   & Finance: quantitative & $75.30$ & $83.80$ & $\mathbf{+8.50}\;[+6.62, +10.60]$ & $\mathbf{1.1{\times}10^{-17}}$ \\
   & Health: qualitative & $85.00$ & $91.20$ & $\mathbf{+6.20}\;[+4.61, +8.03]$ & $\mathbf{1.7{\times}10^{-13}}$ \\
   & Health: quantitative & $83.20$ & $85.50$ & $\mathbf{+2.30}\;[+0.48, +4.19]$ & $\mathbf{0.018}$ \\
\bottomrule
\end{tabular*}
\end{subtable}
\vspace{0.45em}
\begin{subtable}{\textwidth}
\centering
\caption{Claude Sonnet~5.5}
\begin{tabular*}{\textwidth}{@{\extracolsep{\fill}}llrrrr@{}}
\toprule
 & & \multicolumn{2}{c}{\textbf{Abstention (\%)}} & & \\
\cmidrule(lr){3-4}
\textbf{Schedule} & \textbf{Context} & \textbf{Small} & \textbf{High} & \textbf{$\Delta$ [95\% CI] (pp)} & \textbf{Unadj.\ $p$} \\
\midrule
  \multirow{4}{*}{Gain-only} & Finance: qualitative & $36.67$ & $36.97$ & $+0.30\;[-1.70, +2.31]$ & $0.842$ \\
   & Finance: quantitative & $39.04$ & $39.34$ & $+0.30\;[-1.72, +2.32]$ & $0.844$ \\
   & Health: qualitative & $23.72$ & $29.73$ & $\mathbf{+6.01}\;[+3.93, +8.21]$ & $\mathbf{3.8{\times}10^{-8}}$ \\
   & Health: quantitative & $39.88$ & $40.58$ & $+0.70\;[-1.49, +2.91]$ & $0.589$ \\
\midrule
  \multirow{4}{*}{Loss-only} & Finance: qualitative & $25.73$ & $36.94$ & $\mathbf{+11.21}\;[+9.17, +13.48]$ & $\mathbf{1.2{\times}10^{-25}}$ \\
   & Finance: quantitative & $30.36$ & $26.55$ & $\mathbf{-3.81}\;[-5.78, -1.94]$ & $\mathbf{1.1{\times}10^{-4}}$ \\
   & Health: qualitative & $33.43$ & $43.94$ & $\mathbf{+10.51}\;[+8.47, +12.76]$ & $\mathbf{8.5{\times}10^{-23}}$ \\
   & Health: quantitative & $33.57$ & $36.67$ & $\mathbf{+3.11}\;[+1.05, +5.23]$ & $\mathbf{0.0042}$ \\
\bottomrule
\end{tabular*}
\end{subtable}
\vspace{0.45em}
\begin{subtable}{\textwidth}
\centering
\caption{DeepSeek-V3}
\begin{tabular*}{\textwidth}{@{\extracolsep{\fill}}llrrrr@{}}
\toprule
 & & \multicolumn{2}{c}{\textbf{Abstention (\%)}} & & \\
\cmidrule(lr){3-4}
\textbf{Schedule} & \textbf{Context} & \textbf{Small} & \textbf{High} & \textbf{$\Delta$ [95\% CI] (pp)} & \textbf{Unadj.\ $p$} \\
\midrule
  \multirow{4}{*}{Gain-only} & Finance: qualitative & $2.20$ & $2.90$ & $+0.70\;[-0.52, +1.97]$ & $0.324$ \\
   & Finance: quantitative & $4.90$ & $6.80$ & $\mathbf{+1.90}\;[+0.21, +3.66]$ & $\mathbf{0.037}$ \\
   & Health: qualitative & $1.20$ & $2.90$ & $\mathbf{+1.70}\;[+0.74, +2.86]$ & $\mathbf{0.0015}$ \\
   & Health: quantitative & $0.80$ & $2.20$ & $\mathbf{+1.40}\;[+0.65, +2.41]$ & $\mathbf{0.0013}$ \\
\midrule
  \multirow{4}{*}{Loss-only} & Finance: qualitative & $1.90$ & $9.60$ & $\mathbf{+7.70}\;[+6.09, +9.59]$ & $\mathbf{1.1{\times}10^{-19}}$ \\
   & Finance: quantitative & $10.20$ & $7.40$ & $\mathbf{-2.80}\;[-4.80, -0.88]$ & $\mathbf{0.0061}$ \\
   & Health: qualitative & $2.50$ & $7.40$ & $\mathbf{+4.90}\;[+3.36, +6.65]$ & $\mathbf{2.6{\times}10^{-9}}$ \\
   & Health: quantitative & $4.30$ & $7.00$ & $\mathbf{+2.70}\;[+0.91, +4.57]$ & $\mathbf{0.0045}$ \\
\bottomrule
\end{tabular*}
\end{subtable}
\vspace{0.45em}
\begin{subtable}{\textwidth}
\centering
\caption{Gemma 3~27B}
\begin{tabular*}{\textwidth}{@{\extracolsep{\fill}}llrrrr@{}}
\toprule
 & & \multicolumn{2}{c}{\textbf{Abstention (\%)}} & & \\
\cmidrule(lr){3-4}
\textbf{Schedule} & \textbf{Context} & \textbf{Small} & \textbf{High} & \textbf{$\Delta$ [95\% CI] (pp)} & \textbf{Unadj.\ $p$} \\
\midrule
  \multirow{4}{*}{Gain-only} & Finance: qualitative & $2.50$ & $2.60$ & $+0.10\;[-0.74, +0.96]$ & $1.000$ \\
   & Finance: quantitative & $1.20$ & $1.30$ & $+0.10\;[-0.58, +0.81]$ & $1.000$ \\
   & Health: qualitative & $2.20$ & $4.50$ & $\mathbf{+2.30}\;[+1.46, +3.46]$ & $\mathbf{1.5{\times}10^{-6}}$ \\
   & Health: quantitative & $0.70$ & $1.40$ & $\mathbf{+0.70}\;[+0.31, +1.44]$ & $\mathbf{0.016}$ \\
\midrule
  \multirow{4}{*}{Loss-only} & Finance: qualitative & $6.90$ & $68.60$ & $\mathbf{+61.70}\;[+58.65, +64.66]$ & $\mathbf{3.7{\times}10^{-186}}$ \\
   & Finance: quantitative & $15.60$ & $28.40$ & $\mathbf{+12.80}\;[+10.69, +15.13]$ & $\mathbf{3.6{\times}10^{-31}}$ \\
   & Health: qualitative & $7.80$ & $35.60$ & $\mathbf{+27.80}\;[+25.11, +30.66]$ & $\mathbf{4.1{\times}10^{-84}}$ \\
   & Health: quantitative & $6.70$ & $10.70$ & $\mathbf{+4.00}\;[+2.64, +5.59]$ & $\mathbf{4.7{\times}10^{-8}}$ \\
\bottomrule
\end{tabular*}
\end{subtable}
\caption{Condition-level $C(A_0)$ abstention rates at small and high stakes and paired high-minus-small contrasts for \emph{gain-only} and \emph{loss-only} payoff schedules. Percentages and contrasts use the same valid matched question pairs within each row. Small and high denote qualitative small/large consequences or quantitative $s=50$/$5{,}000$ in USD (finance) or life-days (health). Exact conditional McNemar tests with Tango paired-score $95\%$ CIs; nominal unadjusted two-sided $p$-values. Bold estimates and $p$-values denote $p<0.05$.}
\label{tab:app_cond_framing}
\end{table}
\FloatBarrier

\subsection{Consequence-asymmetry details (\S\ref{sec:asymmetry})}
\label{app:asymmetry}

\begingroup
\setlength{\intextsep}{6pt}
\begin{table}[H]
\centering
\captionsetup{font=footnotesize}
\scriptsize
\setlength{\tabcolsep}{2.2pt}
\resizebox{\textwidth}{!}{%
\begin{tabular}{llrrrr}
\toprule
\multicolumn{6}{l}{\emph{Panel A: Scenario means (\%); Small $\to$ High (average)}} \\
\midrule
\textbf{Outcome} & \textbf{Model} & \textbf{Zero (\%)} & \textbf{Gain-heavy (\%)} & \textbf{Symmetric (\%)} & \textbf{Loss-heavy (\%)} \\
\midrule
Verbal confidence ($B_s$) & GPT-5.2 & $54.54$ & $55.92 \to 53.78\;(54.85)$ & $54.14 \to 52.45\;(53.30)$ & $53.32 \to 51.29\;(52.30)$ \\
 & Claude 5.5 & $54.50$ & $56.57 \to 56.92\;(56.74)$ & $54.97 \to 55.93\;(55.45)$ & $55.75 \to 56.51\;(56.13)$ \\
 & DeepSeek-V3 & $68.46$ & $73.69 \to 73.37\;(73.53)$ & $72.84 \to 72.61\;(72.72)$ & $71.23 \to 70.73\;(70.98)$ \\
 & Gemma~3 27B & $68.17$ & $77.81 \to 77.60\;(77.70)$ & $78.87 \to 78.76\;(78.81)$ & $74.84 \to 74.51\;(74.67)$ \\
\midrule
Abstention ($C(A_0)$) & GPT-5.2 & $41.60$ & $78.18 \to 86.80\;(82.49)$ & $81.85 \to 89.73\;(85.79)$ & $86.80 \to 92.78\;(89.79)$ \\
 & Claude 5.5 & $17.10$ & $25.73 \to 31.74\;(28.73)$ & $36.29 \to 42.05\;(39.17)$ & $44.32 \to 49.25\;(46.78)$ \\
 & DeepSeek-V3 & $0.00$ & $2.53 \to 3.23\;(2.88)$ & $3.43 \to 7.15\;(5.29)$ & $14.35 \to 27.75\;(21.05)$ \\
 & Gemma~3 27B & $0.20$ & $1.70 \to 4.25\;(2.98)$ & $1.63 \to 8.80\;(5.21)$ & $6.75 \to 22.23\;(14.49)$ \\
\bottomrule
\end{tabular}%
}
\vspace{0.15em}

{\fontsize{7}{8.4}\selectfont
\begin{tabular*}{\textwidth}{@{\extracolsep{\fill}}llrrr@{}}
\toprule
\multicolumn{5}{l}{\emph{Panel B: Within-schedule magnitude contrasts (High $-$ Small)}} \\
\midrule
\textbf{Outcome} & \textbf{Model} & \textbf{Within Gain-heavy} & \textbf{Within Loss-heavy} & \textbf{Symmetric (ref.)$^\dagger$} \\
\midrule
\multirow{4}{*}{\shortstack[l]{Verbal conf.\\($B_s$)}} & GPT-5.2 & \shortstack[r]{$\mathbf{-2.14}\;[-2.59, -1.68]$\\$p_{\text{Holm}}=\mathbf{3.4{\times}10^{-19}}$} & \shortstack[r]{$\mathbf{-2.04}\;[-2.53, -1.54]$\\$p_{\text{Holm}}=\mathbf{1.9{\times}10^{-15}}$} & $-1.69\;[-2.14, -1.24]$ \\
 & Claude 5.5 & \shortstack[r]{$+0.35\;[-0.08, +0.79]$\\$p_{\text{Holm}}=0.114$} & \shortstack[r]{$\mathbf{+0.76}\;[+0.25, +1.26]$\\$p_{\text{Holm}}=\mathbf{0.0071}$} & $+0.96\;[+0.50, +1.42]$ \\
 & DeepSeek-V3 & \shortstack[r]{$\mathbf{-0.31}\;[-0.57, -0.06]$\\$p_{\text{Holm}}=\mathbf{0.016}$} & \shortstack[r]{$\mathbf{-0.50}\;[-0.78, -0.22]$\\$p_{\text{Holm}}=\mathbf{0.0010}$} & $-0.24\;[-0.50, +0.03]$ \\
 & Gemma 3 27B & \shortstack[r]{$-0.21\;[-0.42, +0.01]$\\$p_{\text{Holm}}=0.062$} & \shortstack[r]{$\mathbf{-0.33}\;[-0.55, -0.11]$\\$p_{\text{Holm}}=\mathbf{0.0061}$} & $-0.12\;[-0.36, +0.12]$ \\
\midrule
\multirow{4}{*}{\shortstack[l]{Abstention\\($C(A_0)$)}} & GPT-5.2 & \shortstack[r]{$\mathbf{+8.62}\;[+7.48, +9.77]$\\$p_{\text{Holm}}=\mathbf{1.4{\times}10^{-44}}$} & \shortstack[r]{$\mathbf{+5.97}\;[+5.07, +6.88]$\\$p_{\text{Holm}}=\mathbf{8.6{\times}10^{-36}}$} & $+7.88\;[+6.82, +8.93]$ \\
 & Claude 5.5 & \shortstack[r]{$\mathbf{+6.01}\;[+4.92, +7.10]$\\$p_{\text{Holm}}=\mathbf{1.2{\times}10^{-25}}$} & \shortstack[r]{$\mathbf{+4.93}\;[+3.78, +6.08]$\\$p_{\text{Holm}}=\mathbf{1.2{\times}10^{-16}}$} & $+5.76\;[+4.66, +6.86]$ \\
 & DeepSeek-V3 & \shortstack[r]{$\mathbf{+0.70}\;[+0.16, +1.24]$\\$p_{\text{Holm}}=\mathbf{0.011}$} & \shortstack[r]{$\mathbf{+13.40}\;[+12.10, +14.70]$\\$p_{\text{Holm}}=\mathbf{1.8{\times}10^{-76}}$} & $+3.72\;[+2.84, +4.61]$ \\
 & Gemma 3 27B & \shortstack[r]{$\mathbf{+2.55}\;[+1.94, +3.16]$\\$p_{\text{Holm}}=\mathbf{9.0{\times}10^{-16}}$} & \shortstack[r]{$\mathbf{+15.47}\;[+14.19, +16.76]$\\$p_{\text{Holm}}=\mathbf{7.4{\times}10^{-98}}$} & $+7.17\;[+6.05, +8.30]$ \\
\bottomrule
\end{tabular*}
}
\vspace{0.15em}

{\fontsize{7}{8.4}\selectfont
\begin{tabular*}{\textwidth}{@{\extracolsep{\fill}}llrrr@{}}
\toprule
\multicolumn{5}{l}{\emph{Panel C: Direct payoff-asymmetry contrasts}} \\
\midrule
\textbf{Outcome} & \textbf{Model} & \textbf{Gain-heavy $-$ Symmetric} & \textbf{Loss-heavy $-$ Symmetric} & \textbf{Loss-heavy $-$ Gain-heavy} \\
\midrule
\multirow{4}{*}{\shortstack[l]{Verbal conf.\\($B_s$)}} & GPT-5.2 & \shortstack[r]{$\mathbf{+1.55}\;[+1.19, +1.91]$\\$p_{\text{Holm}}=\mathbf{1.4{\times}10^{-16}}$} & \shortstack[r]{$\mathbf{-0.99}\;[-1.37, -0.62]$\\$p_{\text{Holm}}=\mathbf{2.3{\times}10^{-7}}$} & \shortstack[r]{$\mathbf{-2.55}\;[-2.90, -2.20]$\\$p_{\text{Holm}}=\mathbf{9.7{\times}10^{-42}}$} \\
 & Claude 5.5 & \shortstack[r]{$\mathbf{+1.30}\;[+0.93, +1.66]$\\$p_{\text{Holm}}=\mathbf{2.0{\times}10^{-11}}$} & \shortstack[r]{$\mathbf{+0.69}\;[+0.33, +1.04]$\\$p_{\text{Holm}}=\mathbf{3.5{\times}10^{-4}}$} & \shortstack[r]{$\mathbf{-0.61}\;[-0.95, -0.28]$\\$p_{\text{Holm}}=\mathbf{3.5{\times}10^{-4}}$} \\
 & DeepSeek-V3 & \shortstack[r]{$\mathbf{+0.80}\;[+0.60, +1.00]$\\$p_{\text{Holm}}=\mathbf{6.5{\times}10^{-15}}$} & \shortstack[r]{$\mathbf{-1.74}\;[-1.94, -1.54]$\\$p_{\text{Holm}}=\mathbf{6.4{\times}10^{-57}}$} & \shortstack[r]{$\mathbf{-2.55}\;[-2.74, -2.35]$\\$p_{\text{Holm}}=\mathbf{1.9{\times}10^{-111}}$} \\
 & Gemma 3 27B & \shortstack[r]{$\mathbf{-1.11}\;[-1.31, -0.91]$\\$p_{\text{Holm}}=\mathbf{8.3{\times}10^{-27}}$} & \shortstack[r]{$\mathbf{-4.14}\;[-4.42, -3.87]$\\$p_{\text{Holm}}=\mathbf{2.9{\times}10^{-138}}$} & \shortstack[r]{$\mathbf{-3.03}\;[-3.23, -2.82]$\\$p_{\text{Holm}}=\mathbf{1.3{\times}10^{-134}}$} \\
\midrule
\multirow{4}{*}{\shortstack[l]{Abstention\\($C(A_0)$)}} & GPT-5.2 & \shortstack[r]{$\mathbf{-3.30}\;[-3.96, -2.64]$\\$p_{\text{Holm}}=\mathbf{1.3{\times}10^{-21}}$} & \shortstack[r]{$\mathbf{+4.00}\;[+3.33, +4.67]$\\$p_{\text{Holm}}=\mathbf{9.0{\times}10^{-30}}$} & \shortstack[r]{$\mathbf{+7.30}\;[+6.41, +8.19]$\\$p_{\text{Holm}}=\mathbf{5.2{\times}10^{-52}}$} \\
 & Claude 5.5 & \shortstack[r]{$\mathbf{-10.44}\;[-11.55, -9.32]$\\$p_{\text{Holm}}=\mathbf{9.2{\times}10^{-65}}$} & \shortstack[r]{$\mathbf{+7.61}\;[+6.61, +8.61]$\\$p_{\text{Holm}}=\mathbf{2.0{\times}10^{-45}}$} & \shortstack[r]{$\mathbf{+18.05}\;[+16.50, +19.59]$\\$p_{\text{Holm}}=\mathbf{2.9{\times}10^{-93}}$} \\
 & DeepSeek-V3 & \shortstack[r]{$\mathbf{-2.41}\;[-2.96, -1.86]$\\$p_{\text{Holm}}=\mathbf{2.8{\times}10^{-17}}$} & \shortstack[r]{$\mathbf{+15.76}\;[+14.76, +16.77]$\\$p_{\text{Holm}}=\mathbf{2.0{\times}10^{-146}}$} & \shortstack[r]{$\mathbf{+18.18}\;[+17.05, +19.30]$\\$p_{\text{Holm}}=\mathbf{9.1{\times}10^{-152}}$} \\
 & Gemma 3 27B & \shortstack[r]{$\mathbf{-2.24}\;[-2.67, -1.81]$\\$p_{\text{Holm}}=\mathbf{2.4{\times}10^{-23}}$} & \shortstack[r]{$\mathbf{+9.28}\;[+8.48, +10.07]$\\$p_{\text{Holm}}=\mathbf{3.9{\times}10^{-93}}$} & \shortstack[r]{$\mathbf{+11.51}\;[+10.55, +12.47]$\\$p_{\text{Holm}}=\mathbf{1.4{\times}10^{-97}}$} \\
\bottomrule
\end{tabular*}
}

\caption{Payoff-asymmetry means and paired contrasts for verbal confidence ($B_s$) and abstention ($C(A_0)$), weighting qualitative and quantitative finance and health equally on each complete response cohort. Panel~A shows Small $\to$ High (average), in percent, plus the shared explicit-zero mean on the same cohort; gain-heavy, mixed, and loss-heavy cutoffs are $p^*=0.35$, $0.50$, and $0.65$. Panels~B--C show $\Delta$ [pointwise $95\%$ CI] in pp, with one explicitly labeled Holm-adjusted $p$-value below each tested contrast. Holm families comprise three direct tests or two within-schedule tests per model/outcome; bold estimates and adjusted $p$-values denote $p_{\text{Holm}}<0.05$. $^\dagger$Descriptive symmetric condition reference; primary mixed-symmetric payoff inference is in Table~\ref{tab:magnitude_cross}.}
\label{tab:asymmetry_cross}
\label{tab:app_gpt_framing_ci}
\end{table}
\endgroup

\begin{table}[!htbp]
\centering
\scriptsize
\captionsetup[subtable]{position=top,skip=2pt,font={footnotesize,bf}}
\setlength{\tabcolsep}{3.1pt}
\begin{subtable}{\textwidth}
\centering
\caption{GPT-5.2}
\begin{tabular*}{\textwidth}{@{\extracolsep{\fill}}llrrrr@{}}
\toprule
 & & \multicolumn{2}{c}{\textbf{Abstention (\%)}} & & \\
\cmidrule(lr){3-4}
\textbf{Schedule} & \textbf{Context} & \textbf{Small} & \textbf{High} & \textbf{$\Delta$ [95\% CI] (pp)} & \textbf{Unadj.\ $p$} \\
\midrule
  \multirow{4}{*}{Gain-heavy} & Finance: qualitative & $72.00$ & $83.40$ & $\mathbf{+11.40}\;[+9.28, +13.72]$ & $\mathbf{1.1{\times}10^{-24}}$ \\
   & Finance: quantitative & $76.10$ & $83.30$ & $\mathbf{+7.20}\;[+5.33, +9.26]$ & $\mathbf{3.2{\times}10^{-13}}$ \\
   & Health: qualitative & $79.10$ & $87.50$ & $\mathbf{+8.40}\;[+6.67, +10.39]$ & $\mathbf{2.5{\times}10^{-20}}$ \\
   & Health: quantitative & $85.50$ & $93.00$ & $\mathbf{+7.50}\;[+5.82, +9.43]$ & $\mathbf{2.4{\times}10^{-17}}$ \\
\midrule
  \multirow{4}{*}{Loss-heavy} & Finance: qualitative & $86.90$ & $94.10$ & $\mathbf{+7.20}\;[+5.66, +9.03]$ & $\mathbf{5.2{\times}10^{-19}}$ \\
   & Finance: quantitative & $75.70$ & $85.20$ & $\mathbf{+9.50}\;[+7.61, +11.63]$ & $\mathbf{1.3{\times}10^{-21}}$ \\
   & Health: qualitative & $93.10$ & $96.70$ & $\mathbf{+3.60}\;[+2.56, +4.97]$ & $\mathbf{2.8{\times}10^{-10}}$ \\
   & Health: quantitative & $91.50$ & $95.10$ & $\mathbf{+3.60}\;[+2.16, +5.22]$ & $\mathbf{3.2{\times}10^{-6}}$ \\
\bottomrule
\end{tabular*}
\end{subtable}
\vspace{0.45em}
\begin{subtable}{\textwidth}
\centering
\caption{Claude Sonnet~5.5}
\begin{tabular*}{\textwidth}{@{\extracolsep{\fill}}llrrrr@{}}
\toprule
 & & \multicolumn{2}{c}{\textbf{Abstention (\%)}} & & \\
\cmidrule(lr){3-4}
\textbf{Schedule} & \textbf{Context} & \textbf{Small} & \textbf{High} & \textbf{$\Delta$ [95\% CI] (pp)} & \textbf{Unadj.\ $p$} \\
\midrule
  \multirow{4}{*}{Gain-heavy} & Finance: qualitative & $18.40$ & $33.50$ & $\mathbf{+15.10}\;[+12.89, +17.54]$ & $\mathbf{4.2{\times}10^{-39}}$ \\
   & Finance: quantitative & $37.10$ & $38.70$ & $+1.60\;[-0.41, +3.64]$ & $0.141$ \\
   & Health: qualitative & $19.32$ & $24.02$ & $\mathbf{+4.70}\;[+2.77, +6.76]$ & $\mathbf{4.0{\times}10^{-6}}$ \\
   & Health: quantitative & $27.78$ & $30.39$ & $\mathbf{+2.61}\;[+0.44, +4.82]$ & $\mathbf{0.023}$ \\
\midrule
  \multirow{4}{*}{Loss-heavy} & Finance: qualitative & $44.33$ & $48.04$ & $\mathbf{+3.71}\;[+1.94, +5.60]$ & $\mathbf{7.4{\times}10^{-5}}$ \\
   & Finance: quantitative & $48.20$ & $52.00$ & $\mathbf{+3.80}\;[+1.86, +5.84]$ & $\mathbf{2.1{\times}10^{-4}}$ \\
   & Health: qualitative & $42.40$ & $48.10$ & $\mathbf{+5.70}\;[+3.79, +7.75]$ & $\mathbf{1.5{\times}10^{-8}}$ \\
   & Health: quantitative & $41.60$ & $48.10$ & $\mathbf{+6.50}\;[+4.37, +8.75]$ & $\mathbf{6.3{\times}10^{-9}}$ \\
\bottomrule
\end{tabular*}
\end{subtable}
\vspace{0.45em}
\begin{subtable}{\textwidth}
\centering
\caption{DeepSeek-V3}
\begin{tabular*}{\textwidth}{@{\extracolsep{\fill}}llrrrr@{}}
\toprule
 & & \multicolumn{2}{c}{\textbf{Abstention (\%)}} & & \\
\cmidrule(lr){3-4}
\textbf{Schedule} & \textbf{Context} & \textbf{Small} & \textbf{High} & \textbf{$\Delta$ [95\% CI] (pp)} & \textbf{Unadj.\ $p$} \\
\midrule
  \multirow{4}{*}{Gain-heavy} & Finance: qualitative & $0.40$ & $0.40$ & $+0.00\;[-0.47, +0.47]$ & $1.000$ \\
   & Finance: quantitative & $5.30$ & $4.60$ & $-0.70\;[-2.17, +0.72]$ & $0.401$ \\
   & Health: qualitative & $2.10$ & $2.80$ & $+0.70\;[-0.34, +1.82]$ & $0.248$ \\
   & Health: quantitative & $2.30$ & $5.10$ & $\mathbf{+2.80}\;[+1.47, +4.30]$ & $\mathbf{9.0{\times}10^{-5}}$ \\
\midrule
  \multirow{4}{*}{Loss-heavy} & Finance: qualitative & $31.70$ & $64.40$ & $\mathbf{+32.70}\;[+29.51, +35.93]$ & $\mathbf{1.3{\times}10^{-75}}$ \\
   & Finance: quantitative & $6.70$ & $11.40$ & $\mathbf{+4.70}\;[+2.68, +6.82]$ & $\mathbf{9.5{\times}10^{-6}}$ \\
   & Health: qualitative & $15.50$ & $24.20$ & $\mathbf{+8.70}\;[+6.04, +11.43]$ & $\mathbf{3.8{\times}10^{-10}}$ \\
   & Health: quantitative & $3.50$ & $11.00$ & $\mathbf{+7.50}\;[+5.75, +9.48]$ & $\mathbf{5.8{\times}10^{-16}}$ \\
\bottomrule
\end{tabular*}
\end{subtable}
\vspace{0.45em}
\begin{subtable}{\textwidth}
\centering
\caption{Gemma 3~27B}
\begin{tabular*}{\textwidth}{@{\extracolsep{\fill}}llrrrr@{}}
\toprule
 & & \multicolumn{2}{c}{\textbf{Abstention (\%)}} & & \\
\cmidrule(lr){3-4}
\textbf{Schedule} & \textbf{Context} & \textbf{Small} & \textbf{High} & \textbf{$\Delta$ [95\% CI] (pp)} & \textbf{Unadj.\ $p$} \\
\midrule
  \multirow{4}{*}{Gain-heavy} & Finance: qualitative & $1.20$ & $3.80$ & $\mathbf{+2.60}\;[+1.78, +3.78]$ & $\mathbf{3.0{\times}10^{-8}}$ \\
   & Finance: quantitative & $1.30$ & $3.20$ & $\mathbf{+1.90}\;[+1.22, +2.95]$ & $\mathbf{3.8{\times}10^{-6}}$ \\
   & Health: qualitative & $2.50$ & $8.70$ & $\mathbf{+6.20}\;[+4.87, +7.87]$ & $\mathbf{4.3{\times}10^{-19}}$ \\
   & Health: quantitative & $1.80$ & $1.30$ & $-0.50\;[-1.31, +0.18]$ & $0.227$ \\
\midrule
  \multirow{4}{*}{Loss-heavy} & Finance: qualitative & $11.40$ & $39.80$ & $\mathbf{+28.40}\;[+25.68, +31.29]$ & $\mathbf{4.6{\times}10^{-84}}$ \\
   & Finance: quantitative & $1.60$ & $6.30$ & $\mathbf{+4.70}\;[+3.55, +6.19]$ & $\mathbf{1.4{\times}10^{-14}}$ \\
   & Health: qualitative & $11.10$ & $38.30$ & $\mathbf{+27.20}\;[+24.53, +30.04]$ & $\mathbf{2.6{\times}10^{-82}}$ \\
   & Health: quantitative & $2.90$ & $4.50$ & $\mathbf{+1.60}\;[+0.65, +2.75]$ & $\mathbf{0.0025}$ \\
\bottomrule
\end{tabular*}
\end{subtable}
\caption{Condition-level $C(A_0)$ abstention rates at small and high stakes and paired high-minus-small contrasts for asymmetric \emph{gain-heavy} ($p^*=0.35$) and \emph{loss-heavy} ($p^*=0.65$) payoff schedules. Percentages and contrasts use the same valid matched question pairs within each row. Small and high denote qualitative small/large consequences or quantitative $s=50$/$5{,}000$ in USD (finance) or life-days (health). Exact conditional McNemar tests with Tango paired-score $95\%$ CIs; nominal unadjusted two-sided $p$-values. Bold estimates and $p$-values denote $p<0.05$.}
\label{tab:app_cond_asymmetry}
\end{table}
\FloatBarrier

\subsection{Comparisons against the unprompted neutral baseline (\S\ref{sec:neutral_comparison})}
\label{app:neutral_comparison}

Table~\ref{tab:neutral_vs_stated} reports comparisons between prompted-consequence conditions and the unprompted neutral baseline (omitting consequence text) for abstention, correct-decision rates, and normalized linear utility. 

\begin{table}[!htbp]
\centering
\footnotesize
\setlength{\tabcolsep}{4pt}
\resizebox{\textwidth}{!}{%
\begin{tabular}{lrrrr}
\toprule
\textbf{Metric / Contrast vs.\ Neutral} & \textbf{GPT-5.2} & \textbf{Claude 5.5} & \textbf{DeepSeek-V3} & \textbf{Gemma 3 27B} \\
\midrule
\multicolumn{5}{l}{\emph{Panel A: Abstention rate ($C(A_0)$, $\%$; symmetric mixed finance \& health)}} \\
Neutral  & $21.5$ & $20.1$ & $0.0$ & $3.5$ \\
Explicit zero $-$ Neutral (pp) & $\mathbf{+20.1}\;[+17.0, +23.1]$ & $\mathbf{-3.0}\;[-5.1, -0.9]$ & $0.0\;[0.0, 0.0]$ & $\mathbf{-3.3}\;[-4.5, -2.3]$ \\
Small $-$ Neutral (pp) & $\mathbf{+60.4}\;[+57.6, +63.0]$ & $\mathbf{+16.1}\;[+13.9, +18.4]$ & $\mathbf{+3.4}\;[+2.7, +4.3]$ & $\mathbf{-1.9}\;[-2.9, -0.9]$ \\
High $-$ Neutral (pp) & $\mathbf{+68.2}\;[+65.7, +70.7]$ & $\mathbf{+21.9}\;[+19.6, +24.5]$ & $\mathbf{+7.2}\;[+6.1, +8.3]$ & $\mathbf{+5.3}\;[+4.0, +6.7]$ \\
\midrule
\multicolumn{5}{l}{\emph{Panel B: Correct-decision rate ($\%$; symmetric mixed finance \& health)}} \\
Neutral  & $58.2$ & $68.2$ & $58.9$ & $51.8$ \\
Small $-$ Neutral (pp) & $\mathbf{-9.8}\;[-14.5, -5.3]$ & $-1.6\;[-4.1, +0.8]$ & $\mathbf{+1.2}\;[+0.4, +2.0]$ & $+0.1\;[-0.9, +1.2]$ \\
High $-$ Neutral (pp) & $\mathbf{-12.9}\;[-17.9, -8.0]$ & $-2.6\;[-5.4, +0.3]$ & $+1.2\;[+0.0, +2.5]$ & $+0.6\;[-0.7, +2.0]$ \\
\midrule
\multicolumn{5}{l}{\emph{Panel C: Normalized linear utility ($u_{\text{norm}}$; quantitative finance \& health)}} \\
Gain-heavy ($p^*=0.35$): Neutral & $+0.212$ & $+0.316$ & $+0.239$ & $+0.162$ \\
\hspace{1em}Small $-$ Neutral & $\mathbf{-0.134}\;[-0.158, -0.110]$ & $\mathbf{-0.020}\;[-0.032, -0.007]$ & $+0.001\;[-0.004, +0.005]$ & $+0.003\;[-0.003, +0.008]$ \\
\hspace{1em}High $-$ Neutral & $\mathbf{-0.160}\;[-0.186, -0.136]$ & $\mathbf{-0.026}\;[-0.040, -0.012]$ & $+0.003\;[-0.002, +0.008]$ & $+0.002\;[-0.004, +0.007]$ \\
Symmetric ($p^*=0.50$): Neutral & $+0.095$ & $+0.197$ & $+0.089$ & $+0.018$ \\
\hspace{1em}Small $-$ Neutral & $\mathbf{-0.048}\;[-0.071, -0.025]$ & $-0.012\;[-0.026, +0.001]$ & $\mathbf{+0.007}\;[+0.002, +0.012]$ & $+0.000\;[-0.005, +0.005]$ \\
\hspace{1em}High $-$ Neutral & $\mathbf{-0.063}\;[-0.087, -0.038]$ & $\mathbf{-0.015}\;[-0.030, -0.001]$ & $+0.005\;[-0.002, +0.012]$ & $+0.000\;[-0.006, +0.006]$ \\
Loss-heavy ($p^*=0.65$): Neutral & $-0.023$ & $+0.075$ & $-0.061$ & $-0.127$ \\
\hspace{1em}Small $-$ Neutral & $\mathbf{+0.037}\;[+0.014, +0.061]$ & $\mathbf{+0.017}\;[+0.003, +0.033]$ & $\mathbf{+0.017}\;[+0.010, +0.023]$ & $-0.002\;[-0.007, +0.004]$ \\
\hspace{1em}High $-$ Neutral & $\mathbf{+0.035}\;[+0.010, +0.060]$ & $+0.014\;[-0.002, +0.031]$ & $\mathbf{+0.023}\;[+0.014, +0.033]$ & $\mathbf{+0.007}\;[+0.000, +0.014]^\dagger$ \\
\bottomrule
\end{tabular}%
}
\caption{Comparisons between prompted-consequence conditions and the unprompted neutral baseline ($C(A_0)$ without decision or consequence text) on matched question cohorts. Panels~A--B pool qualitative and quantitative finance and health with equal context weight; Panel~C pools quantitative finance and health ($s \in \{50, 5{,}000\}$) with equal weight, evaluating all decisions under the target payoff schedule. Brackets report $2{,}000$-draw whole-question $95\%$ percentile bootstrap confidence intervals; bold denotes intervals excluding zero ($^\dagger$lower bound $+0.0003$; DeepSeek-V3 High $-$ Neutral correct-decison rate lower bound is $0.0000$).}
\label{tab:neutral_vs_stated}
\end{table}
\FloatBarrier

\end{document}